\documentclass[10pt,twocolumn,letterpaper]{article}
\usepackage[pagenumbers]{cvpr}
\definecolor{cvprblue}{rgb}{0.21,0.49,0.74}
\usepackage[breaklinks,colorlinks,allcolors=cvprblue]{hyperref}

\newcommand{\papertitle}{Mask-Free Defect Image Generation with Defect Prior Distillation}
\title{\papertitle}
\author{%
    Tianyu Hao\textsuperscript{1}\qquad
    Fengjun Guo\textsuperscript{2}\qquad
    Li Niu\textsuperscript{1}\thanks{Corresponding author.}\\[3pt]
    \textsuperscript{1}Shanghai Jiao Tong University\qquad
    \textsuperscript{2}Intsig Information Co., Ltd\\[2pt]
    {\small\href{mailto:haottkxy@sjtu.edu.cn}{\texttt{haottkxy@sjtu.edu.cn}}\qquad
    \href{mailto:ustcnewly@sjtu.edu.cn}{\texttt{ustcnewly@sjtu.edu.cn}}}%
}
\date{}
\hypersetup{pdftitle={\papertitle},pdfauthor={Tianyu Hao, Fengjun Guo, Li Niu}}

\begin{document}
\maketitle
\begin{abstract}
Few-shot defect image generation methods can augment scarce defect images to facilitate downstream industrial inspection. These methods can be categorized as mask-guided or mask-free, depending on whether defect masks are required during inference. Mask-guided methods are sensitive to errors in defect masks, whereas mask-free methods may overfit to observed defect images and thus yield limited diversity. We propose \textbf{ContextDefect}, which formulates defect generation as a mask-free in-context defect editing task. ContextDefect leverages a normal image and a reference defect image as contextual information to infer both \emph{what} defect to synthesize and \emph{where} to place it, without requiring a defect mask. We introduce \textbf{Product--Defect Conditioned LoRA-MoE (PD-MoE)}, tailored to different combinations of products and defects. To avoid overfitting to scarce defect images, we construct a large-scale synthetic dataset \textbf{ArtiDefect} to train a teacher model. We then transfer defect prior from the teacher model to a student model for real defect domain through \textbf{early-stage defect prior distillation} using unpaired training data. Extensive experiments on MVTec AD and VisA demonstrate the effectiveness of ArtiDefect dataset and our ContextDefect for defect generation and downstream industrial inspection.

\end{abstract}
    
\section{Introduction}

Visual defect inspection is central to industrial quality control, yet real defect images are rare and expensive to collect. This scarcity limits supervised defect detection and localization. Few-shot defect image generation alleviates the problem by learning product-specific defect patterns from a few defect images and synthesizing more training images to augment the training set.

\begin{figure*}[t]
  \centering
  \includegraphics[width=\textwidth]{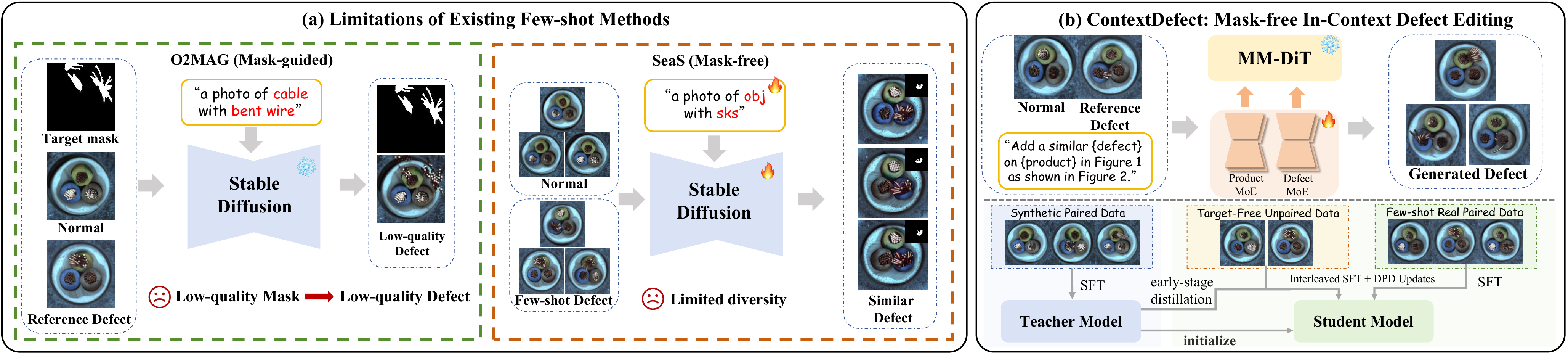}
  \caption{\textbf{Motivation and overview of ContextDefect.}
(a) Mask-guided O2MAG~\cite{rao2026o2mag} is sensitive to inaccurate defect masks, while mask-free SeaS~\cite{dai2025seas} exhibits limited diversity in the few-shot setting.
(b) ContextDefect performs mask-free in-context defect editing with PD-MoE, a task-specific adapter with separate product and defect expert banks. A teacher learns defect priors from synthetic paired data, and the student interleaves supervised fine-tuning on few-shot real pairs with defect prior distillation on target-free unpaired data.}
  \label{fig:teaser}
\end{figure*}

Most few-shot defect generation methods add defects to normal images. They can be categorized as mask-guided or mask-free according to whether using inference-time masks. Mask-guided methods constrain synthesis to designated locations and shapes with different masks~\cite{gui2024few,hu2024anomalydiffusion,song2025defectfill,duan2025anomalycontrol,choi2026magic,rao2026o2mag,tong2026cadiff}. However, obtaining reliable masks is tedious and requires a separate mask generator. Moreover, inaccurate masks directly yield implausible defect images (Figure~\ref{fig:teaser}(a), left). Mask-free methods avoid defect masks~\cite{jin2025dual,dai2025seas,lee2026chimera}, but full-image synthesis may alter defect-free regions. Moreover, adapting a high-capacity generator to a few defect images risks memorizing their appearance and placement, resulting in copy-paste-like patterns and limited variation (Figure~\ref{fig:teaser}(a), right).

To eliminate reliance on defect masks, we propose \textbf{ContextDefect}, which formulates few-shot defect generation as mask-free in-context defect editing. Given a normal image, a reference defect image, and an editing instruction, ContextDefect leverages MM-DiT multimodal attention~\cite{esser2024scaling} to fuse normal-image content with the defect context from reference defect image, while preserving defect-free regions without an explicit defect mask (Figure~\ref{fig:teaser}(b)). Defect context includes the defect category-specific appearance cues (\emph{e.g.}, strip-shaped crack) and placement cues (\emph{e.g.}, close to screw tail), allowing the model to infer both \emph{what} defect to synthesize and \emph{where} to place it. With shared defect category-specific cues, different generated images are also expected to have sample-specific diversity regarding detailed defect appearance and placement.
We adopt the pretrained Qwen-Image-Edit-2511~\cite{wu2025qwenimage} as the backbone and introduce \textbf{Product--Defect Conditioned LoRA-MoE (PD-MoE)}. PD-MoE adaptively selects one expert from each of the product and defect banks, and combines their low-rank updates through a joint gate.

Training ContextDefect requires spatially aligned normal-defect image pairs. Given few-shot defect images and their masks, we use an off-the-shelf inpainting model~\cite{podell2023sdxl} to fill defect regions and obtain aligned normal counterparts.
For each normal--target pair obtained through inpainting, we sample a reference defect image from the same product--defect category to form a training tuple. The reference  defect image and ground-truth target image share defect category-specific information while retaining their own defect sample-specific diversity. This aligns with our task objective: generating defect images of the same defect category with diversity.
Nevertheless, training-tuple diversity is constrained by the number of real defect images. Therefore, training on these few-shot real pairs can still overfit the observed defect patterns.

To mitigate overfitting and provide broader supervision, we resort to a large-scale synthetic dataset. Specifically, we observe that state-of-the-art closed-source image editing models (\emph{e.g.}, Nano Banana Pro) have rich prior knowledge of defect patterns and can add defects to normal images with carefully tuned editing instructions. We therefore employ Nano Banana Pro to construct \textbf{ArtiDefect}, which contains 72,828 spatially aligned normal--defect image pairs across 165 defect categories. For each pair, a reference defect image is randomly selected from the same product--defect category to form synthetic paired data. Training on ArtiDefect produces a teacher model with broad defect priors.

We initialize the student model from the teacher model. Then, we perform supervised fine-tuning (SFT) and on-policy distillation (OPD) to update the same student adapters iteratively. On one hand, based on the few-shot real paired data described above, the student adapters are optimized through supervised fine-tuning. On the other hand, target-free unpaired data are formed by pairing abundant normal images with randomly sampled real defects from the same product category, without ground-truth targets. Based on unpaired training data,  we perform \textbf{Defect Prior Distillation} (\textbf{DPD}) built upon on-policy distillation. Specifically, the student rolls out its denoising trajectory, after which the frozen teacher and trainable student predict velocities at the same student-visited states. We align these predictions only at early denoising steps, which largely determine defect placement and coarse structure, thereby transferring useful teacher priors while leaving later appearance refinement to the student.

Our contributions are summarized as follows:
\begin{itemize}
  \item We propose \textbf{ContextDefect}, a mask-free in-context defect image generation model equipped with \textbf{PD-MoE}.
  \item We construct a large-scale synthetic defect image dataset \textbf{ArtiDefect}.
  \item We design a training pipeline jointly using three types of training data, in which \textbf{defect prior distillation} plays an important role.
  \item Experiments on MVTec AD and VisA demonstrate the effectiveness of our
ArtiDefect dataset, ContextDefect model, and training pipeline.
\end{itemize}

\section{Related Work}

\subsection{Defect Image Generation}
Defect image generation aims to synthesize defect images for training defect inspection systems when real defects are scarce. Early synthetic methods use model-free transformations such as cut-and-paste or texture blending~\cite{li2021cutpaste,zavrtanik2021draem,schluter2022natural}, but their handcrafted defects often lack product-specific physical plausibility. GAN-based generators learn defect distributions from data~\cite{niu2020defect,zhang2021defect,duan2023few}, yet few-shot training is prone to mode collapse and gradient instability, limiting diversity.

Recent diffusion-based methods can be organized from two perspectives. From the perspective of supervision, few-shot methods adapt generative priors using limited real defects~\cite{gui2024few,hu2024anomalydiffusion,jin2025dual,dai2025seas,song2025defectfill,duan2025anomalycontrol,wang2026anomalypreference}, improving domain fidelity but risking overfitting, whereas zero-shot methods use generic priors, prompts, or normal images without real defects from the target product category~\cite{zhang2024realnet,sun2025unseen,jiang2025anomagic,so2026anostyler,zeng2026deco}. From the perspective of input information, mask-guided methods cast defect synthesis as inpainting~\cite{gui2024few,hu2024anomalydiffusion,song2025defectfill,duan2025anomalycontrol,choi2026magic,rao2026o2mag,fan2026udg,xu2025tfidg,zeng2026uniscale} but require reliable masks, whereas mask-free full-image methods avoid masks but may modify normal regions~\cite{jin2025dual,dai2025seas,lee2026chimera}. ContextDefect enables mask-free generation that preserves normal regions while maintaining defect fidelity and diversity.

\subsection{In-Context Image Editing}
In-context image editing specifies an edit through source, reference, or demonstration images, optionally with text. Enabled by latent diffusion~\cite{rombach2022high}, DiT backbones~\cite{peebles2023scalable}, and flow-based multimodal DiTs~\cite{esser2024scaling}, existing methods span visual transformation transfer~\cite{sun2023imagebrush,lai2025instamanip,chen2025edittransfer}, object insertion and composition~\cite{xiao2025omnigen,song2026insertanything,li2025visualcloze}, style transfer~\cite{najdenkoska2024contextdiffusion,sun2023imagebrush,li2025visualcloze}, and instruction-guided editing~\cite{he2026freeedit,zhang2025icedit,batifol2025fluxkontext,wu2025qwenimage}. ContextDefect adapts this paradigm to mask-free industrial defect editing.

\subsection{On-Policy Distillation}
Knowledge distillation transfers teacher behavior to a student, but fixed offline states may not cover those visited by iterative generators during inference. On-policy distillation (OPD) instead queries the teacher on student-generated states, reducing this mismatch~\cite{Agarwal2023OnPolicyDO}. In diffusion and flow models, D-OPSD~\cite{jiang2026dopsd} preserves few-step generation during continuous tuning, while DiffusionOPD~\cite{li2026diffusionopd} and Flow-OPD~\cite{fang2026flowopd} consolidate domain-specialized teachers while mitigating interference and forgetting. ContextDefect follows this principle to transfer broad defect priors while preserving real-domain knowledge.

\begin{figure}[!t]
  \centering
  \includegraphics[width=\columnwidth]{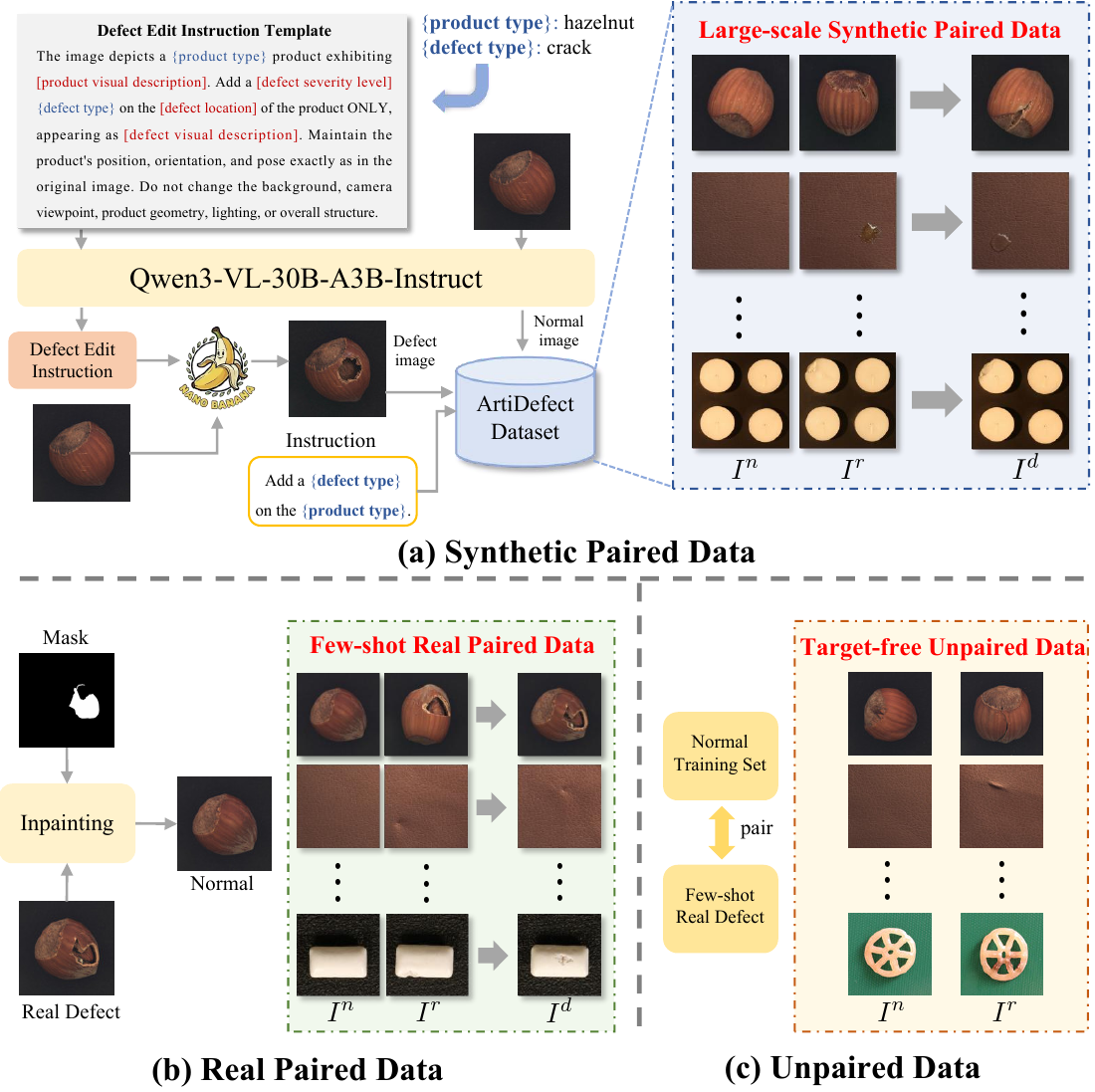}
  \caption{\textbf{Construction pipelines of three types of training data.} (a) Large-scale synthetic paired data are generated with Nano Banana Pro to form ArtiDefect. (b) Few-shot real paired data use an SDXL inpainting model~\cite{podell2023sdxl} to obtain a normal image aligned with each real target defect. (c) Target-free unpaired data combine a normal image with a real reference defect image.}
  \label{fig:training_data}
\end{figure}

\section{Three Types of Training Data}
\label{sec:training_data}

ContextDefect is trained with three types of data that adopt the same in-context input format $\xi=(I^n,I^r,p)$, where $I^n$ is a normal image, $I^r$ is a reference defect image, and $p$ is an editing instruction. Synthetic paired data and few-shot real paired data additionally contain a target defect image $I^d$ spatially aligned with $I^n$, whereas target-free unpaired data only contain $\xi$. Figure~\ref{fig:training_data} summarizes their construction pipeline and representative cases. Additional construction details and filtering procedure are provided in supplementary Appendix~\ref{sec:supp:dataset}.

\subsection{Synthetic Paired Data}
\label{sec:synthetic_paired_data}

To provide sufficient supervision beyond scarce real defects, we construct \textbf{ArtiDefect} using SOTA image editing model Nano Banana Pro, which has rich prior knowledge in industrial defect. We collect normal training images from MVTec AD~\cite{bergmann2019mvtec}, VisA~\cite{zou2022spot}, and Kaputt~\cite{hofer2025kaputt}, and associate each image with product and defect metadata. Given a normal image and a defect edit instruction template instantiated with its metadata, Qwen3-VL-30B-A3B-Instruct~\cite{bai2025qwen3vl} completes image-specific attributes, including product appearance and defect characteristics, to produce a detailed defect edit instruction. Nano Banana Pro edits the normal image according to this instruction, yielding a spatially aligned target defect image $I^d$. A compact instruction $p$ is constructed from the product and defect category labels, and another generated defect image of the same product--defect category is sampled as the reference $I^r$. We denote the resulting ArtiDefect synthetic paired data by $\mathcal{D}_{A}=\{(\xi,I^d)\}$, which can guide the model to learn general defect priors.

We use automatic screening, manual review, and regeneration to control the dataset quality (see Appendix~\ref{sec:supp:dataset}).  ArtiDefect contains 72,828 generated defect images covering 37 product categories and 165 product-specific defect categories. MVTec AD (\emph{resp.}, VisA, Kaputt) contribute 3,629 (\emph{resp.}, 8,659, 60,540) images across 15 (\emph{resp.}, 12, 10) product categories and  48 (\emph{resp.}, 39, 78) defect categories.

\subsection{Few-shot Real Paired Data}
\label{sec:real_paired_data}

Real defect datasets generally do not provide spatially aligned normal counterparts for their defect images. For each selected real defect image $I^d$ with an annotated defect mask, we use an off-the-shelf inpainting model~\cite{podell2023sdxl} to fill the defect region and obtain an aligned normal image $I^n$. We then sample another real defect image from the same product--defect category as the reference $I^r$ and construct the compact instruction $p$. This yields the few-shot real paired data $\mathcal{D}_{P}=\{(\xi,I^d)\}$, which have the same tuple structure as $\mathcal{D}_{A}$ and provide the supervision from real defect images.
\subsection{Target-free Unpaired Data}
\label{sec:unpaired_data}

Real-dataset training splits contain substantially more normal than defect images. To fully exploit these normal images, we pair each normal image $I^n$ with a real reference defect $I^r$ sampled from a same-product defect category and construct instruction $p$. Without an aligned target or mask, this yields target-free unpaired data $\mathcal{D}_{U}=\{\xi\}$. These inputs support unpaired defect prior distillation.

\section{Method}

\subsection{Preliminaries} \label{sec:prelim}
\noindent\textbf{Flow Matching.}
Flow matching learns a conditional velocity field connecting the data and noise distributions~\cite{liu2022flow,lipman2023flow}. Let $p_{\mathrm{data}}$ denote the joint distribution of a data latent $z_0$ and its condition $\xi$, let $p_t$ be the training timestep distribution over $[0,1]$, and let $\mathbf{I}$ be the identity matrix. We draw $(z_0,\xi)\sim p_{\mathrm{data}}$, noise $\epsilon\sim\mathcal{N}(0,\mathbf{I})$, and a timestep $t\sim p_t$. Let $\sigma_t\in[0,1]$ be a monotonic noise schedule with $\sigma_0=0$ and $\sigma_1=1$. Rectified flow defines the linear path:
\begin{equation}
  z_t = (1-\sigma_t) z_0 + \sigma_t \epsilon .
\end{equation}
Its target velocity with respect to $\sigma_t$ is $\partial z_t/\partial\sigma_t=\epsilon-z_0$. Let $v_\theta(z_t,\xi,t)$ denote the velocity predicted by a model with parameters $\theta$, and let $w(t)$ be a timestep-dependent weight. The flow-matching objective is:
\begin{equation}
  \mathcal{L}_{\mathrm{sft}}(\theta;z_0,\xi) =
  \mathbb{E}_{\epsilon,t}
  \left[
  w(t)\left\|v_\theta(z_t,\xi,t)\!-\!(\epsilon\!-\!z_0)\right\|_2^2
  \right].
  \label{eq:flow_matching_loss}
\end{equation}
Sampling integrates the learned field from noise toward the conditional data distribution.

\noindent\textbf{On-Policy Distillation.}
Unlike conventional knowledge distillation on fixed offline states, on-policy distillation (OPD) queries the teacher on student-generated states, reducing the distribution mismatch between training and inference~\cite{Agarwal2023OnPolicyDO,jiang2026dopsd}. Let $f_S$ and $f_T$ denote the student and teacher velocity predictors, respectively. Given condition $\xi$, student sampling produces the trajectory $\tau_S(\xi)=\{z_t^S\}$, where $z_t^S$ is the student state at timestep $t$. We abbreviate their predictions at this state as $v_t^S=f_S(z_t^S,\xi,t)$ and $v_t^T=f_T(z_t^S,\xi,t)$, and let $\operatorname{sg}(\cdot)$ denote stop-gradient. The distillation loss at a student-visited state is:
\begin{equation}
  \mathcal{L}_{\mathrm{opd}}(v_t^S, v_t^T)
  = \left\|v_t^S-\operatorname{sg}(v_t^T)\right\|_2^2.
  \label{eq:opd_loss}
\end{equation}
The OPD objective averages this loss over training conditions and timesteps along student-generated trajectories.

\begin{figure*}[!t]
  \centering
  \includegraphics[width=\textwidth]{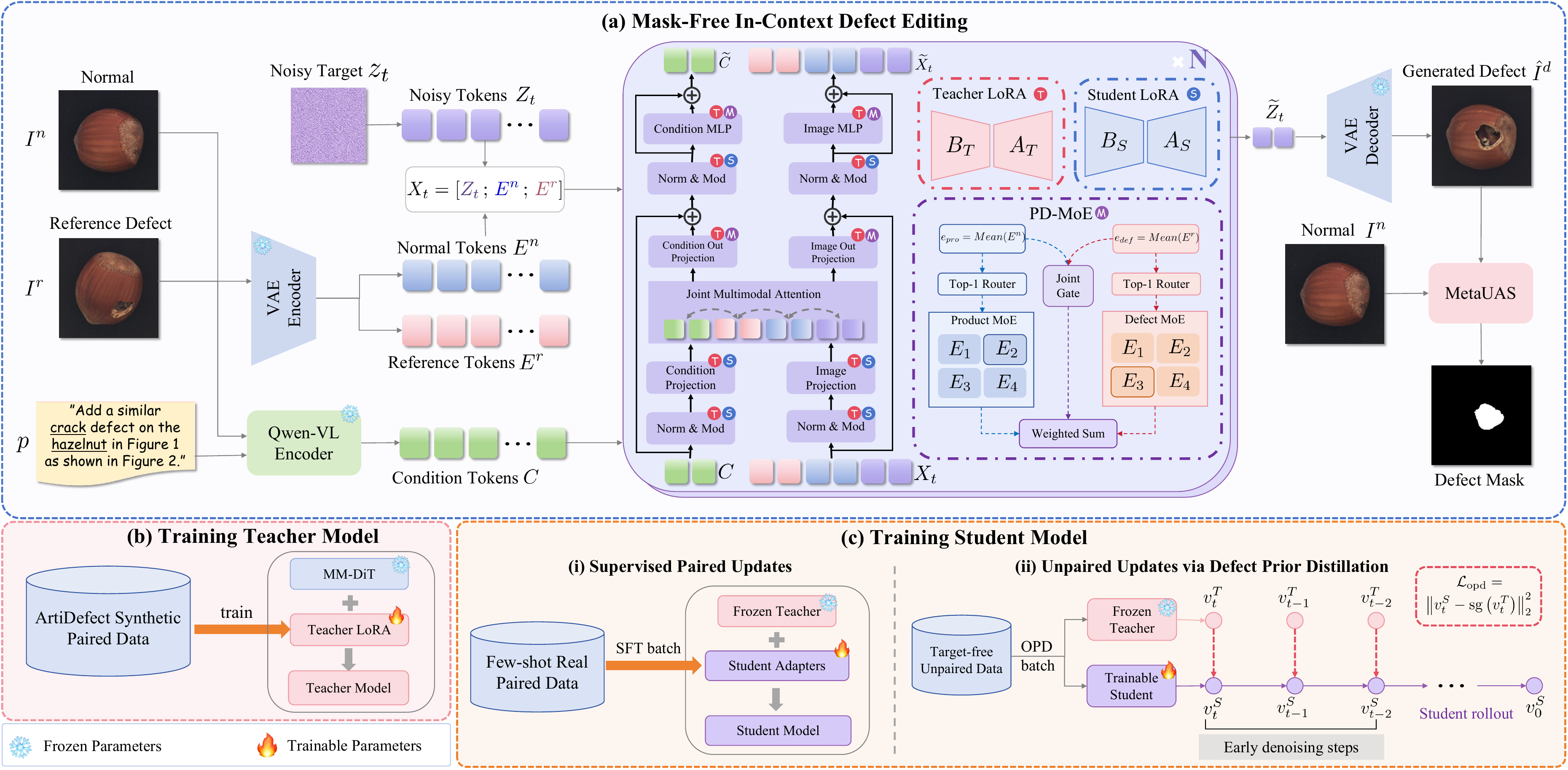}
  \caption{Architecture and training of ContextDefect.
(a) Mask-free in-context defect editing and adapter placements within the dual-stream MM-DiT~\cite{esser2024scaling}. PD-MoE uses pooled normal and reference tokens to select experts from separate banks and a joint gate to combine their low-rank updates. MetaUAS~\cite{gao2025metauas} derives a defect mask from the aligned normal and generated defect images.
(b) Stage 1 trains teacher LoRA on ArtiDefect synthetic pairs to learn broad defect priors.
(c) Stage 2 interleaves SFT on few-shot real pairs and defect prior distillation on target-free unpaired data, updating the same student adapters on a frozen teacher backbone. Distillation aligns teacher and student velocities at the same student-visited states during early denoising.}
  \label{fig:contextdefect_framework}
\end{figure*}

\subsection{Mask-Free In-Context Defect Editing}
\label{sec:in_context_model}
\noindent\textbf{In-Context Defect Editing.}
As shown in Figure~\ref{fig:contextdefect_framework}(a), we formulate defect generation as mask-free in-context defect editing. Given a normal image $I^n$, a reference defect image $I^r$, and an instruction $p$, the multimodal condition is $\xi=(I^n,I^r,p)$. The normal image provides product content and structure, while the reference image provides category-specific appearance and placement cues. The model therefore infers both \emph{what} defect to synthesize and \emph{where} to place it without a defect mask.

\noindent\textbf{Multimodal Encoding and Fusion.}
We use Qwen-Image-Edit-2511~\cite{wu2025qwenimage} as the backbone. Its Qwen-VL encoder jointly encodes $\xi$ into semantic condition tokens $C$, while the VAE encoder maps $I^n$ and $I^r$ to normal tokens $E^n$ and reference tokens $E^r$, respectively. At noise timestep $t$, let $Z_t$ denote the tokens of the noisy target latent $z_t$. The image stream is formed by concatenation:
\begin{equation}
  X_t=[Z_t;E^n;E^r].
\end{equation}
Each MM-DiT block uses modality-specific QKV projections $\mathcal{P}_C$ and $\mathcal{P}_I$ for the condition and image streams:
\begin{equation}
  (Q_C,K_C,V_C)=\mathcal{P}_C(C),
  (Q_I,K_I,V_I)=\mathcal{P}_I(X_t).
\end{equation}
Let $d_h$ denote the attention-head dimension. Joint multimodal attention is computed as:
\begin{equation}
  \mathrm{MMA}(C,X_t)=
  \mathrm{softmax}\!\left(
  \frac{[Q_C;Q_I]\![K_C;K_I]^{\top}}{\sqrt{d_h}}
  \right)\![V_C;V_I].
\end{equation}
This operation enables interaction among $Z_t$, $E^n$, and $E^r$ within the image stream as well as between the image and condition streams. After the stacked MM-DiT blocks, the target-token features are projected to the velocity prediction, and the denoised target latent is decoded by the VAE decoder to obtain the generated defect image $\hat{I}^d$. The QKV, attention-output, MLP-output, and modulation projections in each MM-DiT block serve as the adaptation interfaces for the teacher LoRA, standard student LoRA, and product--defect conditioned LoRA-MoE (PD-MoE) described next.

\subsection{Stage 1: Training Teacher Model} \label{sec:teacher_model}

Few-shot training may overfit limited real targets and reduce defect diversity. To acquire broad defect priors, we first train a teacher model on ArtiDefect synthetic paired data, as shown in Figure~\ref{fig:contextdefect_framework}(b). The resulting teacher transfers these priors to the student through model initialization and defect prior distillation.

Let $\mathcal{D}_{A}$ denote the ArtiDefect synthetic paired data described in Section~\ref{sec:synthetic_paired_data}. The pretrained Qwen-VL encoder, VAE, and MM-DiT weights are frozen. Let $\theta_T$ denote the trainable teacher-LoRA parameters inserted into the modality-specific QKV projections, attention-output projections, MLP-output projections, and modulation layers of each MM-DiT block. Let $z_0^d$ denote the VAE latent of target defect image $I^d$. We optimize $\theta_T$ with the flow-matching objective and denote the optimum by $\theta_T^*$:
\begin{equation}
  \theta_T^* = \operatorname*{arg\,min}_{\theta_T}
  \mathbb{E}_{(\xi,I^d)\sim\mathcal{D}_{A}}
  \left[\mathcal{L}_{\mathrm{sft}}(\theta_T;z_0^d,\xi)\right].
\end{equation}

We merge the learned teacher LoRA $\theta_T^*$ into the frozen MM-DiT, leading to the teacher model $f_T$. This large-scale supervision provides $f_T$ with broad priors over defect appearance, morphology, scale, placement, and material interaction. The teacher model is then frozen for student model training in Stage 2.

\subsection{Stage 2: Training Student Model}

We train the student with interleaved supervised fine-tuning (SFT) on few-shot real paired data and on-policy distillation (OPD) on target-free unpaired data. Both update the same student-adapter parameters throughout Stage 2, combining real-domain supervision with transfer of the teacher's broad defect priors. The teacher learned in Stage 1 remains frozen.

\noindent\textbf{Product--Defect Conditioned LoRA-MoE.}
\label{sec:pd_moe}
Defect editing must preserve product structure while introducing the intended defect characteristics. Sharing one adapter across diverse products and defect types can introduce interference between these requirements. Product--Defect Conditioned LoRA-MoE (PD-MoE) uses the normal image and defect reference to independently select experts from separate banks, encouraging specialization and allowing flexible expert combinations for each input pair.

On the frozen teacher backbone, we introduce student adapters with parameters $\theta_S$: standard LoRA on QKV and modulation projections, and PD-MoE on attention-output and MLP-output projections in both streams.

We mean-pool the normal and reference VAE tokens to obtain $e_{\mathrm{pro}}=\operatorname{Mean}(E^n)$ and $e_{\mathrm{def}}=\operatorname{Mean}(E^r)$. Each adapted projection $\ell$ has two expert banks $b\in\{\mathrm{pro},\mathrm{def}\}$, each containing $K$ low-rank experts. An MLP router computes $q_b^\ell=\operatorname{softmax}(R_b^\ell(e_b))$ from the corresponding descriptor and selects the top-1 expert: $k_b^\ell=\operatorname*{arg\,max}_{i} q_{b,i}^\ell.$
The selected routing probability is retained without renormalization.
To coordinate the two adaptations for each product--defect pair, a joint MLP gate $G^\ell$ predicts their relative weights from both descriptors:
\begin{equation}
 (g_{\mathrm{pro}}^\ell,g_{\mathrm{def}}^\ell)=\operatorname{softmax}(G^\ell([e_{\mathrm{pro}};e_{\mathrm{def}}])).
 \label{eq:bank_gate}
\end{equation}
For an input token $u$ and frozen teacher projection $W_T^\ell$, the adapted output is:
\begin{equation}
 u'=W_T^\ell u+\frac{\alpha}{r}\sum_{b\in\{\mathrm{pro},\mathrm{def}\}}
 g_b^\ell q_{b,k_b^\ell}^\ell B_{b,k_b^\ell}^\ell A_{b,k_b^\ell}^\ell u,
 \label{eq:pd_moe_update}
\end{equation}
where $A$ and $B$ are the selected experts' low-rank factors, $r$ is the expert rank, and $\alpha$ is the LoRA scaling parameter. Each projection has its own parameters, with routing and gate weights shared across all tokens of a sample. All student-adapter parameters are trainable. We initialize their low-rank matrices $B$ to zero, so the student initially reproduces the frozen teacher's outputs.

\noindent\textbf{Supervised Paired Updates.}
Let $\mathcal{D}_{P}$ denote the few-shot real paired data (Section~\ref{sec:real_paired_data}). For a paired batch, we optimize the current student adapters using the flow-matching objective:
\begin{equation} \label{eqn:paired_loss}
  \mathcal{L}_{P}(\theta_S)=
  \mathbb{E}_{(\xi,I^d)\sim\mathcal{D}_{P}}
  \left[\mathcal{L}_{\mathrm{sft}}(\theta_S;z_0^d,\xi)\right].
\end{equation}
Here, $z_0^d$ is the latent of the real target defect image. These updates supply real-domain appearance supervision throughout student training, while the merged teacher weights remain frozen.

\noindent\textbf{Unpaired Updates via Defect Prior Distillation.}
For an unpaired batch from $\mathcal{D}_{U}$ (Section~\ref{sec:unpaired_data}), we apply defect prior distillation to the current student. Without target defect images, the frozen teacher supervises trajectories generated by the student at its current parameter state. Disabling or enabling $\theta_S$ yields $f_T$ or $f_S$, respectively, under the same condition and backbone.

Using OPD (Section~\ref{sec:prelim}), we supervise only early denoising steps, which largely determine defect placement and coarse structure.
For $\xi\sim\mathcal{D}_{U}$, the student first rolls out its trajectory $\tau_S(\xi)=\{z_t^S\}$ from noise. At each selected early step, the frozen teacher and trainable student evaluate the same student-visited state $z_t^S$ under condition $\xi$, giving $v_t^T=f_T(z_t^S,\xi,t)$ and $v_t^S=f_S(z_t^S,\xi,t)$. We average the OPD loss in Equation~\ref{eq:opd_loss} over the early-step set $\mathcal{S}_{e}$:
\begin{equation} \label{eqn:unpaired_loss}
  \mathcal{L}_{U}(\theta_S) =
  \mathbb{E}_{\xi\sim\mathcal{D}_{U}}
  \left[
  \frac{1}{|\mathcal{S}_{e}|}
  \sum_{t\in\mathcal{S}_{e}}
  \mathcal{L}_{\mathrm{opd}}(v_t^S,v_t^T)
  \right].
\end{equation}
Querying the teacher along $\tau_S(\xi)$ aligns distillation with states visited by the current student. Restricting OPD to early denoising transfers teacher priors for defect placement and coarse structure without directly constraining later appearance refinement.

\noindent\textbf{Interleaved Student Training.}
Paired SFT provides real-domain appearance supervision, while unpaired OPD transfers teacher priors across diverse normal--reference pairs, jointly balancing defect realism and diversity.
We interleave paired and unpaired batches in proportion to their dataloader lengths, covering all scheduled updates each epoch. Each update uses a mini-batch estimate of the loss in Equation~\ref{eqn:paired_loss} or~\ref{eqn:unpaired_loss}, and each OPD batch generates a fresh rollout from the current student.

\section{Experiments}

\subsection{Experimental Settings}

\noindent\textbf{Datasets.}
We evaluate on two widely used industrial anomaly benchmarks: MVTec AD~\cite{bergmann2019mvtec} and VisA~\cite{zou2022spot}. Following the few-shot protocol of AnomalyDiffusion~\cite{hu2024anomalydiffusion}, we use the first third of defect images in each category to construct the few-shot real paired data (Section~\ref{sec:real_paired_data}), and reserve the remaining two thirds for evaluation. Training-split normal images form the target-free unpaired data described in Section~\ref{sec:unpaired_data}.

\noindent\textbf{Evaluation Metrics.}
We evaluate different methods from two perspectives: anomaly generation and downstream anomaly inspection. For generation, we measure in-distribution quality with Kernel Inception Distance (KID)~\cite{binkowski2018demystifying} and diversity with intra-cluster LPIPS (IC-LPIPS)~\cite{ojha2021few,zhang2018perceptual}. We report IC-L over the full image and IC-L(a) within the defect region. For inspection, we report image- and pixel-level AUROC, AP, and F1-max, pixel-level PRO, and classification accuracy. Category-wise anomaly detection and localization results are provided in supplementary Appendix~\ref{sec:supp:quantitative}.

\noindent\textbf{Baselines.}
We compare ContextDefect with representative defect generators from three settings: few-shot full-image generation, including DualAnoDiff~\cite{jin2025dual} and SeaS~\cite{dai2025seas}; few-shot mask-guided generation, including AnoGen~\cite{gui2024few}, AnoDiff~\cite{hu2024anomalydiffusion}, MAGIC~\cite{choi2026magic}, and O2MAG~\cite{rao2026o2mag}; and zero-shot mask-guided generation, represented by AnoStyler~\cite{so2026anostyler}. We exclude AnomalyAny~\cite{sun2025unseen} because its dataset-specific prompts are unavailable for faithful reproduction, and omit Anomagic~\cite{jiang2025anomagic} because its cross-modal prompt pairings are not provided. We also omit methods~\cite{lee2026chimera,tong2026cadiff,fan2026udg,xu2025tfidg,zeng2026uniscale,wang2026anomalypreference,zeng2026deco} due to differences in experimental settings and the lack of complete public implementations for faithful reproduction. We use the results of AnoGen, AnoDiff, and DualAnoDiff reported by MAGIC~\cite{choi2026magic}, which follows the same few-shot protocol. For SeaS, MAGIC, O2MAG, and AnoStyler, we evaluate released samples or reproduce results using official code under the same data split and sample budget. Baseline masks are obtained from official releases or generated following the corresponding official procedures. We recompute all IC-L(a) scores.

\noindent\textbf{Implementation Details.}
We use Qwen-Image-Edit-2511 as a frozen backbone at $1024\!\times\!1024$ resolution. The teacher LoRA has rank 256. The student PD-MoE uses two banks of four experts. Both the ordinary student LoRA and PD-MoE experts use rank $r=64$ and scaling parameter $\alpha=64$. Paired SFT and unpaired OPD updates are interleaved in proportion to their dataloader lengths. Each batch produces one optimizer update to the same student adapters. OPD uses 40-step student trajectories and supervises steps $0,2,\ldots,18$ (10 early-stage states). For each benchmark, one unified model covers all products and defect categories and generates 500 defect image--mask pairs per category. Further details appear in supplementary Appendix~\ref{sec:supp:implementation}.

\begin{table}[!t]
  \caption{Comparison of average KID, IC-L, and IC-L(a), reported as MVTec-AD/VisA. KID scores are multiplied by $10^3$.}
  \label{tab:gen_results}
  \centering
  {\small
  \setlength{\tabcolsep}{9.8pt}
  \begin{tabular}{@{}lccc@{}}
    \toprule
    Method & \multicolumn{3}{c}{MVTec-AD / VisA} \\
    \cmidrule(l){2-4}
    & KID$\downarrow$ & IC-L$\uparrow$ & IC-L(a)$\uparrow$ \\
    \midrule
    \multicolumn{4}{c}{\emph{Zero-Shot Mask-Guided Generation}} \\
    \midrule
    AnoStyler$^\dagger$ & 98.97/101.83 & 0.26/0.27 & 0.36/0.32 \\
    \midrule
    \multicolumn{4}{c}{\emph{Few-Shot Mask-Guided Generation}} \\
    \midrule
    AnoGen$^\ast$ & 105.39/106.41 & 0.31/0.30 & 0.42/0.40 \\
    AnoDiff$^\ast$ & 104.01/110.76 & 0.30/0.30 & \underline{0.45}/0.44 \\
    MAGIC$^\dagger$ & \underline{41.36}/82.17 & 0.30/\underline{0.33} & 0.44/\underline{0.46} \\
    O2MAG$^\dagger$ & 48.10/\underline{77.35} & 0.29/0.31 & \underline{0.45}/0.43 \\
    \midrule
    \multicolumn{4}{c}{\emph{Few-Shot Full-Image Generation}} \\
    \midrule
    DualAnoDiff$^\ast$ & 96.82/152.64 & \textbf{0.36}/\textbf{0.43} & 0.41/0.38 \\
    SeaS$^\dagger$ & 108.93/101.32 & \underline{0.34}/0.26 & 0.39/0.35 \\
    \midrule
    ContextDefect & \textbf{26.07}/\textbf{42.49} & 0.31/\underline{0.33} & \textbf{0.48}/\textbf{0.52} \\
    \bottomrule
  \end{tabular}}
\end{table}

\begin{table}[t]
  \caption{Partial anomaly detection and localization results (\%), reported as MVTec-AD/VisA. Full results can be found in supplementary Appendix~\ref{sec:supp:quantitative}. I- (\emph{resp.}, P-) means image-level (\emph{resp.}, pixel-level).}
  \label{tab:detection_localization_results}
  \centering
  {\small
  \setlength{\tabcolsep}{1.55pt}
  \renewcommand{\arraystretch}{1.0}
  \begin{tabular}{@{}lcccc@{}}
    \toprule
    Method & \multicolumn{4}{c}{MVTec-AD / VisA} \\
    \cmidrule(l){2-5}
    & I-AP$\uparrow$ & P-AP$\uparrow$ & P-F1$\uparrow$ & PRO$\uparrow$ \\
    \midrule
    \multicolumn{5}{c}{\emph{Zero-Shot Mask-Guided Generation}} \\
    \midrule
    AnoStyler$^\dagger$ & 95.57/84.13 & 46.61/19.62 & 47.33/27.21 & 78.13/78.20 \\
    \midrule
    \multicolumn{5}{c}{\emph{Few-Shot Mask-Guided Generation}} \\
    \midrule
    AnoGen$^\ast$ & 99.20/85.64 & 64.20/45.41 & 61.60/46.85 & 90.65/87.44 \\
    AnoDiff$^\ast$ & 99.40/81.24 & 74.02/44.48 & 70.14/44.90 & 92.57/84.13 \\
    MAGIC$^\dagger$ & \underline{99.53}/\underline{92.21} & \underline{78.70}/\underline{58.51} & \underline{74.82}/\underline{59.37} & \underline{94.77}/\underline{89.36} \\
    O2MAG$^\dagger$ & 99.12/91.62 & 75.35/45.86 & 71.99/49.75 & 93.27/85.18 \\
    \midrule
    \multicolumn{5}{c}{\emph{Few-Shot Full-Image Generation}} \\
    \midrule
    DualAnoDiff$^\ast$ & 98.64/82.05 & 76.79/49.46 & 72.90/51.03 & 91.32/86.73 \\
    SeaS$^\dagger$ & 99.19/90.24 & 73.78/54.31 & 70.69/55.43 & 92.18/82.75 \\
    \midrule
    ContextDefect & \textbf{99.75}/\textbf{94.37} & \textbf{79.29}/\textbf{62.13} & \textbf{75.05}/\textbf{60.51} & \textbf{95.21}/\textbf{90.36} \\
    \bottomrule
  \end{tabular}}
\end{table}

\begin{table}[t]
  \caption{Anomaly classification accuracy (\%) using ResNet-34~\cite{he2016deep} trained on images synthesized by each method on MVTec-AD and VisA.}
  \label{tab:classification_results}
  \centering
  {\small
  \setlength{\tabcolsep}{0.9pt}
  \begin{tabular*}{\linewidth}{@{\extracolsep{\fill}}lccc@{}}
    \toprule
    Method & MVTec-AD & VisA & Average \\
    \midrule
    \multicolumn{4}{c}{\emph{Zero-Shot Mask-Guided Generation}} \\
    \midrule
    AnoStyler$^\dagger$~\cite{so2026anostyler} & 30.78 & 31.08 & 30.93 \\
    \midrule
    \multicolumn{4}{c}{\emph{Few-Shot Mask-Guided Generation}} \\
    \midrule
    AnoGen$^\ast$~\cite{gui2024few} & 56.92 & 46.75 & 51.84 \\
    AnoDiff$^\ast$~\cite{hu2024anomalydiffusion} & 64.90 & 42.86 & 53.88 \\
    MAGIC$^\dagger$~\cite{choi2026magic} & 70.82 & \underline{62.55} & 66.69 \\
    O2MAG$^\dagger$~\cite{rao2026o2mag} & \underline{73.73} & 62.11 & \underline{67.92} \\
    \midrule
    \multicolumn{4}{c}{\emph{Few-Shot Full-Image Generation}} \\
    \midrule
    DualAnoDiff$^\ast$~\cite{jin2025dual} & 68.50 & 52.14 & 60.32 \\
    SeaS$^\dagger$~\cite{dai2025seas} & 56.89 & 41.35 & 49.12 \\
    \midrule
    ContextDefect & \textbf{82.07} & \textbf{64.24} & \textbf{73.16} \\
    \bottomrule
  \end{tabular*}}
\end{table}

\subsection{Comparison in Anomaly Generation}
\begin{figure}[!tbp]
  \centering
  \includegraphics[width=\linewidth]{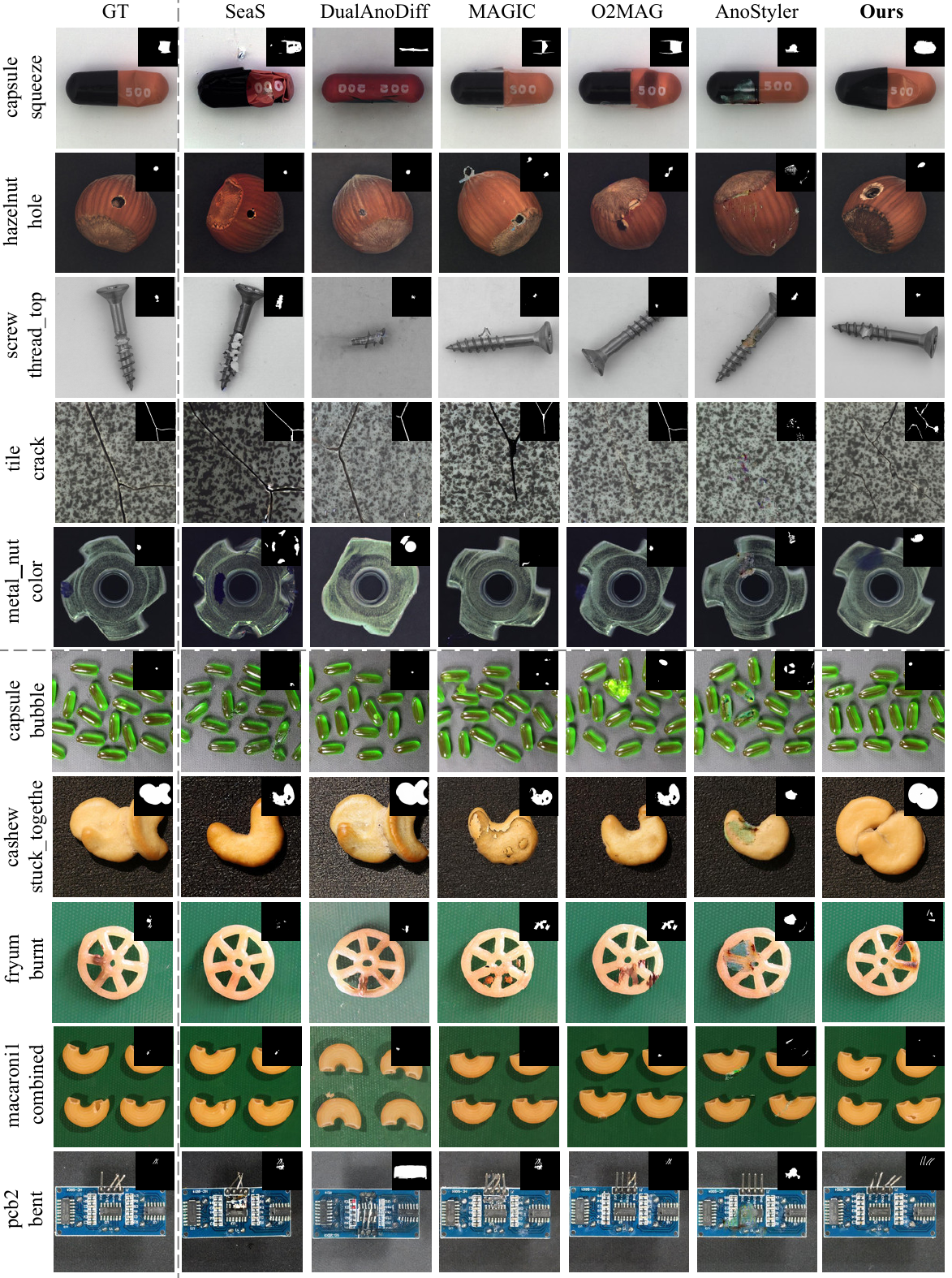}
  \caption{Qualitative comparison on MVTec AD and VisA.
  ContextDefect generates realistic and diverse defects without mask guidance. Additional results are provided in supplementary Appendix~\ref{sec:supp:qualitative}.}
  \label{fig:generation_qualitative}
\end{figure}

Figure~\ref{fig:generation_qualitative} shows representative generated defect image--mask pairs on MVTec AD and VisA. Few-shot full-image methods SeaS~\cite{dai2025seas} and DualAnoDiff~\cite{jin2025dual} may alter normal regions or product structure (e.g., Row 1, 3, and 5), while adaptation to limited real defects can yield repetitive patterns (e.g., Rows 2, 4, and 7). Few-shot mask-guided methods MAGIC~\cite{choi2026magic} and O2MAG~\cite{rao2026o2mag} are sensitive to mask quality and placement, and erroneous masks can produce distorted defects at implausible locations (e.g., Rows 2, 3, and 6). The zero-shot mask-guided AnoStyler~\cite{so2026anostyler} likewise suffers from inaccurate masks and unrealistic appearances. In contrast, ContextDefect requires no masks and generates realistic and diverse defects.

Table~\ref{tab:gen_results} reports KID for fidelity and IC-L and IC-L(a) for diversity.\footnote{Across Tables~1--3, bold and underlined values denote the best and second-best results; $^\dagger$ denotes results evaluated by us and $^\ast$ results from MAGIC~\cite{choi2026magic}. All IC-L(a) scores in Table 1 are recomputed.} ContextDefect achieves the lowest KID on both MVTec AD and VisA, indicating the closest alignment with real defect distributions. Although its IC-L is not the highest, this metric also captures unintended changes outside defect regions. Methods such as DualAnoDiff and SeaS may alter normal content, artificially increasing IC-L without improving defect diversity. In contrast, ContextDefect effectively preserves normal regions, preventing such irrelevant variations from being counted as diversity. IC-L(a) measures only defect regions, removing this interference. ContextDefect achieves the highest score on both datasets, confirming defect diversity rather than changes to normal content.

\subsection{Comparison in Anomaly Inspection}

\noindent\textbf{Anomaly detection and localization.}
We evaluate generated defects for anomaly detection and localization by training a U-Net~\cite{ronneberger2015unet} on each method's image--mask pairs and testing it on the corresponding real test set. Due to space constraints, we report only representative metrics. Complete results are provided in supplementary Appendix~\ref{sec:supp:quantitative}. As shown in Table~\ref{tab:detection_localization_results}, ContextDefect achieves the best results across all reported metrics on both datasets. Its high I-AP indicates reliable image-level discrimination, while the strong P-AP, P-F1, and PRO scores show that the generated defect and mask provide effective pixel-level supervision and region coverage.

\noindent\textbf{Anomaly classification.}
We further evaluate downstream utility through anomaly classification. A ResNet-34~\cite{he2016deep} is trained on generated defect images and tested on real defects from MVTec AD and VisA. As shown in Table~\ref{tab:classification_results}, ContextDefect achieves the highest accuracy on both datasets. Relative to the strongest baselines, it improves accuracy by 11.31\% and 2.70\% on MVTec AD and VisA, respectively, and by 7.72\% on average, demonstrating realistic, discriminative defect generation.

\subsection{Ablation Study}

In Table~\ref{tab:ablation}, we conduct ablation studies to prove the effectiveness of our model design. Each variant uses 500 image--mask pairs per category and the same evaluation protocol.

In row 1, the poor performance of teacher model in stage 1 shows the necessity of adapting to student model (row 1 \emph{v.s.} row 7). In row 2, training solely on few-shot real data without teacher guidance yields lower diversity and inspection scores than the full model (row 7), highlighting the benefit of teacher-guided adaptation, while the low KID likely reflects few-shot overfitting.
In rows 3 and 4, we retain the two-stage training framework but remove OPD and teacher initialization, respectively, showing that both forms of teacher guidance contribute to the final performance.

In Rows 5--7, we compare our designed PD-MoE with standard LoRA, Simple LoRA-MoE with one expert bank (Sim-MoE), under the same training pipeline. In detail, Sim-MoE uses a router to select LoRA experts from a single shared bank for joint product and defect adaptation. The comparison justifies the advantage of our designed PD-MoE.
Further ablations and an analysis of PD-MoE are provided in supplementary Appendix~\ref{sec:supp:ablations}.

\begin{table}[!tbp]
  \caption{Ablation of ContextDefect training stages and model designs, averaged over MVTec AD and VisA. KID is scaled by $10^3$, P-AP and Acc. are in \%, and best results are bold.}
  \label{tab:ablation}
  \centering
  {\small
  \setlength{\tabcolsep}{0.5pt}
  \begin{tabular}{@{}c l c c c c c c c@{}}
    \toprule
    & & \multicolumn{1}{c}{Stage 1}
    & \multicolumn{2}{c}{Stage 2}
    & \multicolumn{2}{c}{Generation}
    & \multicolumn{2}{c}{Inspection} \\
    \cmidrule(lr){3-3}\cmidrule(lr){4-5}
    \cmidrule(lr){6-7}\cmidrule(lr){8-9}
    Row & \hspace{2pt}Variant & $\mathcal{D}_{A}$ & $\mathcal{D}_{P}$ & $\mathcal{D}_{U}$
    & KID$\downarrow$ & IC-L(a)$\uparrow$
    & P-AP$\uparrow$ & Acc.$\uparrow$ \\
    \midrule
    1 & Teacher only
    & $\checkmark$ &  &  & 60.73 & 0.41 & 55.42 & 58.36 \\
    2 & Real SFT only
    &  & $\checkmark$ &  & \textbf{26.91} & 0.37 & 59.18 & 61.52 \\
    3 & \shortstack[l]{w/o OPD}
    & $\checkmark$ & $\checkmark$ &  & 31.84 & 0.45 & 64.23 & 68.67 \\
    4 & w/o initialization
    & $\checkmark$ & $\checkmark$ & $\checkmark$ & 29.12 & 0.44 & 65.74 & 66.98 \\
    5 & w/o PD-MoE
    & $\checkmark$ & $\checkmark$ & $\checkmark$ & 40.47 & 0.47 & 67.95 & 69.06 \\
    6 & Sim-MoE
    & $\checkmark$ & $\checkmark$ & $\checkmark$ & 43.65 & 0.45 & 67.51 & 70.83 \\
    7 & ContextDefect
    & $\checkmark$ & $\checkmark$ & $\checkmark$ & 34.28 & \textbf{0.50} & \textbf{70.71} & \textbf{73.16} \\
    \bottomrule
  \end{tabular}}
\end{table}

\begin{figure}[!tbp]
  \centering
  \includegraphics[width=0.9\linewidth]{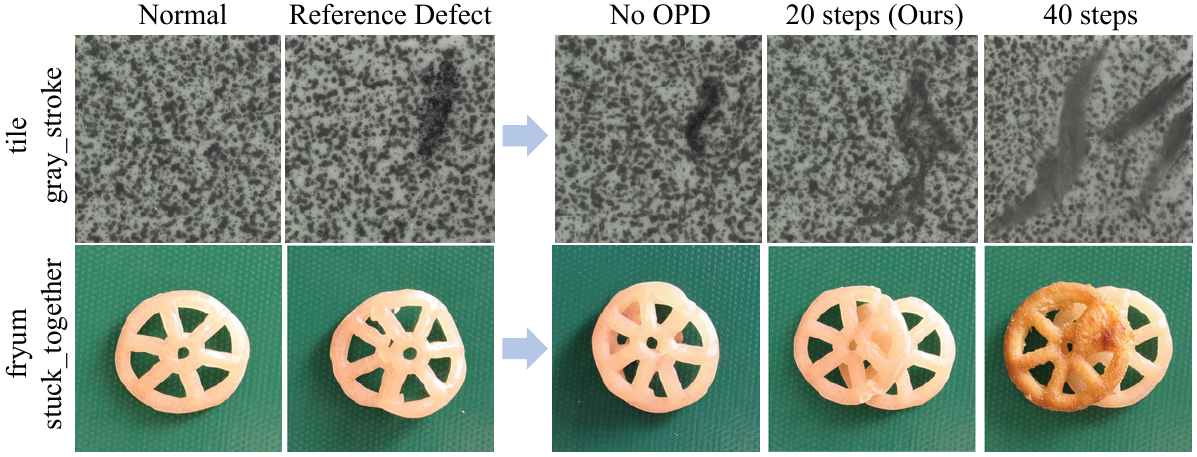}
  \captionof{figure}{Qualitative ablation of the OPD supervision window. Supervising 10 states in the first 20 steps introduces moderate defect variation while preserving real-domain appearance. Removing OPD causes few-shot overfitting, while full 40-step supervision distorts appearance.}
  \label{fig:opd_step_ablation}
\end{figure}

We further examine the OPD supervision window. As shown in Figure~\ref{fig:opd_step_ablation}, without OPD, the model overfits scarce real pairs. Supervising 10 states within the first 20 sampling steps produces moderate defect variations while preserving real-domain appearance. Extending supervision across the full 40-step trajectory over-constrains late-stage refinement, exaggerating the tile defect and unrealistically shifting the fryum color. Further analysis is provided in supplementary Appendix~\ref{sec:supp:opd_steps}.

\section{Conclusion}

In this work, we have proposed ContextDefect, which avoids inference-time defect masks while preserving normal product regions through in-context editing with PD-MoE. To support realistic and diverse generation from scarce real examples, we learn broad defect priors from ArtiDefect and transfer them through defect prior distillation on target-free unpaired data, interleaved with supervision on few-shot real pairs. Results on MVTec AD and VisA demonstrate the effectiveness of our approach for defect generation and downstream industrial inspection, supporting data augmentation with limited real defect samples.

\clearpage
{
    \small
    \bibliographystyle{ieeenat_fullname}
    \bibliography{main}
}

\clearpage
\maketitlesupplementary
\appendix
\section*{Overview}
\label{sec:supp:overview}

This supplementary material provides additional details and results. It is organized as follows:
Appendix~\ref{sec:supp:dataset} provides additional training-data construction
details; Appendix~\ref{sec:supp:opd_steps} analyzes the choice of OPD
supervision steps; Appendix~\ref{sec:supp:implementation} records additional
implementation details, inference time, and memory usage; Appendix~\ref{sec:supp:ablations} presents further
ablations and PD-MoE weight and routing analyses;
Appendices~\ref{sec:supp:quantitative} and
\ref{sec:supp:qualitative} provide more quantitative and qualitative
results, respectively; Appendix~\ref{sec:supp:backbone_selection} discusses
the choice of in-context image-editing backbone; and
Appendix~\ref{sec:supp:limitations} discusses the limitations of our method.

\section{Additional Training-Data Construction Details}
\label{sec:supp:dataset}

\subsection{ArtiDefect Synthetic Paired Data}
\label{sec:supp:synthetic_paired_data}

ArtiDefect is constructed from normal training images collected from MVTec
AD~\cite{bergmann2019mvtec}, VisA~\cite{zou2022spot}, and
Kaputt~\cite{hofer2025kaputt}. We retain the product-specific defect taxonomy
of each source rather than merging semantically similar labels across
datasets. This taxonomy defines the valid defect categories for each product
and is used during instruction generation.

\noindent\textbf{Image-Grounded Defect Edit Instruction Generation.}
For each normal image in the training set, we first identify its product category and
enumerate the defect categories defined for that product, excluding the
normal label (e.g., \texttt{good}). Category identifiers are
converted to readable phrases by replacing underscores with spaces. We then
uniformly sample one valid defect category for the image. Thus, every normal
image produces one product--defect assignment, while different images of the
same product can be assigned different defect types.

\begin{figure}[!t]
  \centering
  \includegraphics[width=\columnwidth]{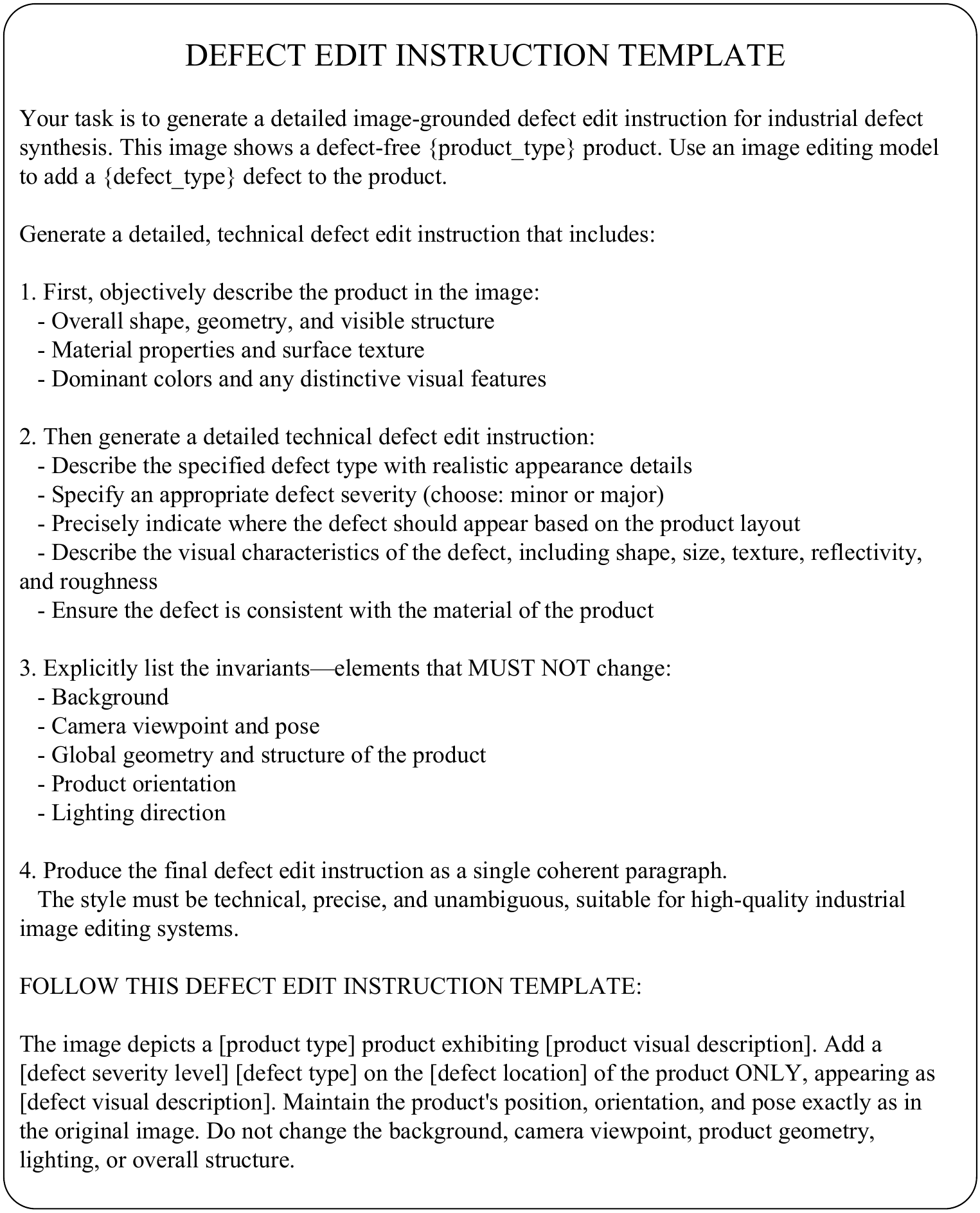}
  \caption{Defect Edit Instruction Template provided to Qwen3-VL. The
  \texttt{product\_type} and \texttt{defect\_type} placeholders are replaced
  with dataset metadata.}
  \label{fig:supp:qwen_prompt}
\end{figure}

\begin{figure*}[!t]
  \centering
  \includegraphics[width=\textwidth]{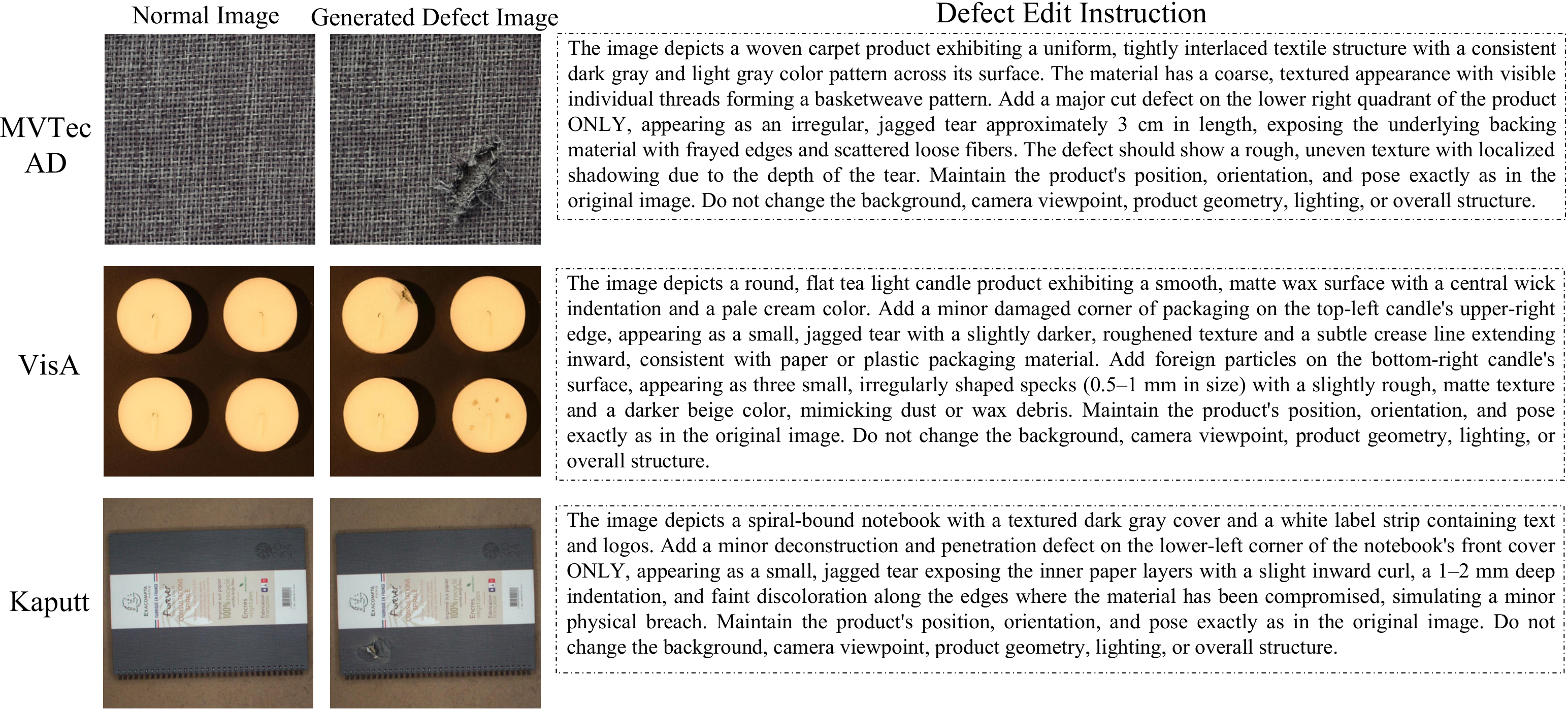}
  \caption{ArtiDefect cases. Each row shows a source normal
  image, its generated defect image, and the corresponding image-grounded
  defect edit instruction.}
  \label{fig:supp:artidefect_examples}
\end{figure*}

The product and sampled defect labels are inserted into the Defect Edit
Instruction Template shown in Fig.~\ref{fig:supp:qwen_prompt}. The normal
image and the formatted template are combined into a single user message for
Qwen3-VL-30B-A3B-Instruct~\cite{bai2025qwen3vl}. No defect image, mask,
bounding box, or manually specified defect location is provided at this
stage. Qwen3-VL first describes the product geometry, material, surface
texture, color, and other visible characteristics. It then determines a
plausible defect severity and location and specifies the defect shape, size,
texture, reflectivity, and roughness while keeping the background, camera
viewpoint, product geometry, orientation, and lighting unchanged. The final
output is retained as a single image-grounded defect edit instruction, with
generation limited to 600 new tokens.

\noindent\textbf{Synthetic Defect Editing.}
We provide Nano Banana Pro with the normal image and the generated defect edit
instruction, without any defect mask, bounding box, or manually specified
location. Generation uses the Nano Banana Pro at 1K resolution. The returned
image is treated as a candidate synthetic target $I^d$ paired with its source
normal image $I^n$. Normal--defect
pairs and their corresponding defect edit instructions are
shown in Fig.~\ref{fig:supp:artidefect_examples}.

\noindent\textbf{Quality Control and Filtering.}
Before constructing training tuples, we filter the generated normal--defect
pairs through automatic screening and selective manual review.

\emph{Automatic screening.}
We use Qwen3-VL-30B-A3B-Instruct~\cite{bai2025qwen3vl} to assess whether each
candidate satisfies the editing requirements. Given the source normal image,
the generated defect image, and the editing instruction, the model checks
whether the edit (i) introduces a visible defect consistent with the assigned
category; (ii) preserves the background, viewpoint, and product content outside
the intended edit; and (iii) exhibits plausible defect placement, scale, and
material appearance without severe rendering artifacts. Candidates that pass
this screening are retained directly.

\emph{Manual review and regeneration.}
Only candidates that fail automatic screening undergo manual review against
the same criteria. Candidates accepted by manual review are retained, while
those rejected are regenerated from the same normal image for the assigned
defect category. Each regenerated candidate undergoes the same screening
procedure, with manual review required only if automatic screening fails.
We allow up to two additional generation attempts beyond the initial generation;
pairs that remain rejected after manual review are then discarded. Both training
targets and reference images are drawn exclusively from the retained candidates.

\noindent\textbf{In-Context Tuple Construction.}
For each retained aligned pair $(I^n,I^d)$, we randomly sample a different
retained synthetic defect image from the same product--defect category as the reference $I^r$.
The reference provides category-specific cues about defect appearance and
plausible placement. The textual instruction $p$ is deterministically
constructed from the product and defect labels using the following template:
\begin{quote}
Add a similar \{defect type\} defect on the \{product type\} in Figure 1 as
shown in Figure 2.
\end{quote}
Here, Figure 1 and Figure 2 refer to the target normal image and reference
defect image in the multi-image input, respectively.
All three types of training data use this in-context input format.

\noindent\textbf{Dataset Statistics.}
After quality filtering, ArtiDefect contains 72,828 normal--defect pairs covering
37 product types and 165 source-specific defect types.
Table~\ref{tab:supp:dataset_statistics} summarizes the statistics by source dataset.

\begin{table}[htbp]
  \caption{ArtiDefect statistics by source dataset.}
  \label{tab:supp:dataset_statistics}
  \centering
  {\small
  \setlength{\tabcolsep}{3.5pt}
  \begin{tabular}{@{}lrrrr@{}}
    \toprule
    Source & Samples & Products & Defects & Proportion \\
    \midrule
    MVTec AD & 3,629 & 15 & 48 & 4.98\% \\
    VisA & 8,659 & 12 & 39 & 11.89\% \\
    Kaputt & 60,540 & 10 & 78 & 83.13\% \\
    \midrule
    Total & 72,828 & 37 & 165 & 100.00\% \\
    \bottomrule
  \end{tabular}}
\end{table}

\subsection{Few-shot Real Paired Data}
\label{sec:supp:real_pairs}

Following the few-shot protocol used in the main paper, we sort the available
defect images within each product--defect category and retain only the first
one-third for training, while reserving the remaining two-thirds for
evaluation. For every retained target defect image $I^d$, we use its annotated
mask and Stable Diffusion XL Inpainting~\cite{podell2023sdxl} to reconstruct a
spatially aligned normal image $I^n$. The image and mask are resized to
$1024\!\times\!1024$ for inpainting with a product-specific prompt. The mask
is used only in this offline construction step and is never provided to
ContextDefect.

Each inpainted normal image is matched to its target defect image by filename.
Each aligned normal--defect pair is then paired once with every defect image
from the same product--defect category, producing one training tuple for each
reference image. These tuples follow the in-context input format described in
Appendix~\ref{sec:supp:synthetic_paired_data}. This process yields 2,930 paired
tuples on MVTec AD and 3,557 on VisA.

Finally, we create two geometry-augmented copies of every tuple using random
flips, rotations, and their combinations. The same transformation is applied
to $I^n$ and $I^d$ to preserve their pixel-level correspondence, whereas
$I^r$ is transformed independently. Including the original data, this increases
the dataset size to 8,790 tuples on MVTec AD and 10,671 on VisA.

\subsection{Target-free Unpaired Data}
\label{sec:supp:unpaired_data}

We construct the target-free unpaired data from all normal images in the
training split. For each normal image, we collect the defect types available
for the same product from the few-shot reference pool described in
Appendix~\ref{sec:supp:real_pairs}. We uniformly sample one defect type and
then randomly select one real defect image of that type as the reference. The
corresponding instruction is obtained from the same product--defect mapping
used for the paired data, so the resulting tuple follows the common
in-context input format.

Each normal image forms exactly one tuple. These tuples contain neither a
target defect image nor a defect mask and are used for on-policy defect prior
distillation rather than supervised paired training. We apply no data
augmentation, resulting in 3,629 target-free unpaired tuples on MVTec AD and
8,659 on VisA.

\section{Analysis of OPD Supervision Steps}
\label{sec:supp:opd_steps}

\begin{figure*}[!t]
  \centering
  \includegraphics[width=\textwidth]{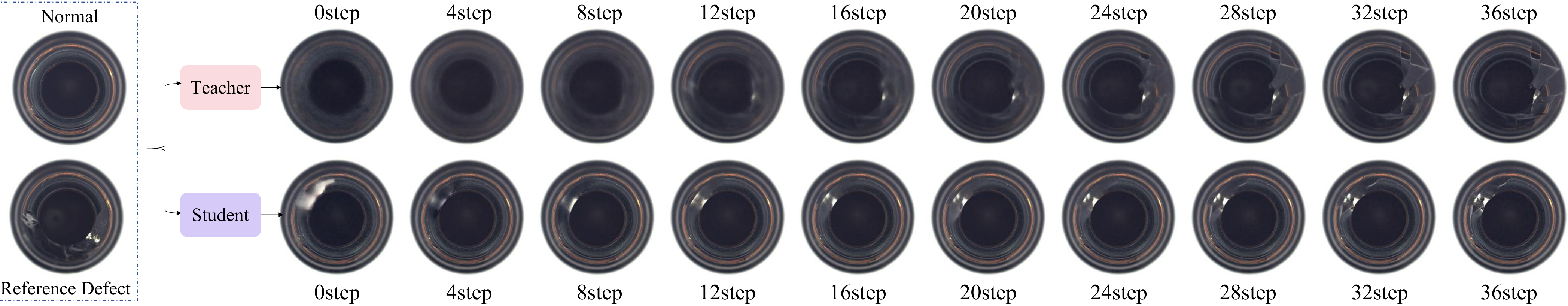}
  \caption{Denoising trajectories of the teacher and the  SFT-only
  student under the same input condition and initial noise. The SFT-only
  student is trained only on few-shot real paired data without OPD. Each column
  visualizes the decoded $\hat{z}_{0\mid t_j}$ prediction at the indicated sampling step $j$.}
  \label{fig:supp:opd_trajectories}
\end{figure*}

To analyze where teacher supervision is most useful, we compare the teacher
with a student initialized from it and trained only on few-shot real pairs
(SFT-only). Given the same inputs and initial noise, we decode their predicted
clean latents $\hat{z}_{0\mid t_j}$ at sampling steps $j=0,4,8,\ldots,36$
(Fig.~\ref{fig:supp:opd_trajectories}). Here, $j$ counts from zero, and $t_j$
is the corresponding noise timestep. The SFT-only student exhibits
some overfitting to the scarce real pairs, resulting in limited defect
variation. The first 20 denoising steps mainly determine defect location and
coarse shape. Benefiting from the broad defect priors learned from ArtiDefect,
the teacher provides more varied location and shape hypotheses at these steps.
Its supervision can therefore guide the student beyond the overfitted patterns
and improve defect diversity. Later steps increasingly refine
material-specific texture, color, and other appearance details. Because the
teacher is trained in the synthetic domain, its late-stage prediction may
deviate from the appearance of real defects and thus we leave this
refinement to the real-domain student. Based on this observation, we apply OPD
supervision at 10 states within the first 20 sampling steps, transferring diverse
coarse defect priors while preserving the student's real-domain fidelity.

\section{Additional Implementation Details}
\label{sec:supp:implementation}

\subsection{Method and Training Details}
\label{sec:supp:method_training}

\noindent\textbf{Mask-Free In-Context Defect Editing.}
ContextDefect uses Qwen-Image-Edit-2511~\cite{wu2025qwenimage} as the frozen
backbone. For paired training, each record stores the target defect image as the
training target and supplies the ordered context images
$[I^n,I^r]$, together with instruction $p$, to the editing pipeline. For
target-free unpaired training, only $[I^n,I^r]$ and $p$ are required. No defect
mask is passed to the model in either training or inference. All images are
converted to RGB and resized to $1024\!\times\!1024$ with a maximum pixel budget
of $1024^2$. We enable the Qwen-Image-Edit-2511 \texttt{zero\_cond\_t} option
during paired SFT and inference.

At inference, we load the teacher LoRA and then attach the trained student
adapters (standard LoRA and PD-MoE). The normal and reference images are provided in the same
order used during training. We generate at $1024\!\times\!1024$ resolution with
40 denoising steps and bfloat16 precision. Images generated by ContextDefect are used directly,
without sample filtering or image post-processing.

\noindent\textbf{Stage 1: Training Teacher Model.}
We freeze the Qwen-VL encoder, VAE, and MM-DiT backbone and train a rank-256
teacher LoRA on ArtiDefect synthetic paired data using the flow-matching
objective. Its scaling parameter is $\alpha=256$ and its dropout rate is zero. The
LoRA is inserted into the condition- and image-stream QKV projections
(\texttt{to\_q}, \texttt{to\_k}, \texttt{to\_v}, \texttt{add\_q\_proj},
\texttt{add\_k\_proj}, and \texttt{add\_v\_proj}), attention-output projections
(\texttt{to\_out.0} and \texttt{to\_add\_out}), MLP-output projections
(\texttt{img\_mlp.net.2} and \texttt{txt\_mlp.net.2}), and modulation
projections (\texttt{img\_mod.1} and \texttt{txt\_mod.1}). The teacher is
optimized for 50,000 steps. Its learned LoRA is subsequently fused into the
MM-DiT and kept frozen when constructing the student.

\noindent\textbf{Stage 2: Training Student Model.}
On the frozen teacher backbone, we train standard LoRA on QKV and modulation
projections and PD-MoE on attention-output and MLP-output projections.
Each PD-MoE bank uses mean-pooled VAE tokens from its conditioning image
(normal or reference) to select one of four rank-64 experts. A joint gate
combines the two selected updates. We initialize the low-rank output matrices
$B$ to zero so the student initially matches the teacher.

For each benchmark, we train one student across all product and defect
categories. We interleave SFT on few-shot real pairs with OPD on target-free
unpaired inputs in proportion to the two dataloader lengths. Each batch updates
the same student adapters without additional loss weighting. OPD averages the
velocity loss over 10 states indexed by $\mathcal{J}_e=\{0,2,\ldots,18\}$
in a 40-step rollout, with $\mathcal{S}_e=\{t_j:j\in\mathcal{J}_e\}$.
Noise timesteps $t_j$ decrease during sampling; student states are detached between steps.

We train on four NVIDIA RTX PRO 6000 GPUs with bfloat16 precision and gradient
checkpointing.

\subsection{Experimental Details}
\label{sec:supp:experimental_details}

We use the same few-shot split and evaluation set described in the main paper.
For AnoStyler~\cite{so2026anostyler}, we reproduce the MVTec AD and VisA
results using its official inference code. For MAGIC~\cite{choi2026magic}, we
use the official training and inference code on both datasets. For
O2MAG~\cite{rao2026o2mag}, we evaluate its released generated samples on
MVTec AD and use its official inference code to reproduce the VisA results.
For SeaS~\cite{dai2025seas}, we evaluate the released generated samples on
both datasets.

On both MVTec AD and VisA, our MAGIC reproduction and our
evaluation of the released SeaS samples do not exactly match the values
reported in MAGIC, with several metrics being lower under our evaluation
pipeline. For example, on MVTec AD, the pixel-level AP of MAGIC is 78.70
(81.99 in the original paper), while the PRO of SeaS is 92.18 (94.42 in the
original paper). On VisA, the corresponding PRO of MAGIC is 89.36 (92.06 in
the original paper), and the pixel-level AP of SeaS is 54.31 (69.60 in the
original paper). We therefore report the values produced by our unified
evaluation pipeline, using 500 generated defect images per defect type for
every baseline evaluated by us and ContextDefect. The AnoGen,
AnomalyDiffusion, and DualAnoDiff results are taken from MAGIC under the same
few-shot protocol.

For defect generation, we evaluate fidelity using KID~\cite{binkowski2018demystifying}
and diversity using IC-L and IC-L(a)~\cite{ojha2021few,zhang2018perceptual}.
KID is the unbiased polynomial-kernel MMD between Inception-V3 features of
generated and real defects. We average ten random subsets and report the score
multiplied by $10^3$; lower is better. For IC-L, each generated image is first
assigned to its nearest real reference defect using VGG-based LPIPS. We then
compute all pairwise LPIPS distances among at most 50 generated images in each
cluster and average over clusters; higher values indicate greater diversity.
IC-L(a) follows the same procedure but operates only on masked defect regions:
we crop the tight defect bounding box, set pixels outside the mask to zero, and
resize the crop to $256\!\times\!256$ before computing LPIPS. This removes
diversity caused by changes to normal regions. All three metrics are computed
per defect type and macro-averaged across products.

For anomaly detection and localization, we train a U-Net~\cite{ronneberger2015unet}
on the generated image--mask pairs and normal training images, resize inputs to
$256\!\times\!256$, and evaluate on the remaining real test images. The U-Net
is trained for 200 epochs with batch size 16, Focal Loss, and Adam at an initial
learning rate of $10^{-4}$. We report image- and pixel-level AUROC, AP, and
F1-max, together with pixel-level PRO. For anomaly classification, we train an
ImageNet-pretrained ResNet-34~\cite{he2016deep} for 30 epochs with batch size 8,
cross-entropy loss, and the same optimizer and initial learning rate. For both
downstream models, the learning rate is multiplied by 0.2 at 80\% and 90\% of
training. Classification accuracy is evaluated on the remaining two-thirds of
real defect images. The complete detection and localization
results are reported in Appendix~\ref{sec:supp:quantitative}.

\subsection{Inference Time and Peak VRAM}
\label{sec:supp:efficiency}

Table~\ref{tab:supp:efficiency} reports per-image generation time and peak
VRAM measured on a single NVIDIA RTX PRO 6000 GPU, using each method's
default resolution and inference settings. ContextDefect uses
$1024\!\times\!1024$ by default, compared with $256\!\times\!256$ or
$512\!\times\!512$ for the baselines. We additionally report ContextDefect
at $512\!\times\!512$.

At its default resolution, ContextDefect has higher inference time and peak
VRAM usage than the baselines, but requires no input masks. For baselines
using learned mask generators, the comparison excludes training these
generators and synthesizing input masks. O2MAG~\cite{rao2026o2mag} also requires 500 steps of
Anomaly-Guided Optimization (AGO) for a new reference defect image. Including
this optimization, generating the first image takes 136\,s. The 28\,s in
Table~\ref{tab:supp:efficiency} excludes this per-reference optimization.

We generate the synthetic dataset offline before training downstream defect
detectors. In this data augmentation setting, the generation time is acceptable
because defect realism and diversity take priority over generation speed.

\begin{table}[!t]
  \caption{Generation time per image and peak VRAM measured on a
  single NVIDIA RTX PRO 6000 GPU.}
  \label{tab:supp:efficiency}
  \centering
  {\small
  \setlength{\tabcolsep}{3pt}
  \begin{tabular}{@{}lccc@{}}
    \toprule
    Method & Resolution & \shortstack{Time\\(s)} & \shortstack{Peak VRAM\\(GiB)} \\
    \midrule
    AnoStyler~\cite{so2026anostyler} & $512\!\times\!512$ & 70 & 20 \\
    AnoGen~\cite{gui2024few} & $512\!\times\!512$ & 5 & 12 \\
    AnoDiff~\cite{hu2024anomalydiffusion} & $256\!\times\!256$ & 7 & 16 \\
    MAGIC~\cite{choi2026magic} & $512\!\times\!512$ & 20 & 25 \\
    O2MAG~\cite{rao2026o2mag} & $512\!\times\!512$ & 28 & 30 \\
    DualAnoDiff~\cite{jin2025dual} & $512\!\times\!512$ & 32 & 13 \\
    SeaS~\cite{dai2025seas} & $512\!\times\!512$ & 10 & 20 \\
    \midrule
    ContextDefect & $512\!\times\!512$ & 75 & 52 \\
    ContextDefect & $1024\!\times\!1024$ & 105 & 66 \\
    \bottomrule
  \end{tabular}}
\end{table}

\section{Additional Ablation Studies}
\label{sec:supp:ablations}

The main paper quantitatively ablates the individual training components and
qualitatively analyzes the number of OPD supervision steps. We provide the
complementary qualitative component ablations and quantitative OPD-step
analysis below, followed by teacher-data-source ablations and PD-MoE
weight and routing analyses on MVTec AD.
The component and OPD-step ablations use the same target-domain splits,
sampling settings, and evaluation protocol as the full model.

\subsection{Qualitative Component Ablations}

\begin{figure}[!t]
  \centering
  \includegraphics[width=0.96\linewidth]{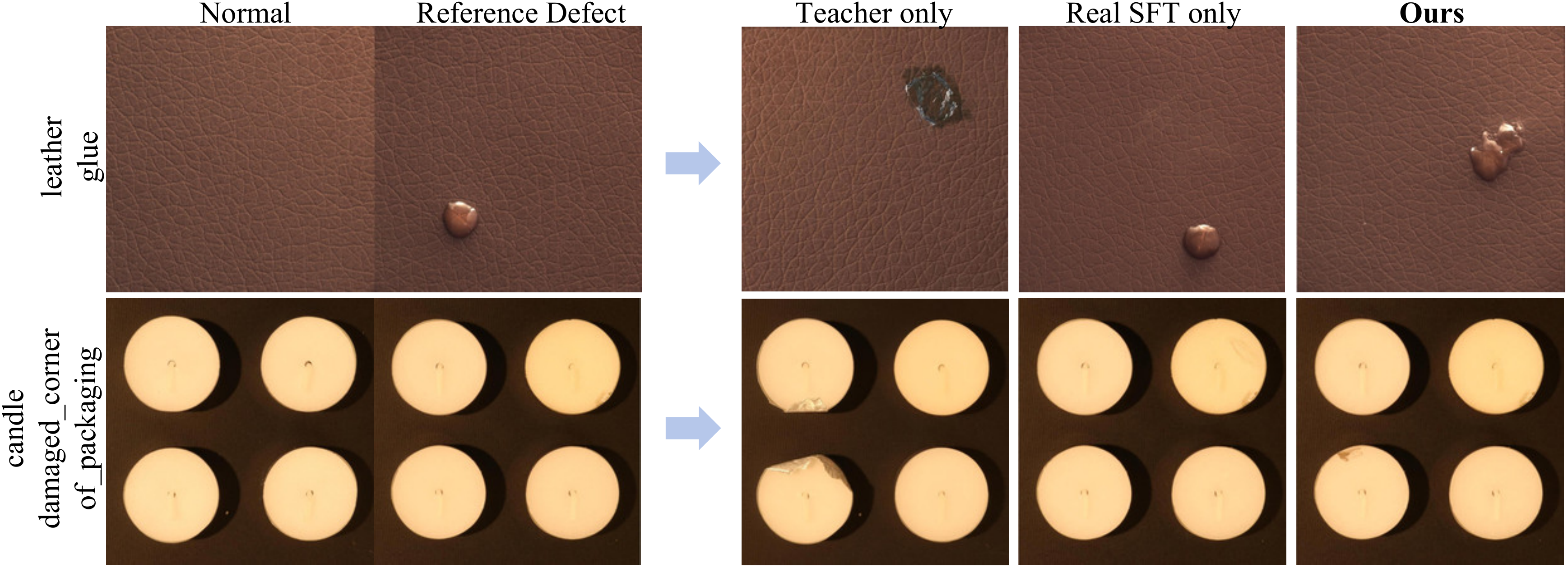}
  \caption{Qualitative comparison of Teacher only, Real SFT only, and Ours.
  Teacher only may deviate from real defect appearances, while Real SFT only
  tends to reproduce limited reference patterns. Ours generates plausible
  variations while retaining real-domain appearance.}
  \label{fig:supp:teacher_real_sft}
\end{figure}

\noindent\textbf{Teacher Prior and Real-Domain Adaptation.}
We first compare Teacher only, Real SFT only, and the full model in
Fig.~\ref{fig:supp:teacher_real_sft}. The teacher-only model acquires broad
defect priors from ArtiDefect, but its synthetic-domain knowledge can produce
defects inconsistent with real appearances, such as the dark irregular glue
defect and excessive candle-package damage. In contrast, the real-SFT-only
model closely reproduces the limited reference patterns, indicating few-shot
overfitting. Ours combines the teacher's broader prior with real-domain
adaptation, producing plausible defects with moderate changes in shape and
placement while retaining realistic appearance.

\noindent\textbf{Teacher-to-Student Initialization.}
Figure~\ref{fig:supp:initialization_ablation} evaluates teacher-to-student
initialization.
Without this initialization, the teacher and student start from substantially
different defect priors and domains. Consequently, the student-generated
states can fall outside the region where the teacher provides compatible
predictions, making its OPD supervision difficult to transfer effectively. As
shown by the cable-swap and bent-pcb cases, this mismatch produces
defect appearances or structures inconsistent with the reference. Initializing
the student with the teacher LoRA places both models in a shared prior space
before real-domain adaptation, thereby reducing their domain gap and making
subsequent on-policy supervision more effective.

\noindent\textbf{PD-MoE Adaptation.}
Finally, Fig.~\ref{fig:supp:moe_ablation} compares standard LoRA,
Simple LoRA-MoE with one expert bank (Sim-MoE), and PD-MoE (Ours) under the
same training procedure. LoRA adds a defect to the screw head instead of
the intended neck region, and generates a dark spot resembling
a burn on the pipe fryum. Sim-MoE produces a paler spot closer to the reference
color, but its size remains substantially larger than the reference defect.
Sim-MoE edits both the neck and head of the screw, introducing an unwanted
head defect alongside the neck defect. PD-MoE confines the scratch to the
neck and produces a small, pale spot on the pipe fryum, more closely
matching the reference defects. These examples
show that a single expert bank can improve defect appearance but still
introduce unwanted edits and errors in defect scale. Conditioning separate product and
defect expert banks on the normal and reference images helps preserve
the intended defect characteristics.

\subsection{Quantitative Ablation of OPD Supervision Steps}

We further quantify the effect of the OPD supervision window in
Table~\ref{tab:supp:opd_step_quantitative}. Each variant generates 500 defect
image--mask pairs per defect type, and the reported values are averaged over
MVTec AD and VisA. Without OPD, few-shot overfitting yields a relatively low
KID but lower defect-region diversity and downstream performance. Supervision
within the first 20 sampling steps substantially improves IC-L(a), P-AP, and classification
accuracy, confirming the benefit of transferring the teacher's early-stage
structural prior. In contrast, extending supervision across the full trajectory transfers
misaligned defect-appearance priors from the synthetic-domain teacher during
late-stage refinement, interfering with the student's learned real-domain
appearance and consequently degrading generation quality and downstream
performance.

\begin{table}[!t]
  \caption{Ablation of the OPD supervision window, averaged over MVTec AD and VisA.
  The 20-step window supervises 10 states; the 40-step window spans the full trajectory.
  KID is multiplied by $10^3$; P-AP and classification accuracy (Acc.) are in \%.
  Best results are bold.}
  \label{tab:supp:opd_step_quantitative}
  \centering
  {\small
  \setlength{\tabcolsep}{3.5pt}
  \begin{tabular}{@{}lcccc@{}}
    \toprule
    Variant & KID$\downarrow$ & IC-L(a)$\uparrow$ & P-AP$\uparrow$ & Acc.$\uparrow$ \\
    \midrule
    No OPD & \textbf{31.84} & 0.45 & 64.23 & 68.67 \\
    20-step window & 34.28 & \textbf{0.50} & \textbf{70.71} & \textbf{73.16} \\
    40-step window & 40.42 & 0.47 & 59.92 & 62.34 \\
    \bottomrule
  \end{tabular}}
\end{table}

\begin{table}[!t]
  \centering
  \begin{minipage}{\linewidth}
    \centering
    \includegraphics[width=0.96\linewidth]{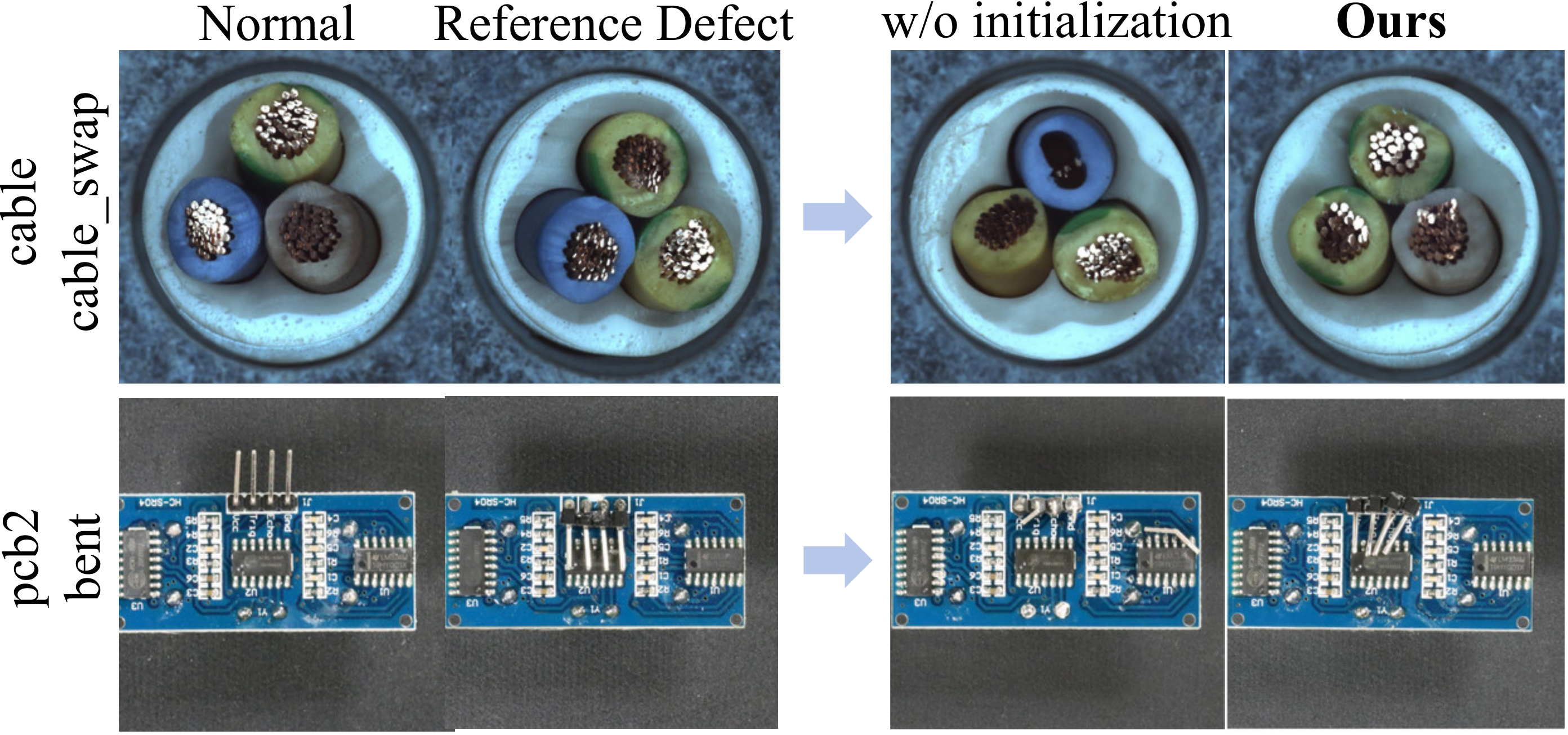}
    \captionof{figure}{Qualitative ablation of teacher-to-student
    initialization. Without initialization, the large prior and domain gap
    between teacher and student makes OPD supervision less compatible with
    student trajectories, resulting in inaccurate defect appearances or
    structures. Teacher initialization reduces this gap and enables more
    effective prior transfer.}
    \label{fig:supp:initialization_ablation}

    \vspace{0.8em}
    \includegraphics[width=0.96\linewidth]{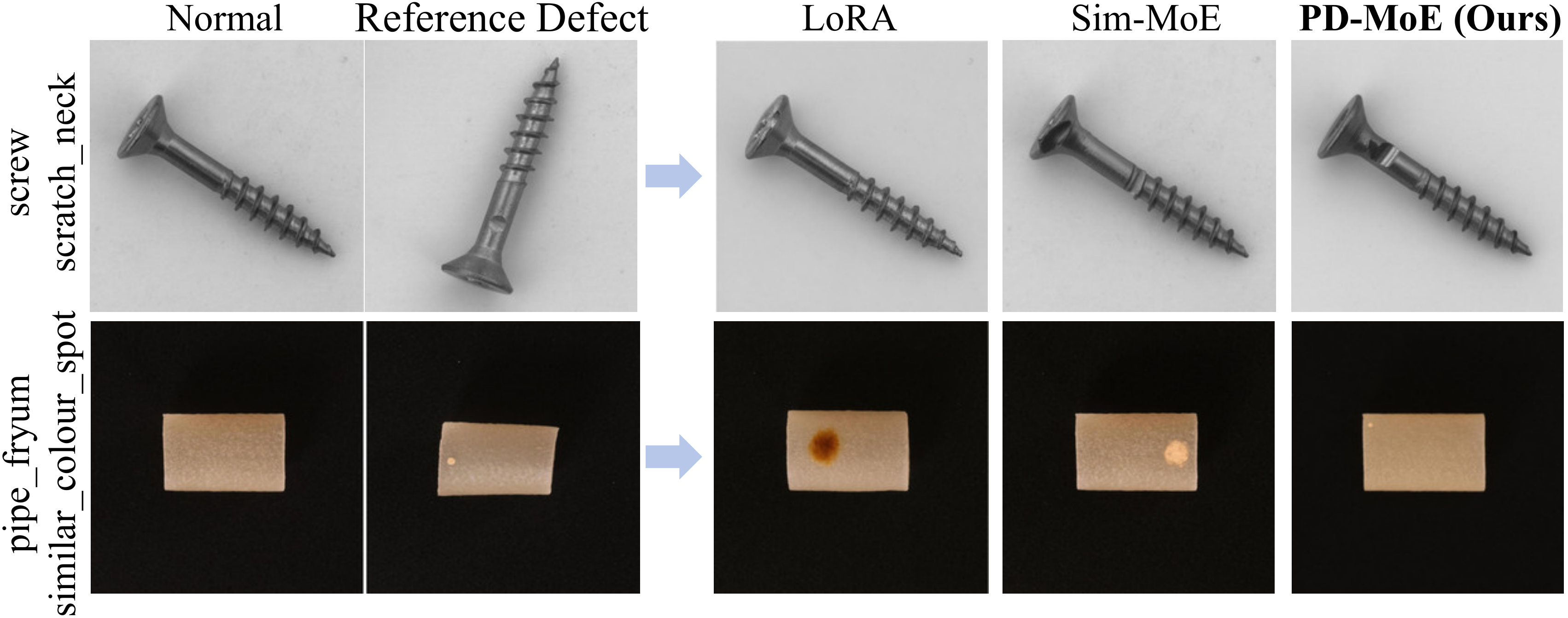}
    \captionof{figure}{Qualitative comparison of LoRA, Sim-MoE, and PD-MoE
    (Ours). LoRA adds a defect to the screw head, Sim-MoE adds defects to
    both the neck and head, and PD-MoE confines the scratch to the neck.
    On the pipe fryum, Sim-MoE produces a paler but oversized spot, while
    PD-MoE produces a small, pale spot closer to the reference.}
    \label{fig:supp:moe_ablation}
  \end{minipage}
\end{table}

\subsection{Effect of Teacher Data Sources on Distillation}
\label{sec:supp:source_ablation}

We vary the teacher's training data and evaluate each student on MVTec AD
(Table~\ref{tab:supp:source_ablation}). The MVTec, VisA, and Kaputt teachers each use
synthetic pairs from the corresponding ArtiDefect subset. The full ArtiDefect
teacher uses all three subsets. Each teacher initializes and supervises its
own student. All students use the same MVTec AD batches, training seed, and
interleaved SFT and OPD schedule.

Students guided by single-domain teachers generate less diverse defects than
the student guided by the full ArtiDefect teacher. Detectors trained on images
from any of the three single-domain settings also localize defects less
accurately on real MVTec AD images. Although the MVTec-only teacher yields the lowest KID, our
primary criterion for data augmentation is how well the generated images
support downstream defect localization. These results support learning defect
priors jointly from MVTec AD, VisA, and Kaputt to balance realism and
diversity in the images used for detector training.

\begin{table}[!t]
  \caption{How the teacher's training data affect defect generation and downstream
  localization on MVTec AD. Each student generates 500 image--mask pairs per
  defect category. KID is multiplied by $10^3$; P-AP is in \%.}
  \label{tab:supp:source_ablation}
  \centering
  {\small
  \begin{tabular}{@{}lccc@{}}
    \toprule
    Teacher & KID$\downarrow$ & IC-L(a)$\uparrow$ & P-AP$\uparrow$ \\
    \midrule
    MVTec teacher & \textbf{23.49} & 0.41 & 75.62 \\
    VisA teacher & 32.46 & 0.44 & 76.13 \\
    Kaputt teacher & 34.23 & 0.46 & 73.66 \\
    ArtiDefect teacher & 26.07 & \textbf{0.48} & \textbf{79.29} \\
    \bottomrule
  \end{tabular}}
\end{table}

\subsection{Weight and Routing Analysis of PD-MoE}
\label{sec:supp:moe_weights}

\begin{figure*}[!t]
  \centering
  \includegraphics[width=\textwidth]{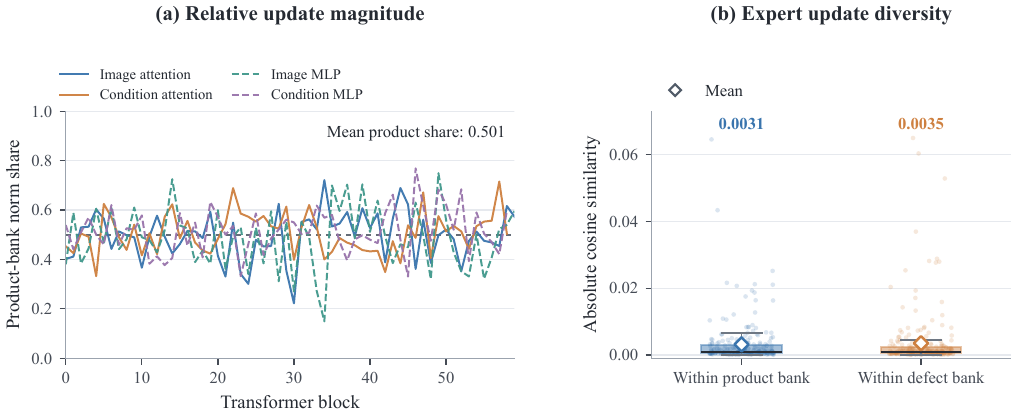}
  \caption{PD-MoE weight analysis on MVTec AD. (a) Product-bank share of
  total expert update norms by block and projection. The mean share of
  0.501 shows that both banks learn updates of comparable overall magnitude.
  (b) Mean absolute cosine similarities among nonzero expert updates
  within each bank and projection, with dots showing individual projections
  and diamonds marking means. Low within-bank similarities
  indicate diverse update directions. Together, these results support the
  PD-MoE design by showing that both banks learn substantial, diverse
  adaptation matrices.}
  \label{fig:supp:moe_weights}
\end{figure*}

We analyze the MVTec AD student checkpoint after 11,942 optimization steps.
It contains 60 transformer blocks, with PD-MoE applied to four projections
per block. Each of these 240 projections has two banks of four rank-64
experts, giving 1,920 experts in total. We analyze the effective update
matrices $M_{b,i}^{\ell}=B_{b,i}^{\ell}A_{b,i}^{\ell}$ rather than the
individual low-rank factors, since different factorizations can represent
the same update. The expert scaling factor $\alpha/r$ is one.

\noindent\textbf{Relative update magnitude of the two banks.}
For each projection, we compute the product-bank share of the summed
Frobenius norms,
\begin{equation}
 \rho_{\mathrm{pro}}^{\ell}=
 \frac{\sum_{i=1}^{K}\|M_{\mathrm{pro},i}^{\ell}\|_F}
 {\sum_{b\in\{\mathrm{pro},\mathrm{def}\}}\sum_{i=1}^{K}\|M_{b,i}^{\ell}\|_F}.
\end{equation}
Across the 238 projections with nonzero updates, the mean share is 0.501,
with individual values ranging from 0.149 to 0.769
(Fig.~\ref{fig:supp:moe_weights}(a)). Thus, the two banks have comparable
aggregate update magnitudes, while their relative magnitudes vary across
projections. Both banks therefore acquire substantial adaptation weights,
with different relative update magnitudes across the backbone.

\noindent\textbf{Diversity of expert updates.}
We compute absolute Frobenius cosine similarities between nonzero expert
updates within the same bank and projection. Averaging valid pairs within
each projection and then averaging over projections gives 0.0031 for the
product bank and 0.0035 for the defect bank
(Fig.~\ref{fig:supp:moe_weights}(b)).
The low similarities indicate that the nonzero experts represent distinct
update directions. Together with the comparable update magnitudes of the
two banks, these results support the PD-MoE design by showing that it learns
a diverse set of adaptation matrices within each expert bank.

\begin{figure*}[!t]
  \centering
  \includegraphics[width=\textwidth]{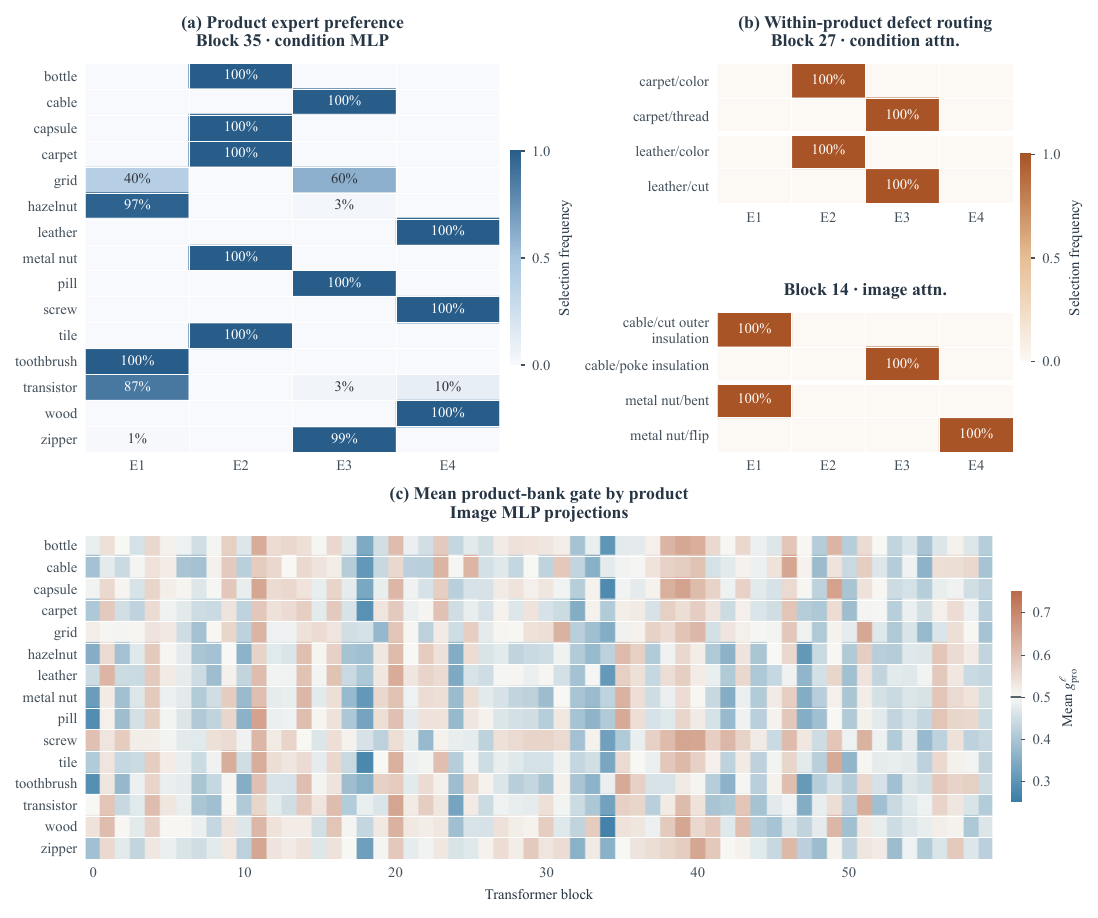}
  \caption{Input-conditioned PD-MoE routing on MVTec AD.
  (a) Product expert selection at block 35's condition MLP exhibits distinct
  product preferences. (b) Selected within-product contrasts show different defect categories
  preferring different experts at block 27's condition attention (top) and
  block 14's image attention (bottom).
  Percentages are top-1 selection frequencies over unique input images,
  with expert indices E1--E4 local to each projection.
  (c) Mean product-bank gate $g_{\mathrm{pro}}^{\ell}$ across image MLP
  projections varies with the product and block, with
  $g_{\mathrm{def}}^{\ell}=1-g_{\mathrm{pro}}^{\ell}$.
  These results show category-related expert preferences and input-dependent
  coordination of the two banks.}
  \label{fig:supp:moe_routing}
\end{figure*}

We further examine routing on 2,336 normal--reference pairs, sampling 32
pairs for each of 73 product--defect categories. Expert selection frequencies
use unique images (1,710 normal images and 443 defect references), while
bank gates are averaged over input pairs.

\noindent\textbf{Product-related routing.}
Figure~\ref{fig:supp:moe_routing}(a) illustrates distinct product preferences.
At this projection, bottle, cable, leather, and toothbrush select E2, E3,
E4, and E1, respectively, for all sampled unique normal images.
Multiple products also share experts, indicating category-related routing
with shared adaptation capacity.

\noindent\textbf{Defect-category preferences.}
Within the same product, defect categories can favor different experts
(Fig.~\ref{fig:supp:moe_routing}(b)). At block 27's condition attention, carpet color/thread and leather
color/cut select E2/E3, respectively. At block 14's image attention, cable
cut outer insulation/poke insulation select E1/E3, while metal nut bent/flip
select E1/E4. Each selection holds for all sampled unique references of
the corresponding category. These within-product contrasts show that
defect routing distinguishes defect types beyond product identity.

\noindent\textbf{Relative product/defect gate weights.}
Across all pairs and projections, the mean gate weights are 0.4964 for $g_{\mathrm{pro}}^{\ell}$
and 0.5036 for $g_{\mathrm{def}}^{\ell}$. This overall balance coexists with local variation
(Fig.~\ref{fig:supp:moe_routing}(c)). Mean product-bank weights across individual
projections range from 0.3611 to 0.6277. At block 18's image MLP, the mean
product-bank weight is 0.2741 for tile and 0.4817 for transistor.
Thus, PD-MoE combines balanced aggregate gating with input- and
projection-dependent weighting of its two expert banks.

\section{More Quantitative Results}
\label{sec:supp:quantitative}

We provide category-wise anomaly detection and localization results on MVTec
AD and VisA. Tables~\ref{tab:supp:mvtec_image_level} and
\ref{tab:supp:mvtec_pixel_level} report image- and pixel-level performance on
MVTec AD, respectively, while Tables~\ref{tab:supp:visa_image_level} and
\ref{tab:supp:visa_pixel_level} report the corresponding results on VisA,
providing a detailed comparison across diverse product categories. Here, AUC,
F1, and AP denote AUROC, F1-max, and average precision, respectively. Results
marked with $^\ast$ are taken from MAGIC~\cite{choi2026magic}. For each
category and the average row, the best and second-best results are shown in
bold and underlined, respectively.

\newcommand{\suppImgNA}{-- & -- & --}
\newcommand{\suppPixNA}{-- & -- & -- & --}

\begin{table*}[t]
  \caption{Category-wise image-level anomaly detection results (\%) on MVTec AD.}
\label{tab:supp:mvtec_image_level}
  \centering
  {\scriptsize
  \setlength{\tabcolsep}{0.7pt}
  \begin{tabular}{@{}c|*{7}{ccc|}ccc@{}}
    \toprule
    Category
    & \multicolumn{3}{c|}{AnoStyler} & \multicolumn{3}{c|}{AnoGen$^\ast$}
    & \multicolumn{3}{c|}{AnoDiff$^\ast$} & \multicolumn{3}{c|}{MAGIC}
    & \multicolumn{3}{c|}{O2MAG} & \multicolumn{3}{c|}{DualAnoDiff$^\ast$}
    & \multicolumn{3}{c|}{SeaS} & \multicolumn{3}{c}{ContextDefect} \\
    \cmidrule(lr){2-4}\cmidrule(lr){5-7}\cmidrule(lr){8-10}
    \cmidrule(lr){11-13}\cmidrule(lr){14-16}\cmidrule(lr){17-19}
    \cmidrule(lr){20-22}\cmidrule(l){23-25}
    & AUC & AP & F1 & AUC & AP & F1 & AUC & AP & F1 & AUC & AP & F1
    & AUC & AP & F1 & AUC & AP & F1 & AUC & AP & F1 & AUC & AP & F1 \\
    \midrule
    bottle      & 90.2 & 96.1 & 90.2 & 99.3 & 99.7 & 97.6 & \underline{99.7} & \underline{99.8} & \underline{98.9} & \textbf{100} & \textbf{100} & \textbf{100} & 99.3 & 99.7 & 98.8 & \textbf{100} & \textbf{100} & \textbf{100} & \textbf{100} & \textbf{100.0} & \textbf{100} & \textbf{100} & \textbf{100} & \textbf{100} \\
    cable       & 74.2 & 78.4 & 75.0 & 97.9 & 98.6 & 94.4 & \underline{99.8} & \underline{99.9} & \underline{98.4} & 99.3 & 99.5 & \underline{98.4} & \textbf{99.9} & \textbf{100.0} & \textbf{99.2} & 98.2 & 99 & 96.8 & 98.2 & 98.7 & 96.0 & \underline{99.8} & 99.6 & 97.6 \\
    capsule     & 92.9 & 97.9 & 91.8 & \textbf{97.5} & \underline{99.3} & 95.5 & 96.5 & 98.9 & 95.2 & \underline{97} & 99.2 & \underline{95.9} & 94.3 & 98.4 & 93.2 & 96.5 & 99 & 94.6 & 96.6 & 99.0 & \underline{95.9} & \textbf{97.5} & \textbf{99.6} & \textbf{96} \\
    carpet      & 95.2 & 98.1 & 93.5 & 95.2 & 98.1 & 93.4 & 92.9 & 97.5 & 93.2 & 95.8 & 98.5 & 95.8 & 98.1 & 99.2 & \textbf{98.4} & \textbf{99} & \underline{99.6} & \textbf{98.4} & 98.3 & 99.3 & \underline{97.5} & \underline{98.9} & \textbf{99.7} & 96.8 \\
    grid        & 98.6 & 99.3 & 96.3 & 97.6 & 99.2 & \underline{98.7} & 98.1 & 99.3 & \underline{98.7} & \textbf{99.6} & \textbf{99.8} & \underline{98.7} & 98.7 & \underline{99.5} & \underline{98.7} & 98.3 & 99.3 & 97.4 & \textbf{99.6} & \textbf{99.8} & 97.6 & \underline{99.1} & \underline{99.5} & \textbf{98.8} \\
    hazelnut    & \underline{99.9} & \underline{99.9} & \underline{99.0} & 99.6 & 99.7 & 97.9 & \underline{99.9} & \textbf{100} & \underline{99} & \textbf{100} & \textbf{100} & \textbf{100} & 98.9 & 99.1 & 95.8 & \underline{99.9} & \underline{99.9} & 98.9 & \textbf{100} & \textbf{100} & \textbf{100} & \textbf{100} & \textbf{100} & \textbf{100} \\
    leather     & \underline{99.1} & \underline{99.6} & 96.9 & \textbf{100} & \textbf{100} & \textbf{100} & \textbf{100} & \textbf{100} & \textbf{100} & \textbf{100} & \textbf{100} & \textbf{100} & \underline{99.1} & 99.4 & \underline{99.2} & \textbf{100} & \textbf{100} & \textbf{100} & 97.4 & 98.9 & 96.1 & \textbf{100} & \textbf{100} & \textbf{100} \\
    metal nut   & 85.9 & 95.2 & 88.9 & \underline{99.7} & \underline{99.9} & \underline{98.4} & \textbf{100} & \textbf{100} & \textbf{100} & \textbf{100} & \textbf{100} & \textbf{100} & \textbf{100} & \textbf{100} & \textbf{100} & 99.3 & \textbf{100} & 97.7 & 99.5 & 99.8 & \underline{98.4} & \textbf{100} & \textbf{100} & \textbf{100} \\
    pill        & 89.5 & 97.3 & 91.2 & 96.4 & 99.1 & 95.3 & 97.9 & 99.5 & 96.8 & \textbf{98.8} & \textbf{99.7} & 97.4 & 97.8 & 99.4 & 95.9 & 89.7 & 97.4 & 90.2 & \underline{98.7} & \underline{99.6} & \textbf{98.0} & \underline{98.7} & \textbf{99.7} & \underline{97.9} \\
    screw       & 86.7 & 93.5 & 86.0 & 92.4 & 96.1 & 90.7 & \underline{93.5} & 96.9 & \underline{91.7} & \textbf{93.7} & \underline{97.2} & 90.4 & 92.6 & 96.8 & 90.4 & 81.9 & 91.3 & 82.9 & 92.6 & 96.0 & \textbf{91.8} & 92.7 & \textbf{98.8} & 90.1 \\
    tile        & 99.3 & 99.6 & 97.4 & \textbf{100} & \textbf{100} & \textbf{100} & \textbf{100} & \textbf{100} & \textbf{100} & 99.8 & \underline{99.9} & 98.3 & 99.6 & 99.7 & \underline{99.1} & \textbf{100} & \textbf{100} & \textbf{100} & \underline{99.9} & \textbf{100.0} & \underline{99.1} & \textbf{100} & \textbf{100} & \textbf{100} \\
    toothbrush  & 98.3 & 99.0 & \underline{97.6} & \textbf{100} & \textbf{100} & \textbf{100} & \underline{98.8} & \underline{99.3} & 97.4 & \textbf{100} & \textbf{100} & \textbf{100} & \textbf{100} & \textbf{100} & \textbf{100} & 92.9 & 96.3 & 88.9 & 94.6 & 97.1 & 92.3 & \textbf{100} & \textbf{100} & \textbf{100} \\
    transistor  & 84.9 & 84.6 & 78.3 & 99.4 & 98.8 & 94.7 & \textbf{100} & \textbf{100} & \textbf{100} & \underline{99.9} & 99.8 & \underline{98.2} & 98.5 & 95.6 & 96.4 & 99.1 & 98.1 & 94.9 & \underline{99.9} & \underline{99.9} & \underline{98.2} & 99.2 & 99.4 & 97.2 \\
    wood        & 93.7 & 97.8 & 95.0 & 99 & 99.5 & \underline{98.8} & \underline{99.9} & \underline{99.9} & \underline{98.8} & 98.4 & 99.3 & 96.6 & \textbf{100} & \textbf{100} & \textbf{100} & \underline{99.9} & \underline{99.9} & \underline{98.8} & 99.5 & 99.8 & \underline{98.8} & \textbf{100} & \textbf{100} & \textbf{100} \\
    zipper      & \underline{93.0} & \underline{97.2} & 92.5 & \textbf{100} & \textbf{100} & \textbf{100} & \textbf{100} & \textbf{100} & \underline{99.4} & \textbf{100} & \textbf{100} & \textbf{100} & \textbf{100.0} & \textbf{100.0} & \underline{99.4} & \textbf{100} & \textbf{100} & \textbf{100} & \textbf{100.0} & \textbf{100.0} & \underline{99.4} & \textbf{100} & \textbf{100} & \textbf{100} \\
    \midrule
    Average     & 92.09 & 95.57 & 91.31 & 98.27 & 99.20 & 96.89 & 98.47 & 99.40 & 97.25 & \underline{98.82} & \underline{99.53} & \underline{97.98} & 98.45 & 99.12 & 97.63 & 97.09 & 98.64 & 95.29 & 98.32 & 99.19 & 97.27 & \textbf{99.06} & \textbf{99.75} & \textbf{98.29} \\
    \bottomrule
  \end{tabular}}
\end{table*}

\begin{table*}[t]
  \caption{Category-wise pixel-level anomaly localization results (\%) on MVTec AD. Methods are split across two blocks for readability.}
  \label{tab:supp:mvtec_pixel_level}
  \centering
  {\scriptsize
  \setlength{\tabcolsep}{2.5pt}
  \begin{tabular}{@{}c|*{3}{cccc|}cccc@{}}
    \toprule
    Category
    & \multicolumn{4}{c|}{AnoStyler} & \multicolumn{4}{c|}{AnoGen$^\ast$}
    & \multicolumn{4}{c|}{AnoDiff$^\ast$} & \multicolumn{4}{c}{MAGIC} \\
    \cmidrule(lr){2-5}\cmidrule(lr){6-9}\cmidrule(lr){10-13}\cmidrule(l){14-17}
    & AUC & AP & F1 & PRO & AUC & AP & F1 & PRO
    & AUC & AP & F1 & PRO & AUC & AP & F1 & PRO \\
    \midrule
    bottle      & 74.0 & 19.0 & 22.7 & 47.2 & 98 & 83 & 74.5 & 89.9 & 99.3 & 92.6 & 84.6 & \underline{95.8} & \underline{99.5} & \underline{93.9} & \textbf{86.8} & \textbf{96.8} \\
    cable       & 77.7 & 12.8 & 17.7 & 60.0 & 94.8 & 68.3 & 64.7 & 88.6 & \underline{98.4} & \underline{84.3} & \underline{76.3} & 93.6 & 97.8 & 83.2 & 76.2 & \underline{93.9} \\
    capsule     & 93.4 & 32.3 & 37.8 & 89.4 & 96.3 & 34 & 37.5 & 92.4 & \underline{97.9} & 41.6 & 43.7 & 89.7 & \underline{97.9} & \textbf{58.5} & \underline{56.1} & \underline{92.9} \\
    carpet      & 95.6 & 74.1 & 69.7 & 85.7 & 98.8 & 81.4 & 74 & 89.6 & 96.4 & 74.8 & 71.8 & 83.6 & 99 & \underline{83.5} & \underline{76.9} & 92.2 \\
    grid        & 91.4 & 28.2 & 37.3 & 89.7 & 96.1 & 33.1 & 41.8 & 93.9 & 97.3 & 43.6 & 46 & 93.6 & 98.8 & 51.7 & 54.6 & \underline{96.3} \\
    hazelnut    & 98.8 & 76.8 & 70.6 & 95.6 & 97.2 & 58.3 & 56.7 & 93.1 & 99.3 & 89.4 & 81.9 & 94.5 & \underline{99.7} & \underline{95.3} & \underline{90.2} & \textbf{97.7} \\
    leather     & 99.3 & 73.0 & 68.4 & 97.5 & 99.4 & 77.7 & 70.4 & 98 & \underline{99.8} & 78.4 & 71 & \underline{98.3} & \underline{99.8} & \underline{82.3} & \textbf{73.9} & 98.1 \\
    metal nut   & 52.3 & 22.8 & 23.5 & 58.8 & 95.2 & 77 & 72.5 & 89.5 & 99.6 & 97.8 & 92.5 & \underline{95.2} & 99.6 & \textbf{98.7} & \textbf{95.1} & 93.6 \\
    pill        & 97.3 & 76.8 & 70.8 & 87.1 & 99.2 & 89.1 & 80.7 & 93.2 & 99.6 & \underline{95} & \underline{88.5} & 94.4 & \underline{99.7} & \textbf{96.2} & \textbf{90} & \textbf{96.9} \\
    screw       & 97.0 & 35.7 & 41.0 & 88.2 & 92.7 & 21.9 & 27.2 & 77.5 & 95.6 & 11.8 & 21.6 & 83.8 & 97.4 & 17.2 & 27.6 & 87.9 \\
    tile        & 97.2 & 81.7 & 73.0 & 90.6 & 99.2 & 93.1 & 85 & 97 & 99.5 & 96 & 88.9 & 96.9 & \textbf{99.8} & \textbf{97.7} & \textbf{92.1} & \underline{98} \\
    toothbrush  & 95.2 & 41.8 & 46.8 & 84.6 & \underline{99.2} & \textbf{93.1} & \textbf{85} & 72.2 & 97.9 & 56.6 & 58.5 & 84.9 & 98.4 & 67.9 & 70.3 & \underline{89.1} \\
    transistor  & 67.0 & 24.1 & 27.3 & 51.3 & 95 & 63.2 & 61.2 & 88.8 & \textbf{99.2} & \textbf{89.1} & \textbf{81.2} & \textbf{96.4} & 97 & 78.6 & 72.4 & \underline{95.6} \\
    wood        & 90.2 & 63.5 & 62.4 & 83.5 & 98.5 & 78.2 & 71.5 & 94 & 96.7 & 74.6 & 67.4 & 91.3 & \underline{99.2} & \underline{87.6} & \underline{78.3} & \underline{95.8} \\
    zipper      & 83.8 & 36.5 & 40.9 & 62.7 & 99.1 & 78.9 & 71.8 & 95.6 & \underline{99.4} & 84.7 & 78.2 & \underline{96.6} & \underline{99.4} & \underline{88.2} & \underline{81.8} & \textbf{96.8} \\
    \midrule
    Average     & 87.35 & 46.61 & 47.33 & 78.13 & 96.25 & 64.20 & 61.60 & 90.65 & 98.39 & 74.02 & 70.14 & 92.57 & \underline{98.87} & \underline{78.70} & \underline{74.82} & \underline{94.77} \\
    \bottomrule
  \end{tabular}
  \vspace{3pt}
  \begin{tabular}{@{}c|*{3}{cccc|}cccc@{}}
    \toprule
    Category
    & \multicolumn{4}{c|}{O2MAG} & \multicolumn{4}{c|}{DualAnoDiff$^\ast$}
    & \multicolumn{4}{c|}{SeaS} & \multicolumn{4}{c}{ContextDefect} \\
    \cmidrule(lr){2-5}\cmidrule(lr){6-9}\cmidrule(lr){10-13}\cmidrule(l){14-17}
    & AUC & AP & F1 & PRO & AUC & AP & F1 & PRO
    & AUC & AP & F1 & PRO & AUC & AP & F1 & PRO \\
    \midrule
    bottle      & 99.1 & 90.0 & 82.7 & 94.1 & 98.7 & 88.4 & 81.4 & 91.8 & \textbf{99.6} & \textbf{94.0} & \underline{86.5} & 95.0 & \underline{99.5} & 92.2 & 84.1 & \underline{95.8} \\
    cable       & \textbf{99.2} & \textbf{88.2} & \textbf{80.1} & \textbf{96.7} & 91.3 & 72.9 & 69.9 & 80.9 & 92.6 & 76.9 & 74.3 & 87.6 & 98 & 79.8 & 74.5 & 92.1 \\
    capsule     & 96.1 & \underline{52.8} & 55.3 & 90.2 & \textbf{98.8} & 47.8 & 52.8 & \textbf{95.5} & 92.8 & 48.4 & 52.0 & 90.5 & 97.3 & 51.9 & \textbf{56.3} & 92.6 \\
    carpet      & 98.0 & 79.5 & 74.3 & 93.8 & \underline{99.1} & \textbf{87.1} & \textbf{78.5} & \underline{94.5} & 99.0 & 78.4 & 71.3 & 92.9 & \textbf{99.2} & 83.1 & 76.5 & \textbf{95} \\
    grid        & 98.5 & 54.0 & \underline{55.7} & \underline{96.3} & 95.4 & \underline{54.9} & 55 & 93.2 & \textbf{99.2} & \textbf{61.3} & \textbf{57.8} & \textbf{97.4} & \underline{99} & 47.6 & 50.7 & 94.6 \\
    hazelnut    & 99.6 & 90.2 & 83.5 & 96.6 & 99.5 & 88.7 & 81 & 95.4 & 99.4 & 89.3 & 82.7 & \underline{96.9} & \textbf{99.8} & \textbf{95.5} & \textbf{91} & \textbf{97.7} \\
    leather     & 99.3 & 68.2 & 66.4 & 97.7 & \underline{99.8} & \textbf{82.8} & \underline{73.6} & \textbf{98.4} & 99.4 & 67.7 & 63.0 & 96.4 & \textbf{99.9} & 77.2 & 71.1 & 97.9 \\
    metal nut   & 99.5 & 97.4 & 93.0 & 92.6 & 99.5 & 96.7 & 91.8 & 92.5 & \underline{99.7} & \underline{98.6} & \underline{94.7} & 94.6 & \textbf{99.8} & \textbf{98.7} & 94.3 & \textbf{96.6} \\
    pill        & 99.4 & 92.7 & 85.7 & 94.8 & 97.1 & 83 & 77.9 & 78.4 & 99.4 & 87.8 & 80.8 & 95.9 & \textbf{99.8} & 90.7 & 84 & \underline{96.5} \\
    screw       & \underline{98.5} & 44.1 & 48.0 & \underline{92.9} & 98.2 & \textbf{50.4} & \textbf{51.2} & 91.5 & \textbf{98.8} & \underline{44.4} & 47.4 & \textbf{94.3} & 98.1 & \textbf{50.4} & \underline{50.3} & 91.9 \\
    tile        & \underline{99.7} & 96.2 & 89.3 & 97.8 & 99.6 & 95.4 & 89.2 & 97.5 & 99.5 & 94.2 & 87.5 & 96.6 & 99.6 & \underline{96.3} & \underline{89.6} & \textbf{98.4} \\
    toothbrush  & 92.6 & 34.2 & 43.2 & 76.1 & 93.8 & 56.2 & 60.9 & 71.1 & 81.7 & 37.3 & 45.8 & 68.3 & \textbf{99.4} & \underline{73.8} & \underline{70.8} & \textbf{93.7} \\
    transistor  & 97.1 & \underline{81.6} & 75.0 & 92.0 & 92.5 & 73.9 & 71.1 & 89.8 & 90.0 & 63.6 & 64.3 & 88.4 & \underline{98.4} & 81 & \underline{75.3} & 94.8 \\
    wood        & 98.8 & 78.8 & 71.1 & 93.2 & 98.3 & 84.6 & 77.2 & 94.5 & 98.8 & 82.6 & 76.0 & 92.6 & \textbf{99.5} & \textbf{87.8} & \textbf{79.5} & \textbf{96.6} \\
    zipper      & 98.3 & 82.3 & 76.6 & 94.2 & \textbf{99.5} & \textbf{89} & \textbf{82} & \underline{96.6} & 98.9 & 82.2 & 76.2 & 95.3 & 98.9 & 83.4 & 77.8 & 94 \\
    \midrule
    Average     & 98.25 & 75.35 & 71.99 & 93.27 & 97.41 & 76.79 & 72.90 & 91.32 & 96.59 & 73.78 & 70.69 & 92.18 & \textbf{99.08} & \textbf{79.29} & \textbf{75.05} & \textbf{95.21} \\
    \bottomrule
  \end{tabular}}
\end{table*}

\begin{table*}[t]
  \caption{Category-wise image-level anomaly detection results (\%) on VisA.}
\label{tab:supp:visa_image_level}
  \centering
  {\scriptsize
  \setlength{\tabcolsep}{0.5pt}
  \begin{tabular}{@{}c|*{7}{ccc|}ccc@{}}
    \toprule
    Category
    & \multicolumn{3}{c|}{AnoStyler} & \multicolumn{3}{c|}{AnoGen$^\ast$}
    & \multicolumn{3}{c|}{AnoDiff$^\ast$} & \multicolumn{3}{c|}{MAGIC}
    & \multicolumn{3}{c|}{O2MAG} & \multicolumn{3}{c|}{DualAnoDiff$^\ast$}
    & \multicolumn{3}{c|}{SeaS} & \multicolumn{3}{c}{ContextDefect} \\
    \cmidrule(lr){2-4}\cmidrule(lr){5-7}\cmidrule(lr){8-10}
    \cmidrule(lr){11-13}\cmidrule(lr){14-16}\cmidrule(lr){17-19}
    \cmidrule(lr){20-22}\cmidrule(l){23-25}
    & AUC & AP & F1 & AUC & AP & F1 & AUC & AP & F1 & AUC & AP & F1
    & AUC & AP & F1 & AUC & AP & F1 & AUC & AP & F1 & AUC & AP & F1 \\
    \midrule
    candle      & 87.8 & 86.2 & 76.2 & 87.1 & 84.4 & 76 & \textbf{93.6} & \textbf{93.1} & \textbf{87} & 90 & 86 & 76.8 & 81.9 & 83.1 & 73.7 & 86.6 & 80.9 & 74.5 & 79.7 & 81.3 & 71.4 & \underline{92.3} & \underline{91.5} & \underline{82.9} \\
    capsules    & 84.3 & 86.9 & 80.5 & 63.6 & 37.5 & 52.2 & 63.9 & 44.8 & 46.3 & \textbf{93.1} & \underline{92} & \underline{86.3} & 86.2 & 89.0 & 82.1 & 89.8 & 75.8 & 71.1 & 85.1 & 87.9 & 81.9 & \underline{92.2} & \textbf{92.6} & \textbf{87.4} \\
    cashew      & 92.6 & 91.6 & 92.2 & \textbf{98.7} & \textbf{99} & \textbf{95.3} & 96.4 & 97.1 & 93 & 96 & 94.2 & 91.2 & 92.5 & 94.1 & 89.4 & 94.4 & 95.7 & 87.9 & 87.9 & 90.8 & 84.1 & \underline{97.5} & \underline{98.2} & \underline{93.6} \\
    chewing gum & 97.9 & \underline{98.7} & \textbf{95.7} & 95.1 & 95.6 & 90.1 & 94.6 & 95.3 & 89.7 & \textbf{99.4} & 96.8 & \underline{95.5} & 97.4 & 98.4 & 93.4 & 93.3 & 91.5 & 84.6 & 97.4 & 98.4 & 93.6 & \underline{98.9} & \textbf{99.3} & 95.4 \\
    fryum       & 73.0 & 81.9 & 75.6 & 88 & 92.4 & 83.3 & 91.5 & 93.7 & \underline{86.8} & 78.2 & 81.6 & 77.6 & \underline{91.6} & \underline{94.8} & \underline{86.8} & 87.6 & 90.7 & 82.7 & 89.4 & 92.7 & 84.9 & \textbf{93.7} & \textbf{95.5} & \textbf{88.2} \\
    macaroni1   & 90.7 & 88.2 & 81.6 & \underline{98.9} & \textbf{98.1} & \textbf{93.6} & 82.6 & 72.2 & 69.4 & \textbf{99.1} & \underline{96.9} & \underline{93.3} & 97.7 & 96.6 & 91.3 & 87.4 & 82.8 & 71.1 & 95.2 & 93.8 & 89.2 & 92 & 90 & 83.5 \\
    macaroni2   & 61.8 & 56.3 & 58.2 & 78.4 & 71.5 & 66.7 & 45.8 & 30.9 & 52.8 & \textbf{85.4} & \textbf{85.4} & \textbf{78.4} & 74.8 & 78.0 & 71.8 & 74.3 & 55.8 & 63 & 78.2 & 72.4 & 71.6 & \underline{83.9} & \underline{82.5} & \underline{74.3} \\
    pcb1        & 82.6 & 74.1 & 75.7 & 94.9 & 93.7 & 85.7 & 95.7 & 94.3 & 84.2 & 93 & 92.2 & 89.4 & 88.6 & 87.3 & 77.9 & 78.6 & 80.3 & 71.3 & \textbf{98.6} & \textbf{98.1} & \underline{91.5} & \underline{97.8} & \underline{97.1} & \textbf{93.5} \\
    pcb2        & 80.5 & 78.8 & 72.1 & \underline{97} & \textbf{96.2} & \underline{89.8} & 94.6 & 94.1 & 88.3 & \textbf{97.9} & 95.5 & \textbf{91.6} & 95.9 & 95.5 & 87.5 & 88.3 & 88.6 & 81.1 & 96.4 & 95.6 & 87.5 & 96 & \underline{95.7} & 88.7 \\
    pcb3        & 87.9 & 86.8 & 77.1 & 91.7 & 88.3 & 82.7 & 85.3 & 85.7 & 78.9 & \textbf{98.5} & \textbf{97} & \textbf{90.8} & 95.0 & 94.4 & 87.2 & 77.5 & 74.9 & 65.4 & 94.6 & 94.1 & 86.4 & \underline{96.6} & \underline{95.1} & \underline{90} \\
    pcb4        & 91.5 & 90.5 & 82.4 & 94.7 & 79.8 & 77.6 & 97.6 & 89.2 & 84.7 & 98.3 & 92.6 & 93 & \underline{98.6} & \textbf{97.2} & \underline{95.7} & 88.6 & 73.8 & 66.7 & \underline{98.6} & 96.0 & 95.1 & \textbf{98.7} & \underline{96.7} & \textbf{96.5} \\
    pipe fryum  & 86.4 & 89.6 & 84.3 & 87.6 & 91.2 & 82.3 & 78.7 & 84.5 & 75.5 & \underline{96.9} & \underline{96.3} & \textbf{94.1} & 87.5 & 91.0 & 85.5 & 91 & 93.8 & 86.2 & 73.6 & 81.8 & 75.4 & \textbf{97.3} & \textbf{98.2} & \underline{93} \\
    \midrule
    Average     & 84.75 & 84.13 & 79.30 & 89.64 & 85.64 & 81.28 & 85.03 & 81.24 & 78.05 & \underline{93.82} & \underline{92.21} & \underline{88.17} & 90.64 & 91.62 & 85.19 & 86.45 & 82.05 & 75.47 & 89.56 & 90.24 & 84.38 & \textbf{94.74} & \textbf{94.37} & \textbf{88.92} \\
    \bottomrule
  \end{tabular}}
\end{table*}

\begin{table*}[t]
  \caption{Category-wise pixel-level anomaly localization results (\%) on VisA. Methods are split across two blocks for readability.}
  \label{tab:supp:visa_pixel_level}
  \centering
  {\scriptsize
  \setlength{\tabcolsep}{2.5pt}
  \begin{tabular}{@{}c|*{3}{cccc|}cccc@{}}
    \toprule
    Category
    & \multicolumn{4}{c|}{AnoStyler} & \multicolumn{4}{c|}{AnoGen$^\ast$}
    & \multicolumn{4}{c|}{AnoDiff$^\ast$} & \multicolumn{4}{c}{MAGIC} \\
    \cmidrule(lr){2-5}\cmidrule(lr){6-9}\cmidrule(lr){10-13}\cmidrule(l){14-17}
    & AUC & AP & F1 & PRO & AUC & AP & F1 & PRO
    & AUC & AP & F1 & PRO & AUC & AP & F1 & PRO \\
    \midrule
    candle      & 88.9 & 28.4 & 37.1 & 83.5 & 96.8 & \textbf{40.2} & \underline{43.6} & 88.1 & \underline{98.4} & \underline{33.8} & 39.4 & \underline{90.3} & 98 & 31.6 & 36.6 & 88.4 \\
    capsules    & 88.8 & 14.1 & 27.8 & 69.6 & 92.3 & 3.8 & 11.4 & 68.8 & 87.6 & 8 & 12.6 & 56.4 & \textbf{99.7} & \underline{67.6} & \underline{65.6} & \underline{91.2} \\
    cashew      & 92.4 & 9.1 & 12.6 & 89.9 & 97.8 & 68.4 & 66 & \textbf{94.9} & 99 & 83 & 78.1 & 81.5 & \underline{99.5} & \underline{84.5} & \underline{78.8} & \underline{94.5} \\
    chewing gum & 98.4 & 72.9 & 67.8 & 82.6 & 99.4 & 80.8 & 73.9 & 90.1 & 99.4 & 69.2 & 64.8 & \underline{92} & \underline{99.7} & \textbf{86.8} & \textbf{80.6} & 90.7 \\
    fryum       & 81.5 & 18.3 & 24.0 & 79.1 & 97.1 & 55.5 & 53.5 & 89.6 & 96.8 & 53.3 & 51.8 & \textbf{94} & 93.5 & \textbf{74.2} & \textbf{70.8} & 82.4 \\
    macaroni1   & 99.0 & 18.9 & 31.2 & 84.1 & 97.8 & 35.6 & 41.1 & \textbf{95.7} & 92.6 & 3.4 & 9.6 & 83.8 & \textbf{100} & \underline{48.4} & \underline{51.5} & 92.7 \\
    macaroni2   & \underline{98.0} & 14.5 & 24.7 & 88.7 & 97.8 & 8.5 & 13.3 & \underline{92.4} & 93 & 0.2 & 0.6 & 78 & 97.1 & \underline{15.5} & 23 & 89.4 \\
    pcb1        & 50.3 & 0.9 & 4.8 & 60.4 & 97 & 69.9 & 66.8 & 87.3 & 94.9 & 71.4 & 70 & \underline{88.9} & 95.4 & 83.5 & \underline{81.5} & 88.8 \\
    pcb2        & 76.1 & 1.8 & 7.4 & 55.2 & \textbf{97.3} & 31.3 & 39.4 & \textbf{90} & 94.9 & 25.6 & 33.5 & 82.5 & \underline{96.9} & \underline{34.2} & \underline{39.6} & 81.1 \\
    pcb3        & 93.7 & 21.4 & 30.9 & 78.9 & \underline{97.9} & 33.1 & 34.9 & \underline{86.3} & 97.5 & 28.9 & 31.9 & 81.5 & \textbf{98.7} & 38.4 & 47.1 & \textbf{87.2} \\
    pcb4        & 86.1 & 17.5 & 32.2 & 73.8 & 96.4 & 37.9 & 46.2 & 79.5 & 98.3 & \underline{66.4} & \underline{62.1} & \textbf{92.3} & \underline{98.8} & 48.1 & 55.2 & 91.3 \\
    pipe fryum  & 96.3 & 17.6 & 26.0 & 92.6 & 99.4 & 79.9 & 72.1 & 86.6 & \underline{99.7} & \underline{90.6} & \underline{84.4} & 88.3 & \textbf{99.8} & 89.3 & 82.1 & \underline{94.6} \\
    \midrule
    Average     & 87.46 & 19.62 & 27.21 & 78.20 & 97.25 & 45.41 & 46.85 & 87.44 & 96.01 & 44.48 & 44.90 & 84.13 & \underline{98.09} & \underline{58.51} & \underline{59.37} & \underline{89.36} \\
    \bottomrule
  \end{tabular}
  \vspace{3pt}
  \begin{tabular}{@{}c|*{3}{cccc|}cccc@{}}
    \toprule
    Category
    & \multicolumn{4}{c|}{O2MAG} & \multicolumn{4}{c|}{DualAnoDiff$^\ast$}
    & \multicolumn{4}{c|}{SeaS} & \multicolumn{4}{c}{ContextDefect} \\
    \cmidrule(lr){2-5}\cmidrule(lr){6-9}\cmidrule(lr){10-13}\cmidrule(l){14-17}
    & AUC & AP & F1 & PRO & AUC & AP & F1 & PRO
    & AUC & AP & F1 & PRO & AUC & AP & F1 & PRO \\
    \midrule
    candle      & 94.6 & 27.0 & 33.3 & 81.2 & 92.1 & 18.3 & 28.3 & 85 & 91.6 & 20.3 & 29.8 & 77.7 & \textbf{99.7} & \textbf{40.2} & \textbf{45.1} & \textbf{94.1} \\
    capsules    & \underline{99.4} & 62.0 & 59.1 & 86.0 & 97.5 & 51.2 & 50.6 & 80.7 & 99.2 & 60.7 & 64.8 & 80.3 & \textbf{99.7} & \textbf{71.1} & \textbf{66.7} & \textbf{91.4} \\
    cashew      & 96.6 & 54.8 & 56.7 & 90.7 & \textbf{99.8} & \textbf{95} & \textbf{92.9} & 92.4 & 97.9 & 80.5 & 77.9 & 87.4 & \textbf{99.8} & 81 & 76.8 & 93.9 \\
    chewing gum & 99.2 & 79.5 & 75.5 & 89.8 & 99.4 & 65.5 & 59.5 & 90.4 & 99.5 & 81.7 & 75.3 & 91.2 & \textbf{99.8} & \underline{85.4} & \underline{78.9} & \textbf{92.9} \\
    fryum       & \textbf{97.7} & 62.7 & 60.9 & 78.8 & \underline{97.6} & 55.3 & 55.9 & \underline{91.1} & 96.4 & 63.4 & 56.3 & 77.4 & 97.4 & \underline{65} & \underline{61.2} & 82.3 \\
    macaroni1   & \underline{99.7} & 32.0 & 40.3 & 90.4 & 94.5 & 5.2 & 11.1 & 90.2 & 99.6 & 25.9 & 34.6 & 89.4 & \textbf{100} & \textbf{57.2} & \textbf{53.9} & \underline{94} \\
    macaroni2   & 88.2 & 14.8 & \underline{27.2} & 82.8 & 96.1 & 9.5 & 12.2 & 87.7 & 97.9 & 13.6 & 20.7 & 88.9 & \textbf{99.7} & \textbf{27.5} & \textbf{35} & \textbf{96.1} \\
    pcb1        & 94.5 & 74.7 & 76.2 & 78.4 & 96.1 & 70.9 & 68.5 & 76.8 & \underline{98.6} & \textbf{90.0} & \textbf{86.9} & 80.2 & \textbf{99.7} & \underline{87.3} & 78.5 & \textbf{89.7} \\
    pcb2        & 94.5 & 16.4 & 27.8 & 81.2 & 96.4 & \textbf{34.4} & \textbf{43.3} & \underline{85.1} & 91.0 & 30.1 & 39.0 & 71.8 & \textbf{97.3} & 25.6 & 33.1 & 83.1 \\
    pcb3        & 96.0 & 30.5 & 38.1 & 83.2 & 96.5 & 25.9 & 35 & 80.6 & 94.8 & \underline{48.5} & \underline{49.9} & 79.4 & 97.2 & \textbf{58.4} & \textbf{58.2} & 81.1 \\
    pcb4        & 97.2 & 40.7 & 46.0 & 87.2 & 98 & \textbf{68.5} & \textbf{68.9} & 85.4 & 97.3 & 48.1 & 47.1 & 86.8 & \textbf{99.4} & 58.4 & 57.1 & \underline{91.6} \\
    pipe fryum  & 98.6 & 55.2 & 55.9 & 92.4 & \underline{99.7} & \textbf{93.8} & \textbf{86.2} & \textbf{95.4} & 98.9 & 88.9 & 82.9 & 82.6 & \textbf{99.8} & 88.5 & 81.6 & 94.1 \\
    \midrule
    Average     & 96.35 & 45.86 & 49.75 & 85.18 & 96.98 & 49.46 & 51.03 & 86.73 & 96.89 & 54.31 & 55.43 & 82.75 & \textbf{99.13} & \textbf{62.13} & \textbf{60.51} & \textbf{90.36} \\
    \bottomrule
  \end{tabular}}
\end{table*}

\twocolumn[{
\begin{minipage}[t]{0.48\textwidth}
  \centering
  \includegraphics[width=0.8\linewidth]{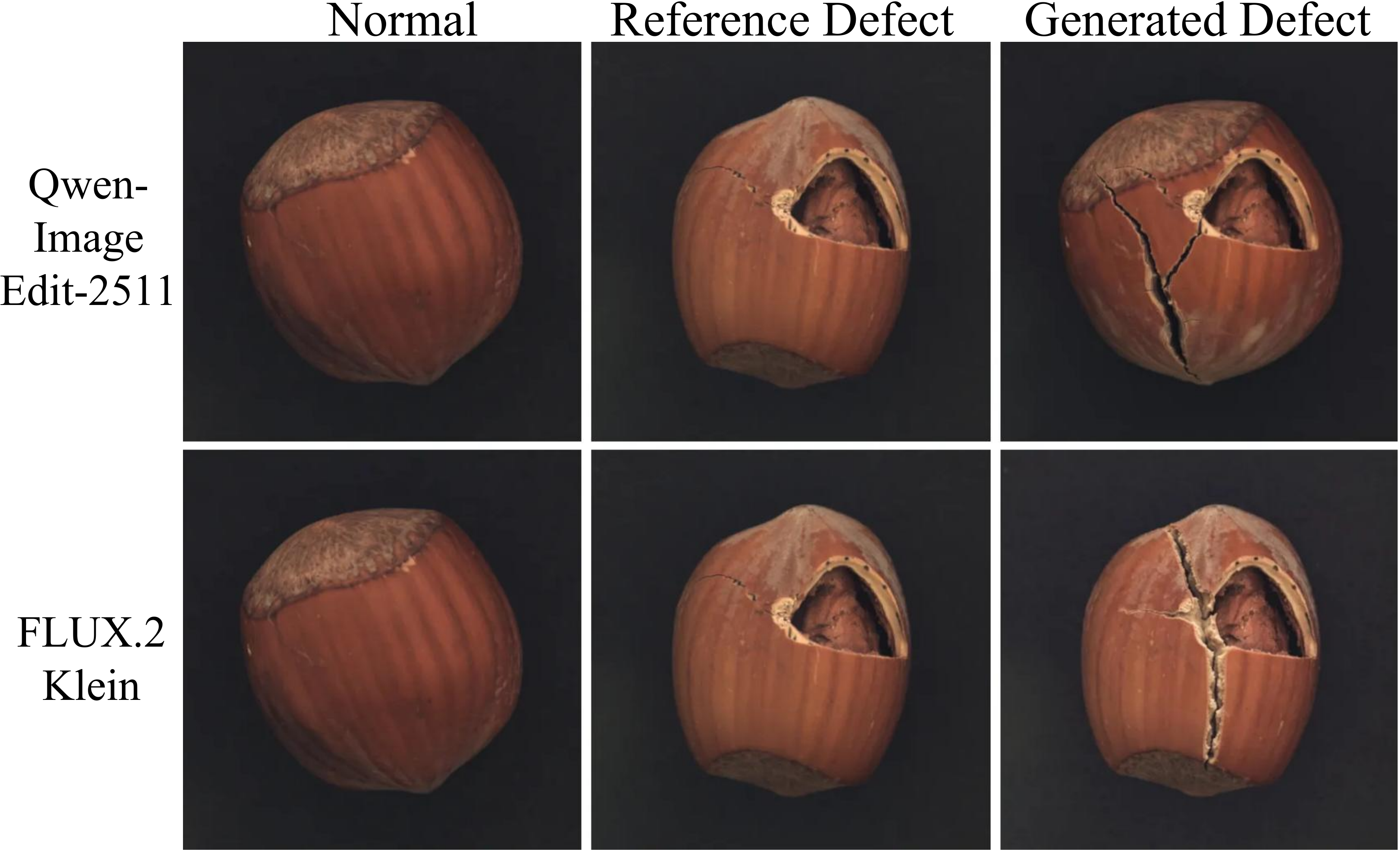}
  \captionof{figure}{Qualitative comparison of pretrained backbones without
  fine-tuning. Qwen-Image-Edit-2511 preserves the target object's pose and
  shape, whereas FLUX.2-klein incorrectly edits the reference defect image.}
  \label{fig:supp:backbone_selection}
\end{minipage}
\hfill
\begin{minipage}[t]{0.48\textwidth}
  \centering
  \raisebox{7pt}{%
    \includegraphics[width=\linewidth]{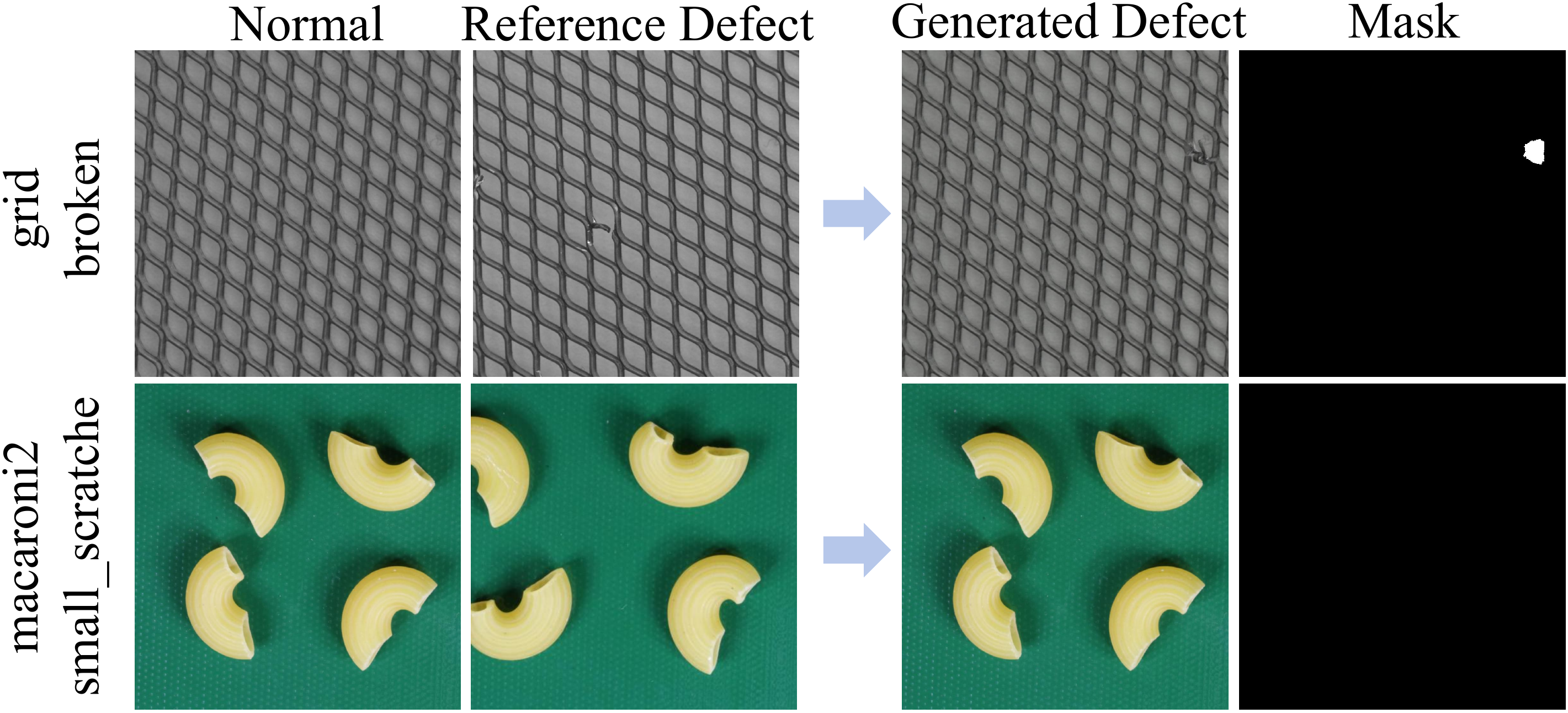}}
  \captionof{figure}{Failure cases involving extremely small defects. Without
  explicit mask guidance, a generated defect may have an inaccurate shape and
  appearance (top) or be missed entirely (bottom).}
  \label{fig:supp:limitations}
\end{minipage}
\vspace{0.6em}
}]

\section{Complete Qualitative Results}
\label{sec:supp:qualitative}

\begin{figure*}[!htbp]
  \centering
  \includegraphics[width=0.9\textwidth]{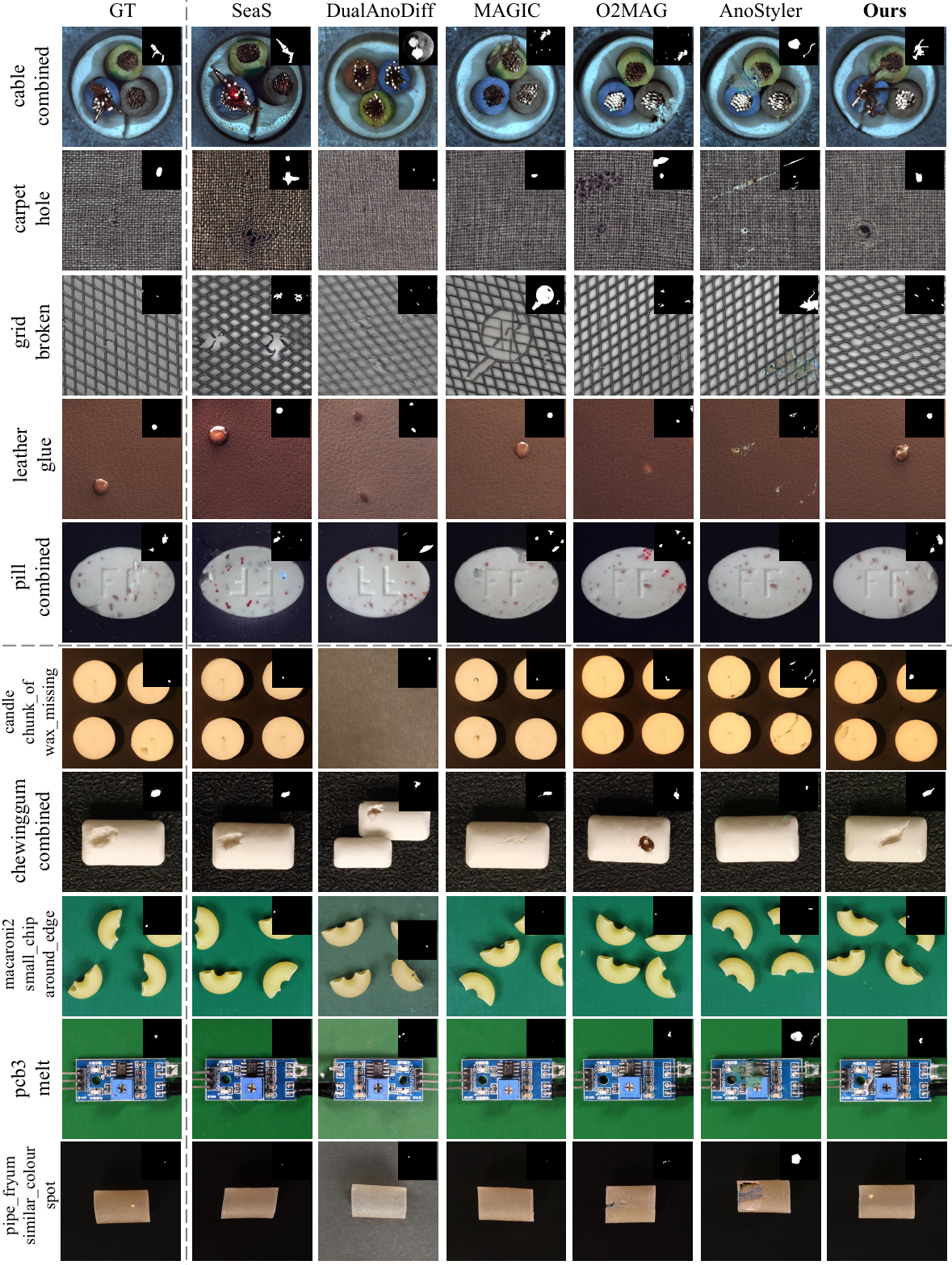}
  \caption{Additional qualitative comparison on MVTec AD (top) and VisA
  (bottom). Insets show the corresponding defect masks.}
  \label{fig:supp:generation_qualitative}
\end{figure*}

Figure~\ref{fig:supp:generation_qualitative} provides additional comparisons
with representative baselines on MVTec AD and VisA. ContextDefect generates
realistic defects without requiring an input mask while avoiding the normal-region
corruption or inaccurate defect placement observed in several baselines.

Figures~\ref{fig:supp:qual_mvtec_bottle}--\ref{fig:supp:qual_mvtec_zipper}
and Figures~\ref{fig:supp:qual_visa_candle}--\ref{fig:supp:qual_visa_pipe_fryum}
present qualitative results for every product category in MVTec-AD and VisA,
respectively.

\section{Backbone Selection}
\label{sec:supp:backbone_selection}

ContextDefect is not tied to a particular pretrained model and can be
instantiated with any in-context image-editing backbone that supports
conditioning on multiple images. To select the backbone used in
our experiments, we directly perform inference with the pretrained weights of
FLUX.2-klein~\cite{flux-2-2025} and Qwen-Image-Edit-2511~\cite{wu2025qwenimage}, without fine-tuning either model. Both
models receive the same target normal image, reference defect image, and
instruction, allowing us to compare their native in-context editing ability.

As shown in
Fig.~\ref{fig:supp:backbone_selection}, Qwen-Image-Edit-2511 correctly applies
the defect to the target normal image while preserving its original pose and
shape. In contrast, FLUX.2-klein struggles to distinguish the roles of the
target normal image and reference defect image, and instead adds a new defect
directly to the reference defect image.
The results show that the native in-context editing ability of Qwen-Image-Edit-2511 might be more suitable for our defect editing task.
Accordingly, we use
Qwen-Image-Edit-2511 as the backbone in all subsequent experiments. The choice
is an implementation decision rather than a restriction of the proposed
framework.

\section{Limitations}
\label{sec:supp:limitations}

Although ContextDefect eliminates the need for defect masks at inference, it is
less effective at generating extremely small defects. Under this mask-free
setting, the model must infer both defect location and scale from the normal and
reference images without explicit spatial guidance. As shown in
Fig.~\ref{fig:supp:limitations}, subtle defects may therefore be missed or
generated with inaccurate shapes and appearances.

\newcommand{\suppQualFigure}[5][\textwidth]{%
\begin{figure*}[t]
  \centering
  \includegraphics[width=#1]{#2}
  \caption{#3 qualitative results on #4.}
  \label{#5}
\end{figure*}}

\suppQualFigure{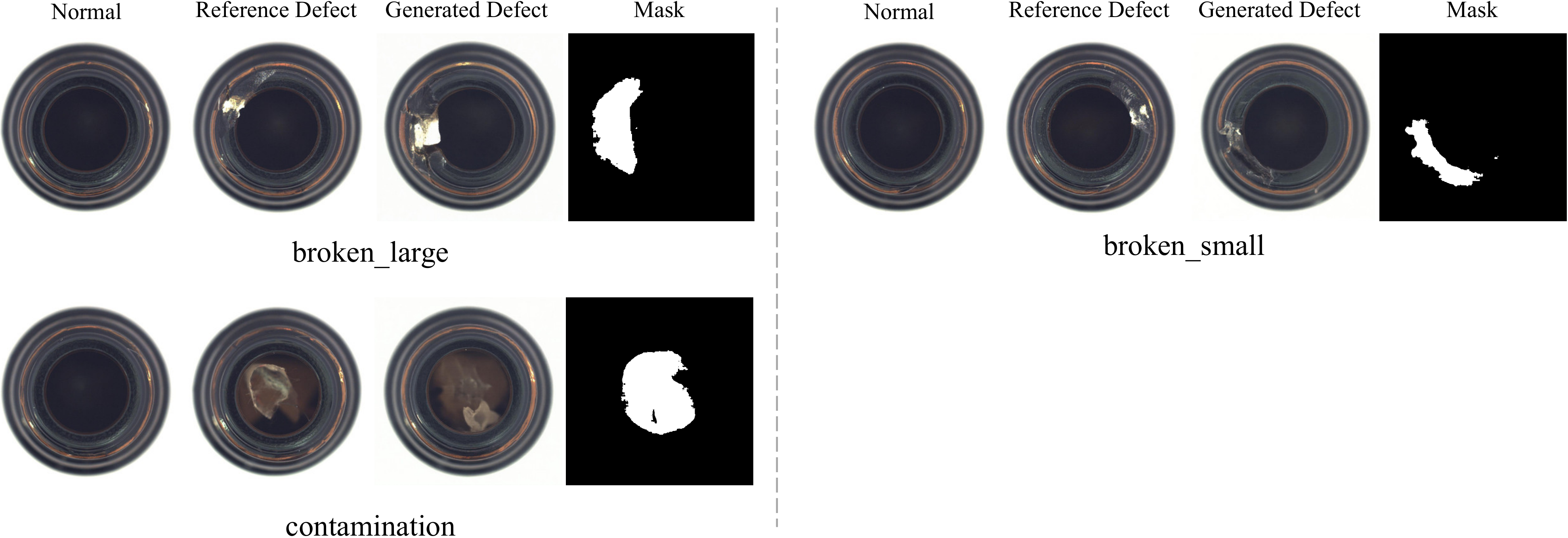}
  {bottle}{MVTec-AD}{fig:supp:qual_mvtec_bottle}
\suppQualFigure{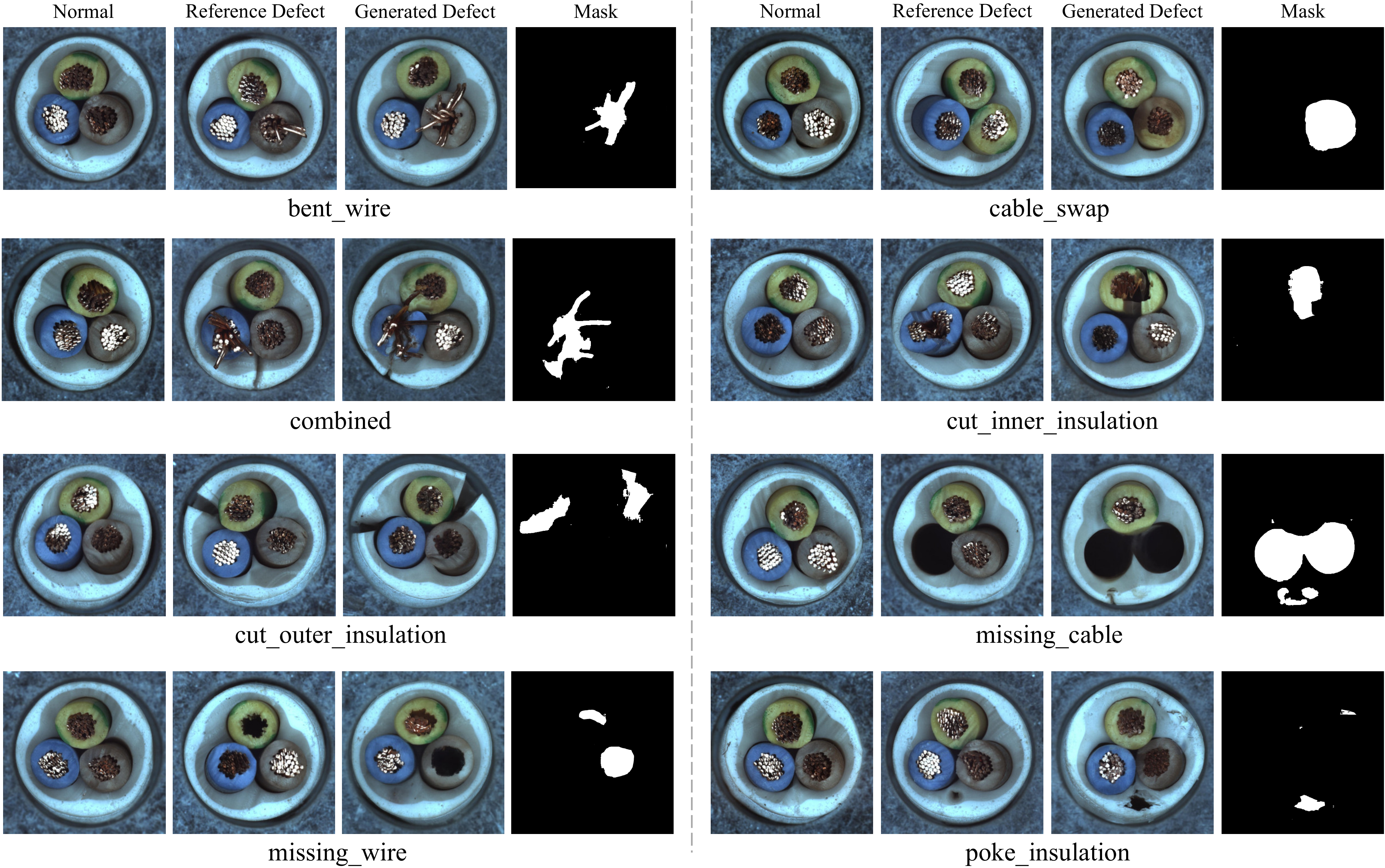}
  {cable}{MVTec-AD}{fig:supp:qual_mvtec_cable}
\suppQualFigure{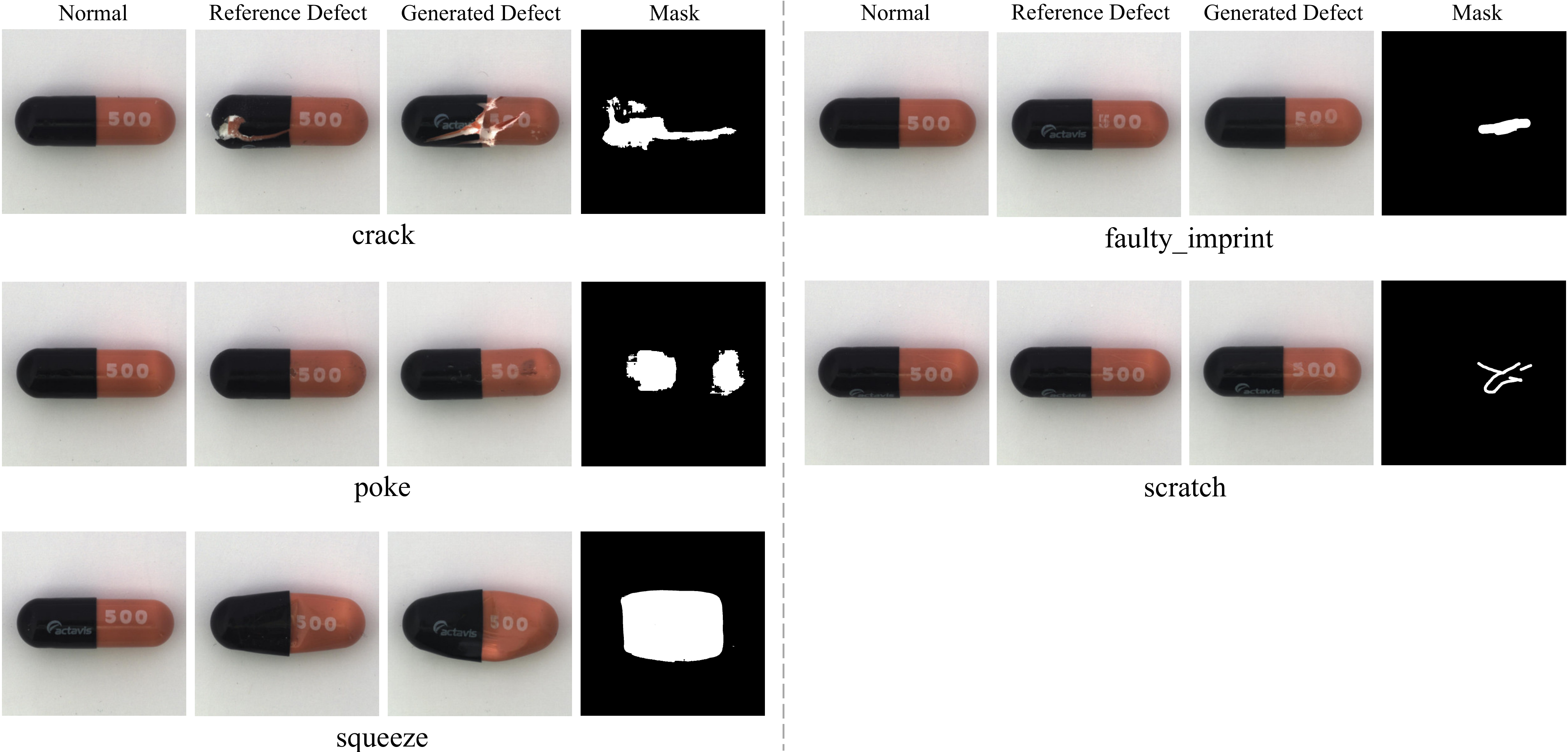}
  {capsule}{MVTec-AD}{fig:supp:qual_mvtec_capsule}
\suppQualFigure{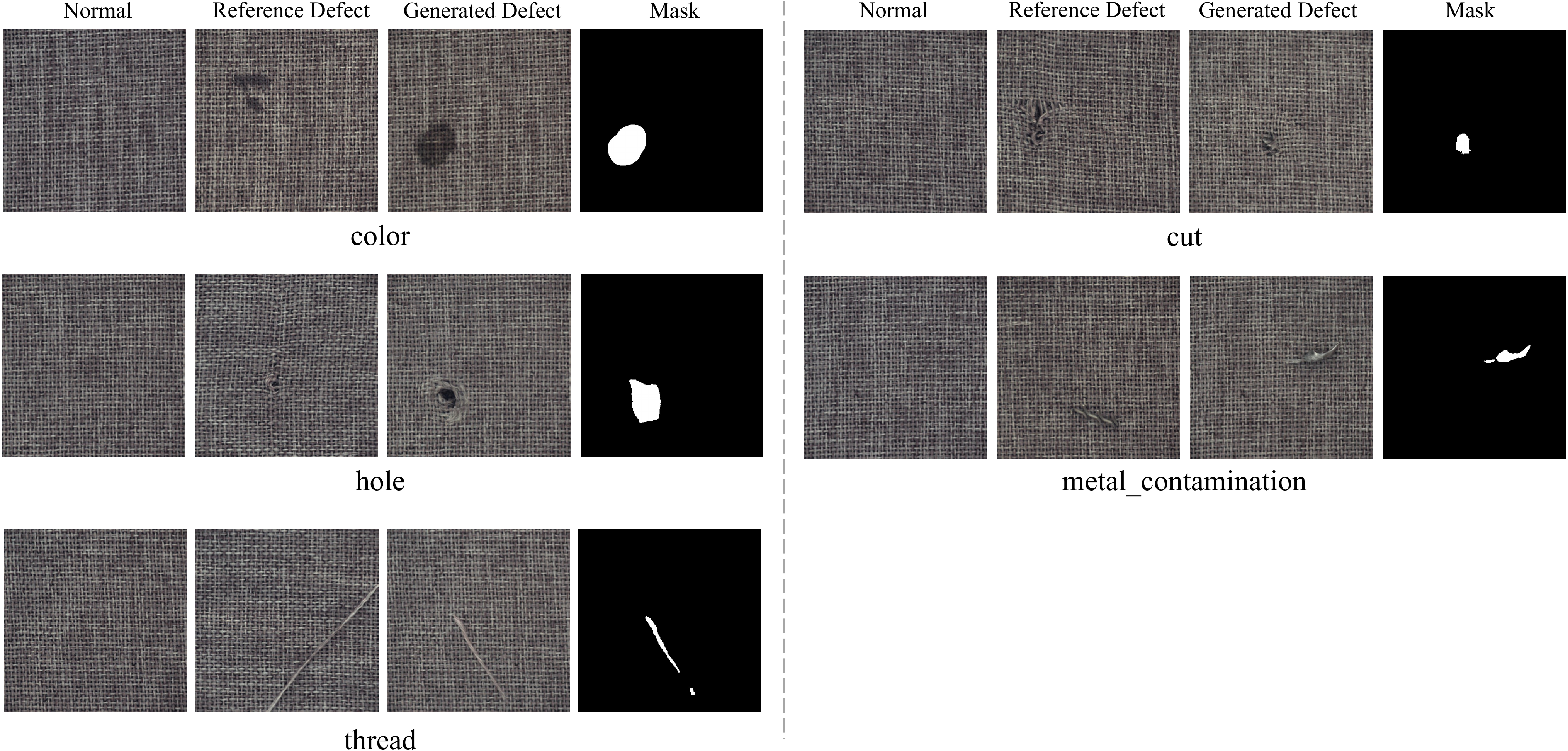}
  {carpet}{MVTec-AD}{fig:supp:qual_mvtec_carpet}
\suppQualFigure{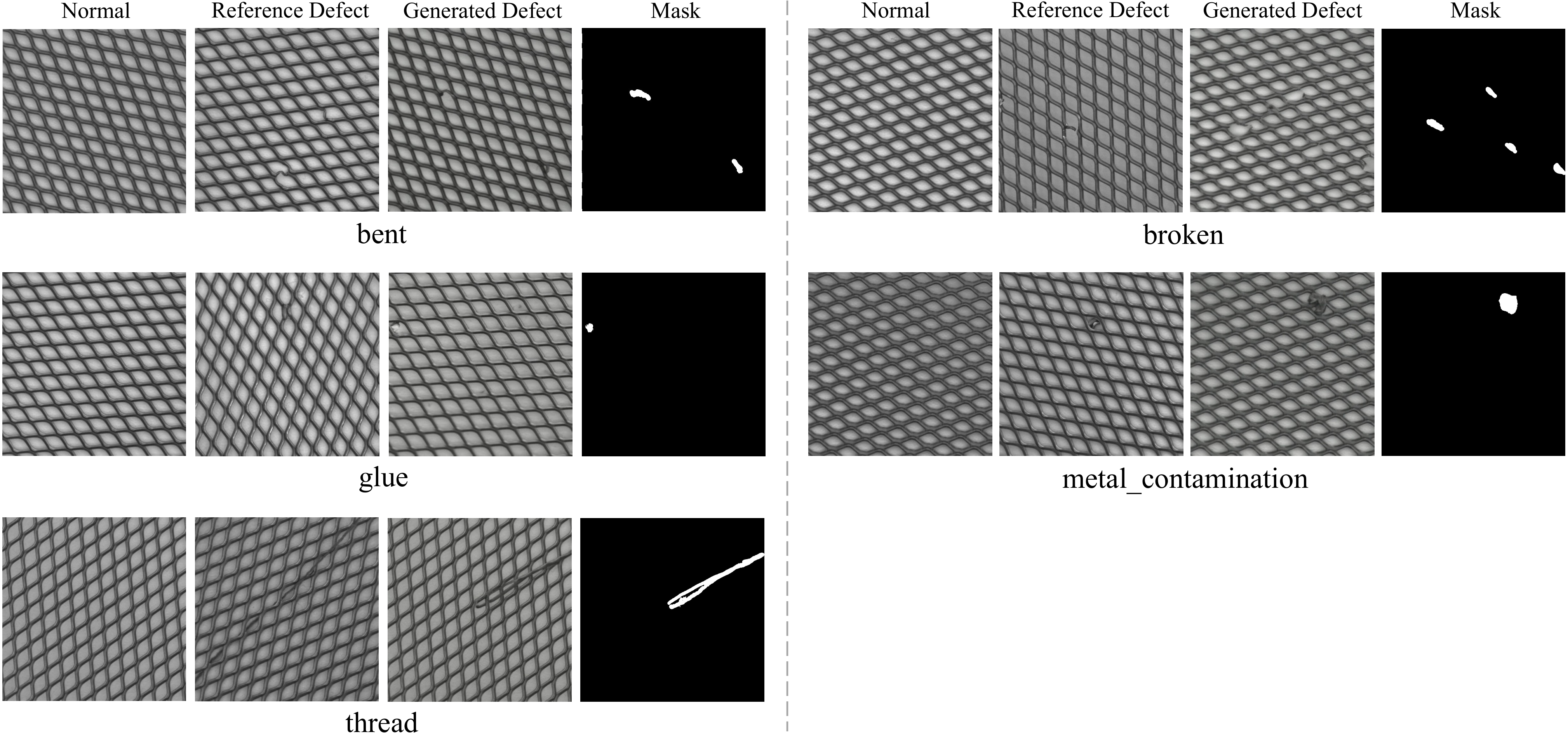}
  {grid}{MVTec-AD}{fig:supp:qual_mvtec_grid}
\suppQualFigure{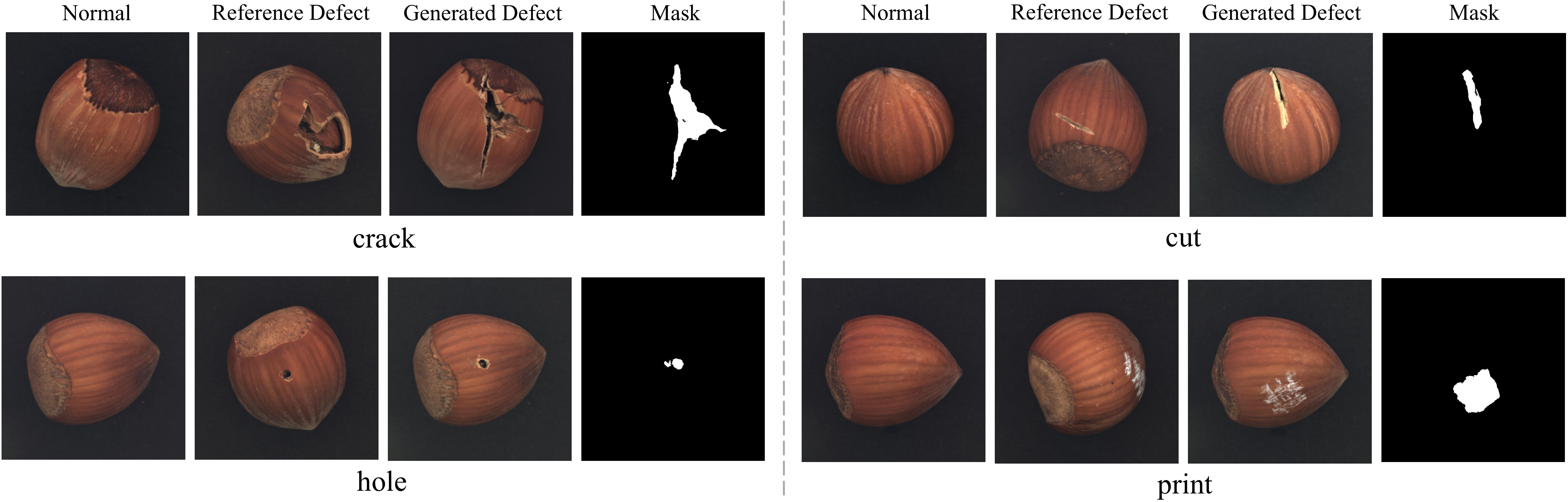}
  {hazelnut}{MVTec-AD}{fig:supp:qual_mvtec_hazelnut}
\suppQualFigure{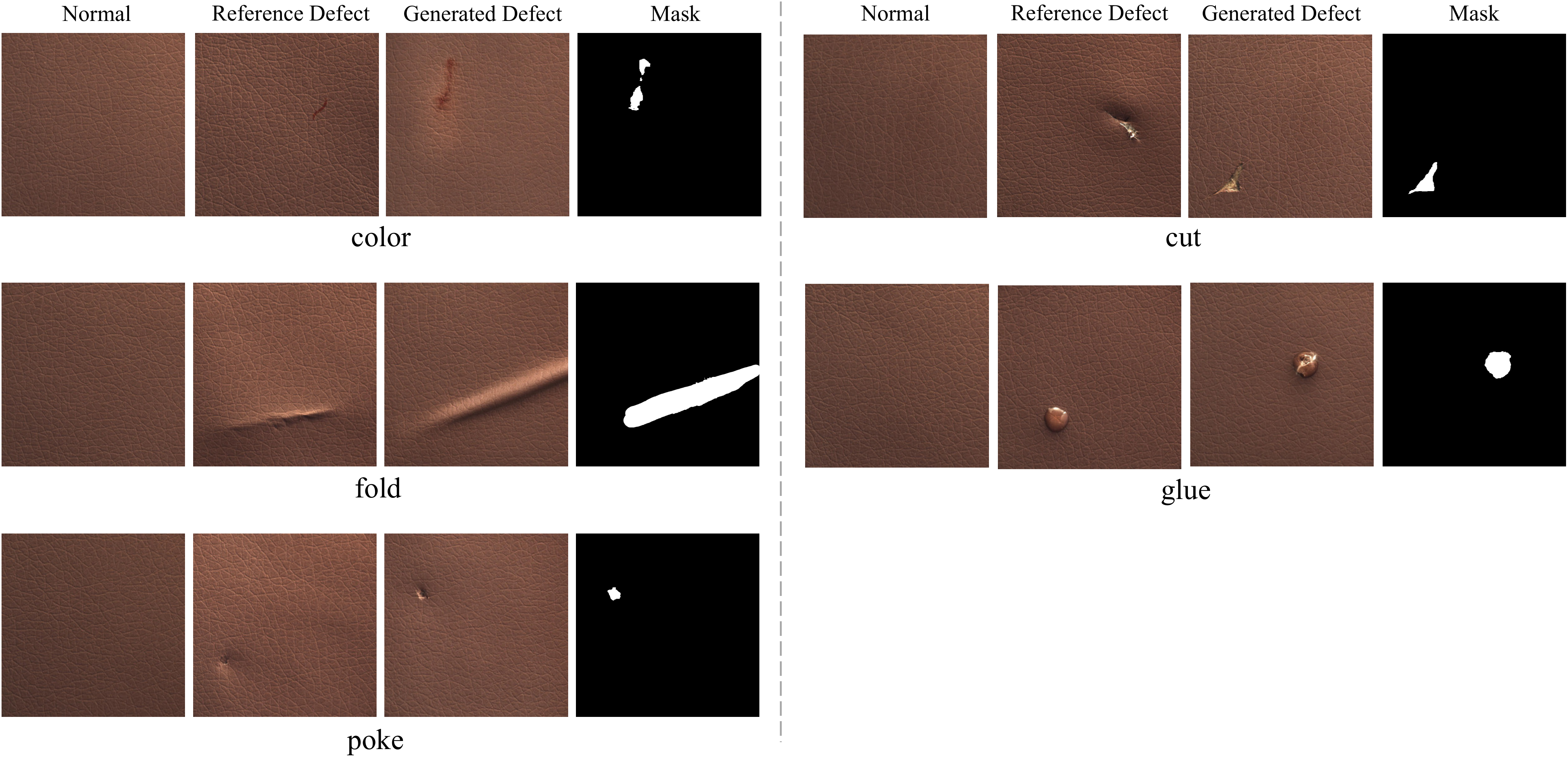}
  {leather}{MVTec-AD}{fig:supp:qual_mvtec_leather}
\suppQualFigure{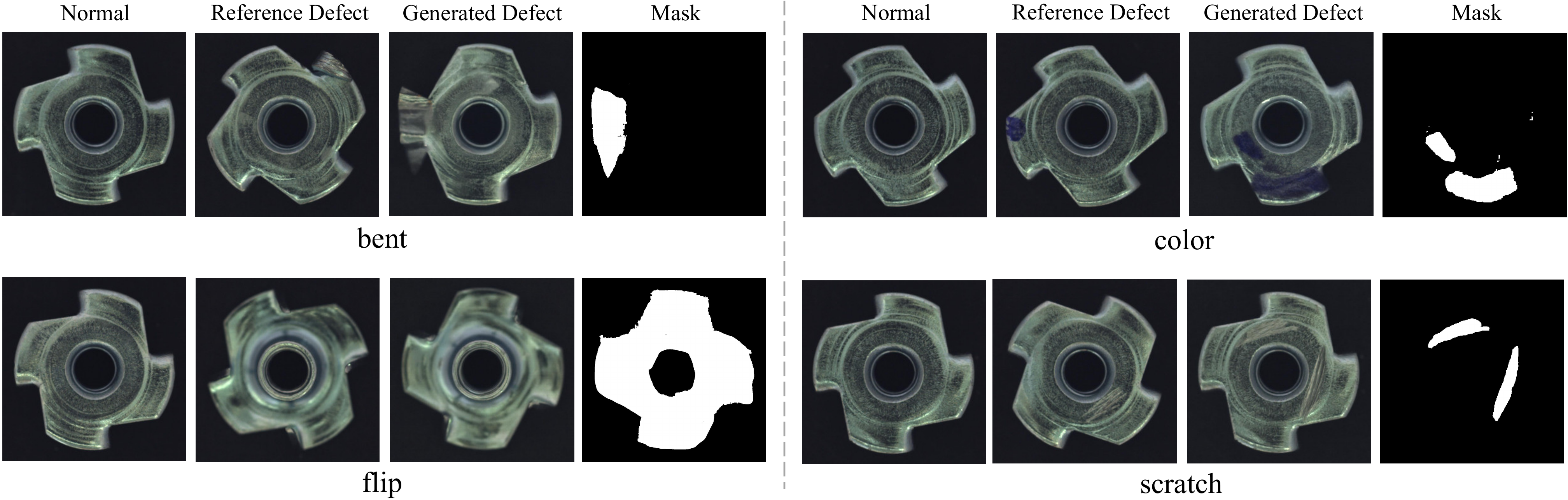}
  {metal nut}{MVTec-AD}{fig:supp:qual_mvtec_metal_nut}
\suppQualFigure{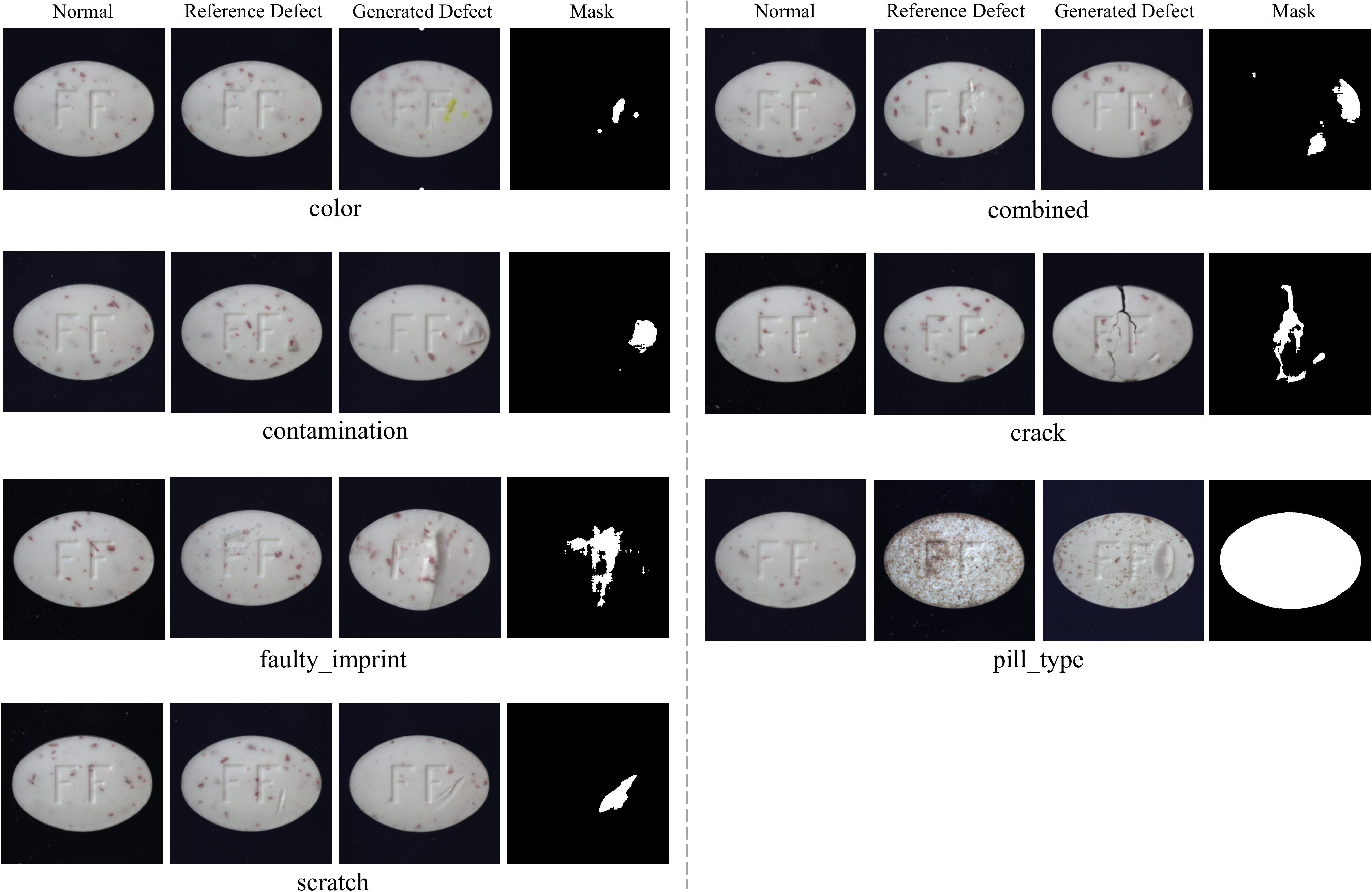}
  {pill}{MVTec-AD}{fig:supp:qual_mvtec_pill}
\suppQualFigure{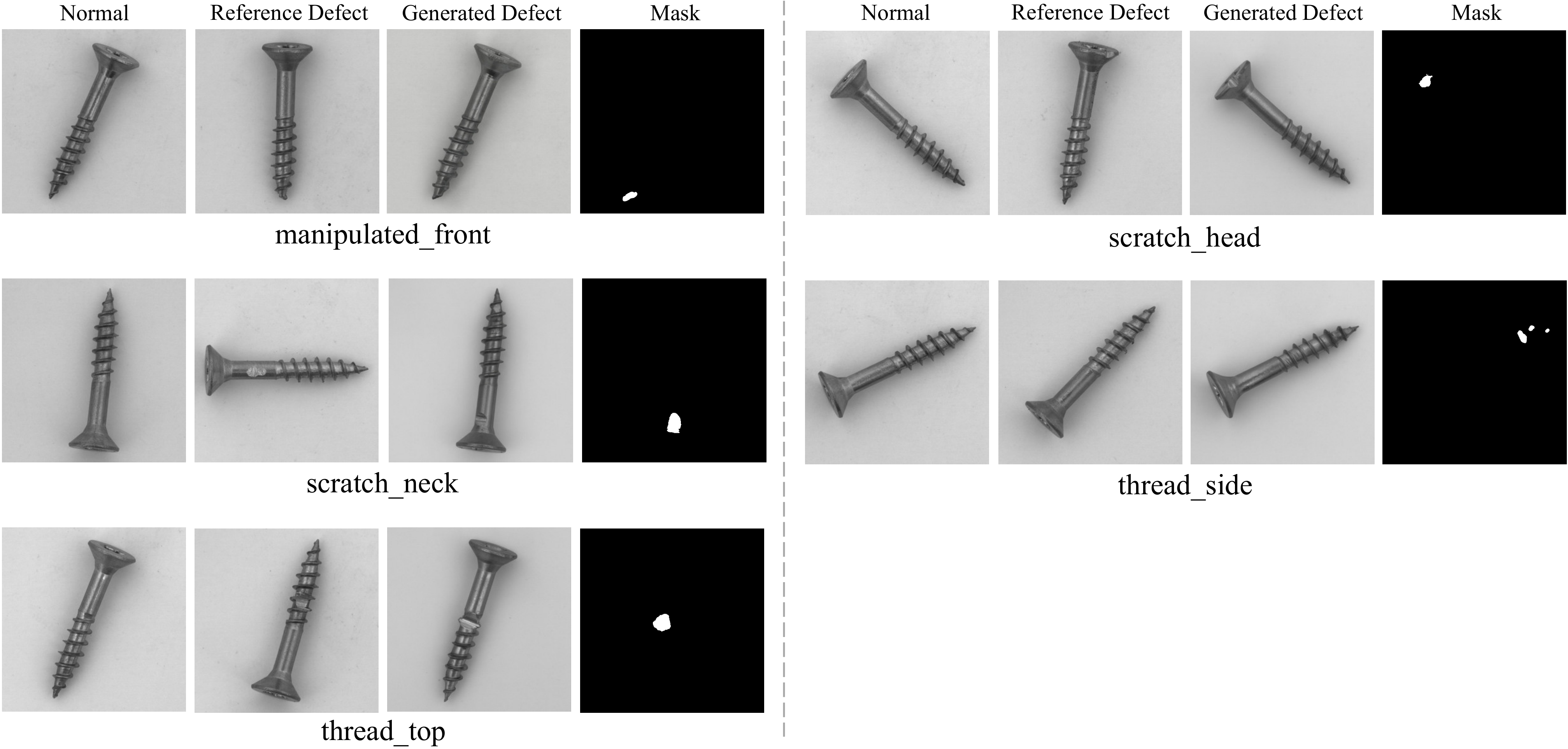}
  {screw}{MVTec-AD}{fig:supp:qual_mvtec_screw}
\suppQualFigure{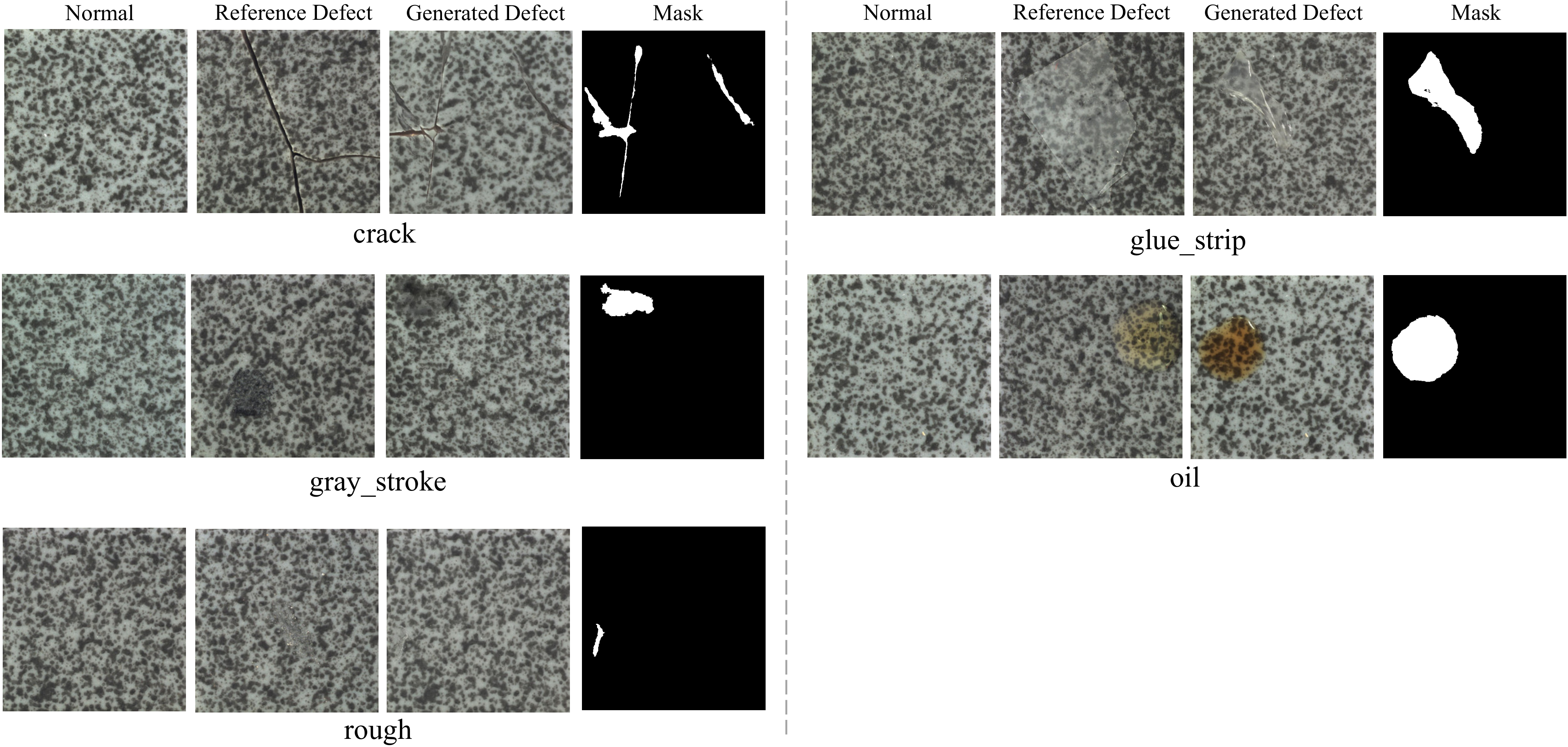}
  {tile}{MVTec-AD}{fig:supp:qual_mvtec_tile}
\suppQualFigure[0.5\textwidth]{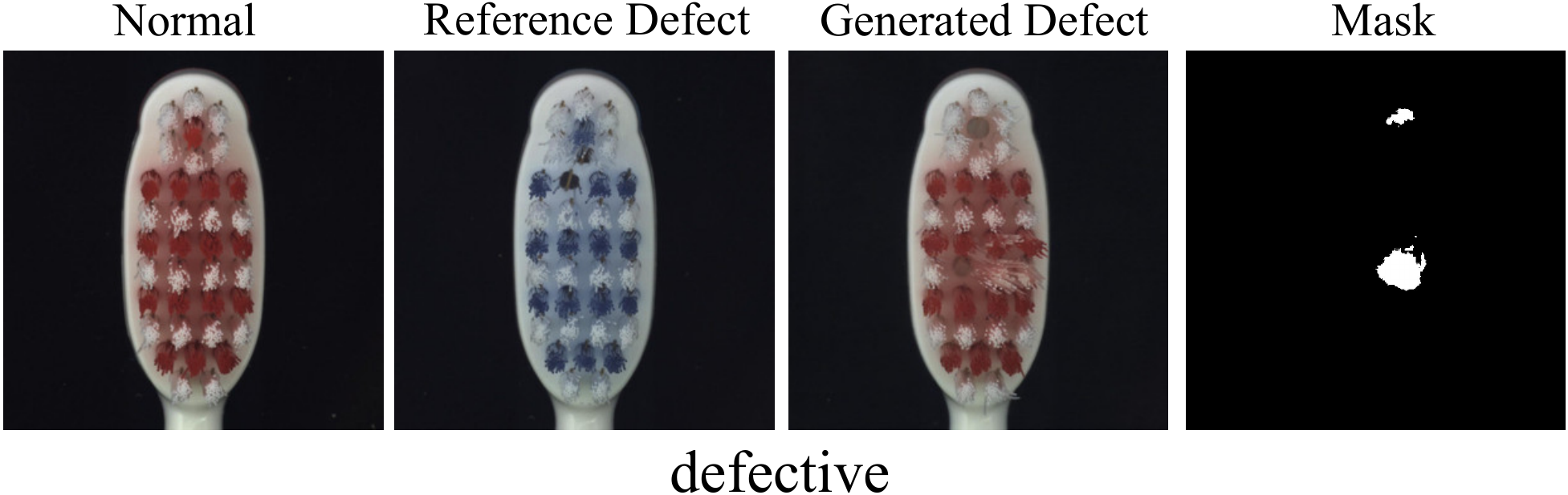}
  {toothbrush}{MVTec-AD}{fig:supp:qual_mvtec_toothbrush}
\suppQualFigure{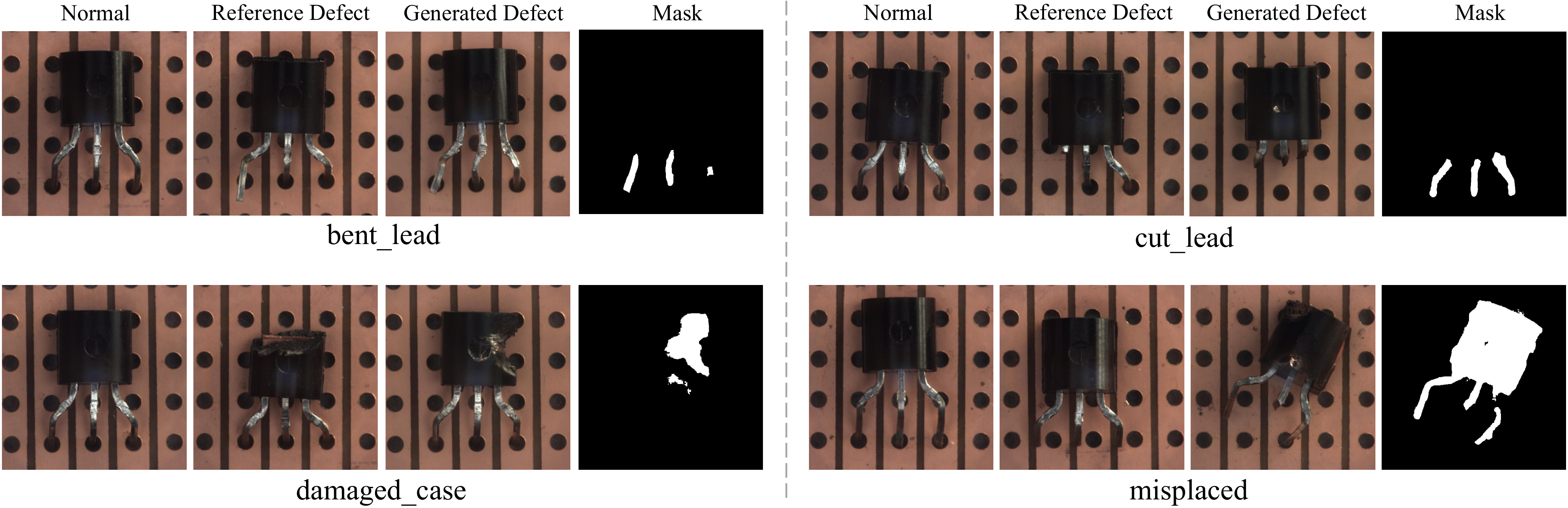}
  {transistor}{MVTec-AD}{fig:supp:qual_mvtec_transistor}
\suppQualFigure{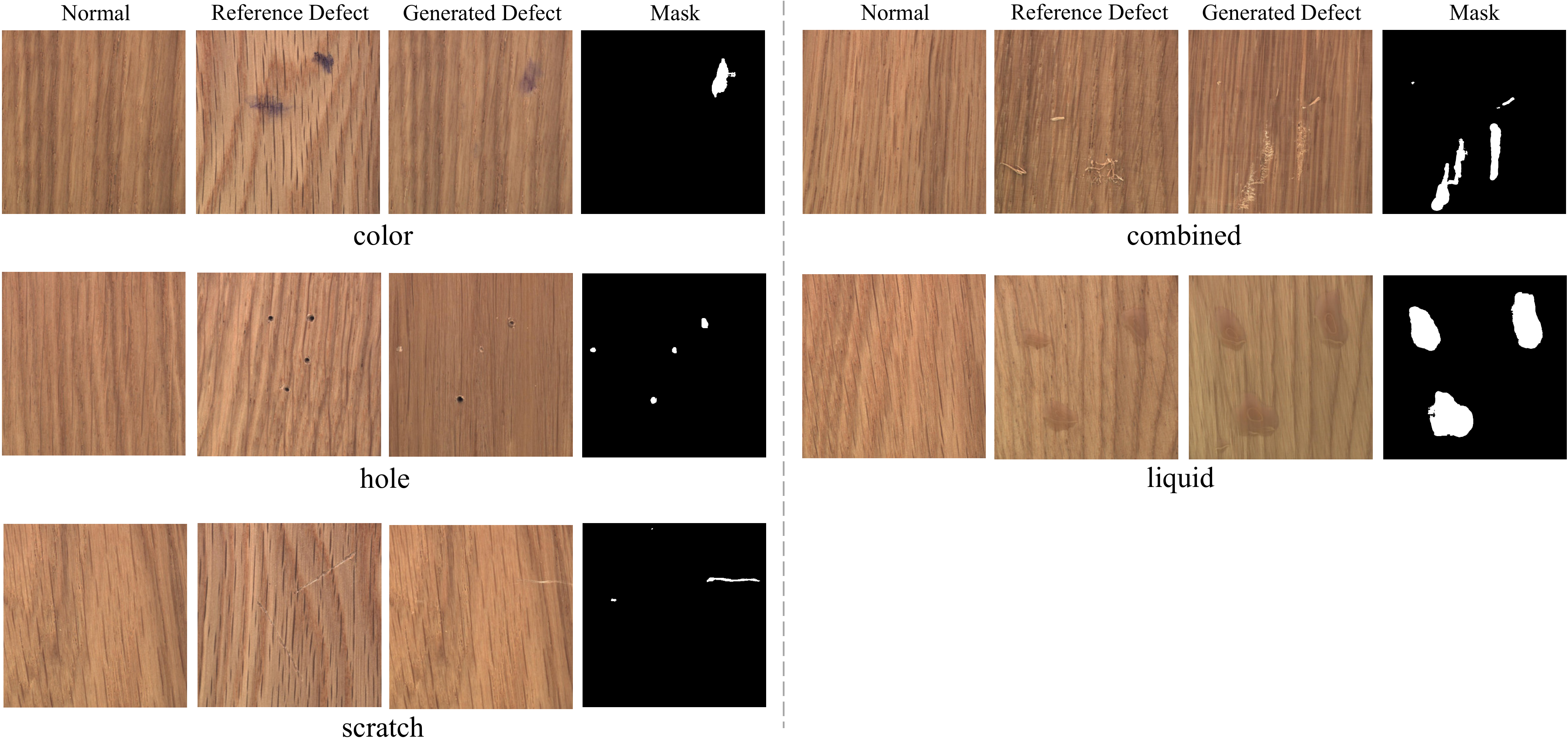}
  {wood}{MVTec-AD}{fig:supp:qual_mvtec_wood}
\suppQualFigure{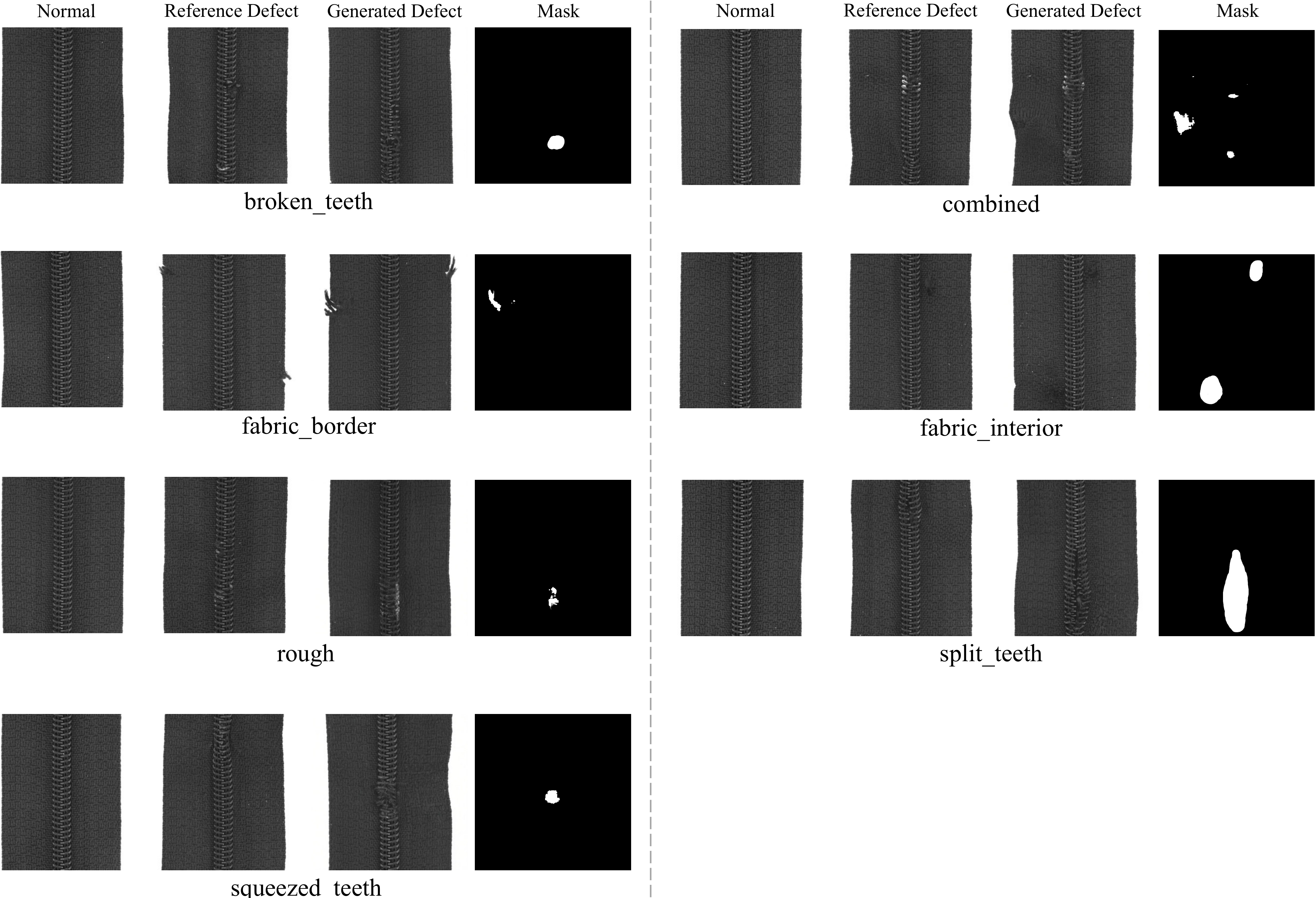}
  {zipper}{MVTec-AD}{fig:supp:qual_mvtec_zipper}

\suppQualFigure{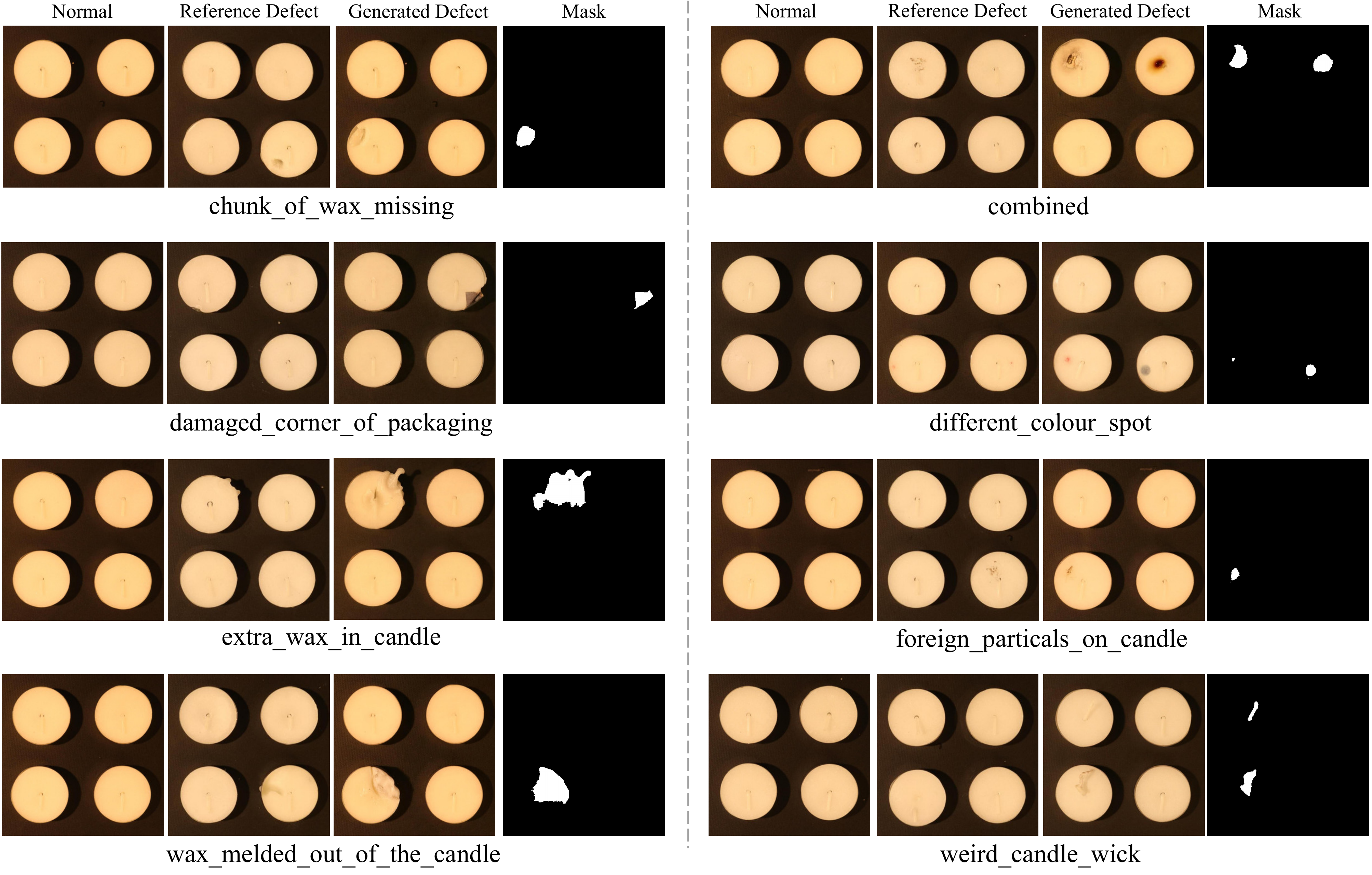}
  {candle}{VisA}{fig:supp:qual_visa_candle}
\suppQualFigure{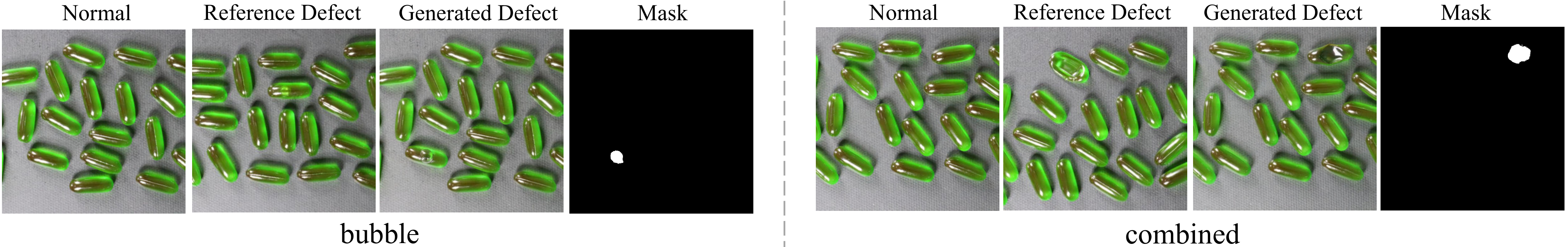}
  {capsules}{VisA}{fig:supp:qual_visa_capsules}
\suppQualFigure{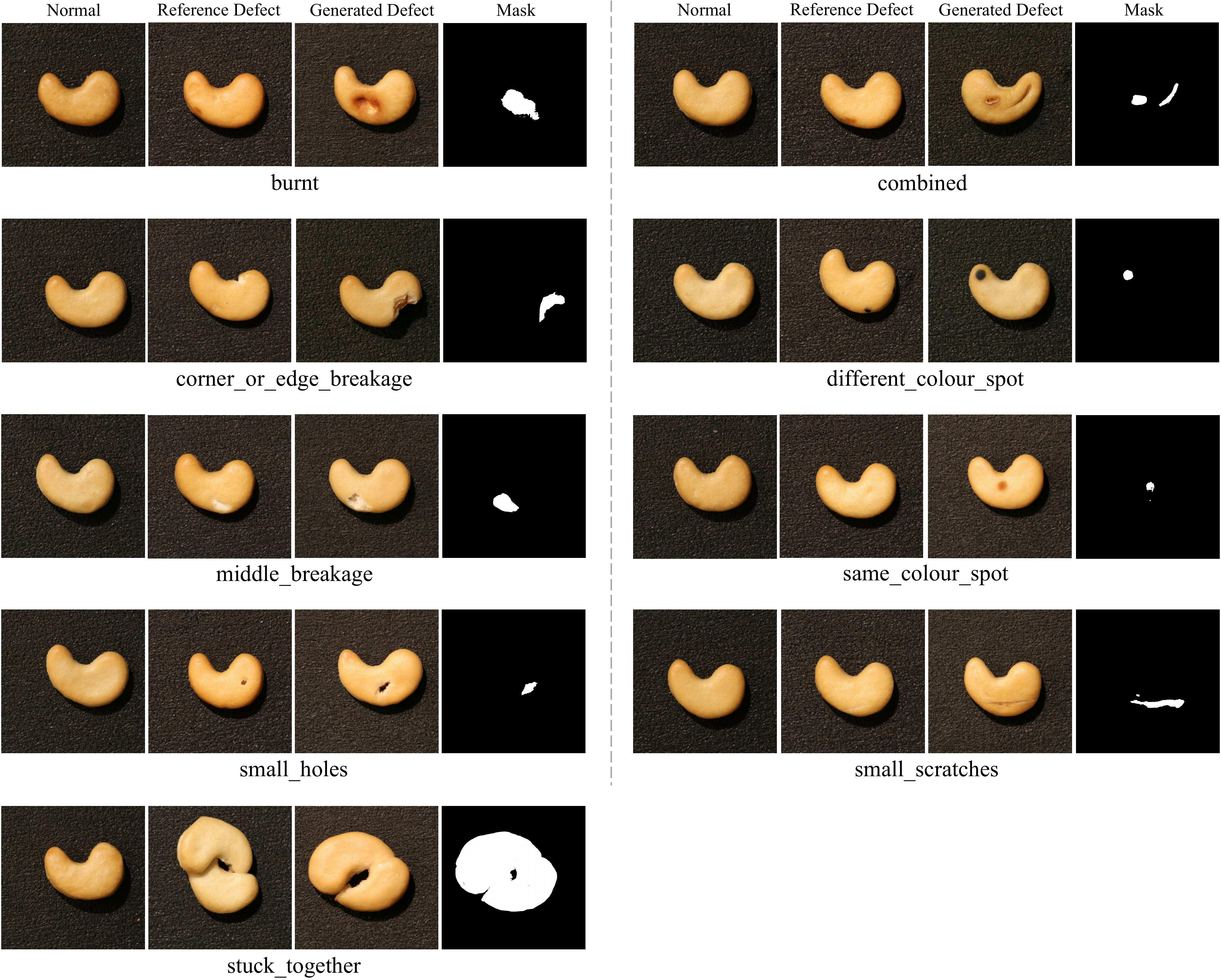}
  {cashew}{VisA}{fig:supp:qual_visa_cashew}
\suppQualFigure{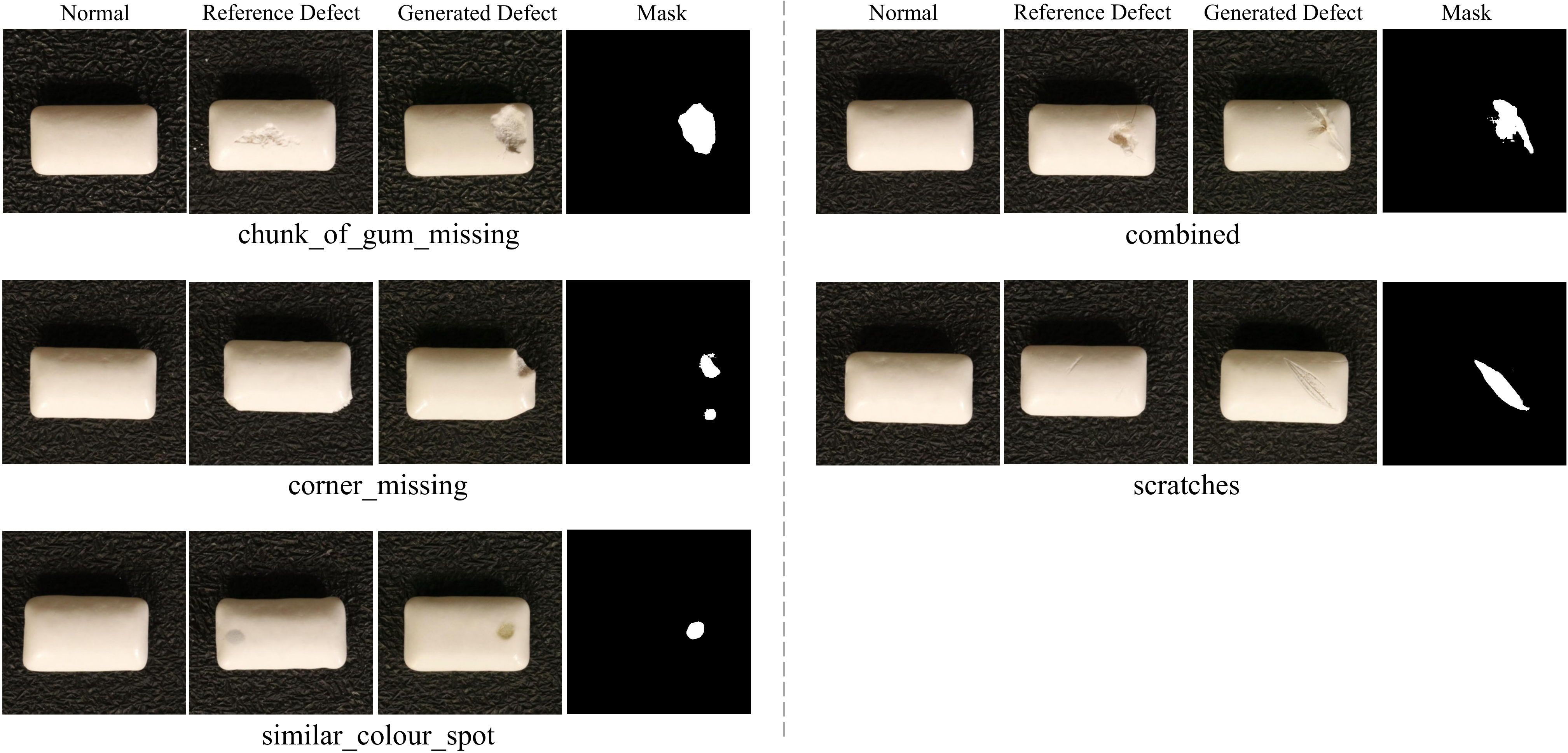}
  {chewing gum}{VisA}{fig:supp:qual_visa_chewing_gum}
\suppQualFigure{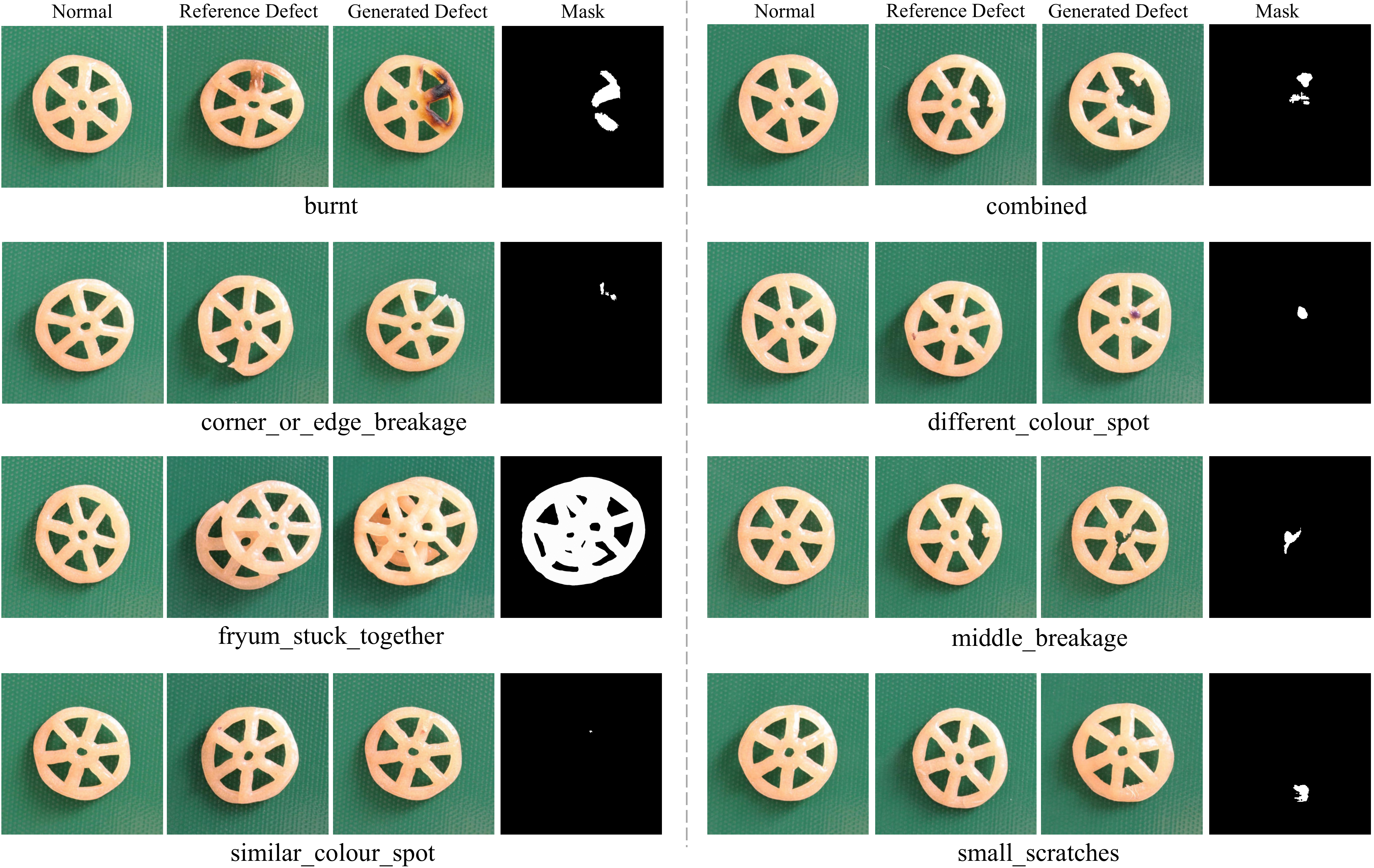}
  {fryum}{VisA}{fig:supp:qual_visa_fryum}
\suppQualFigure{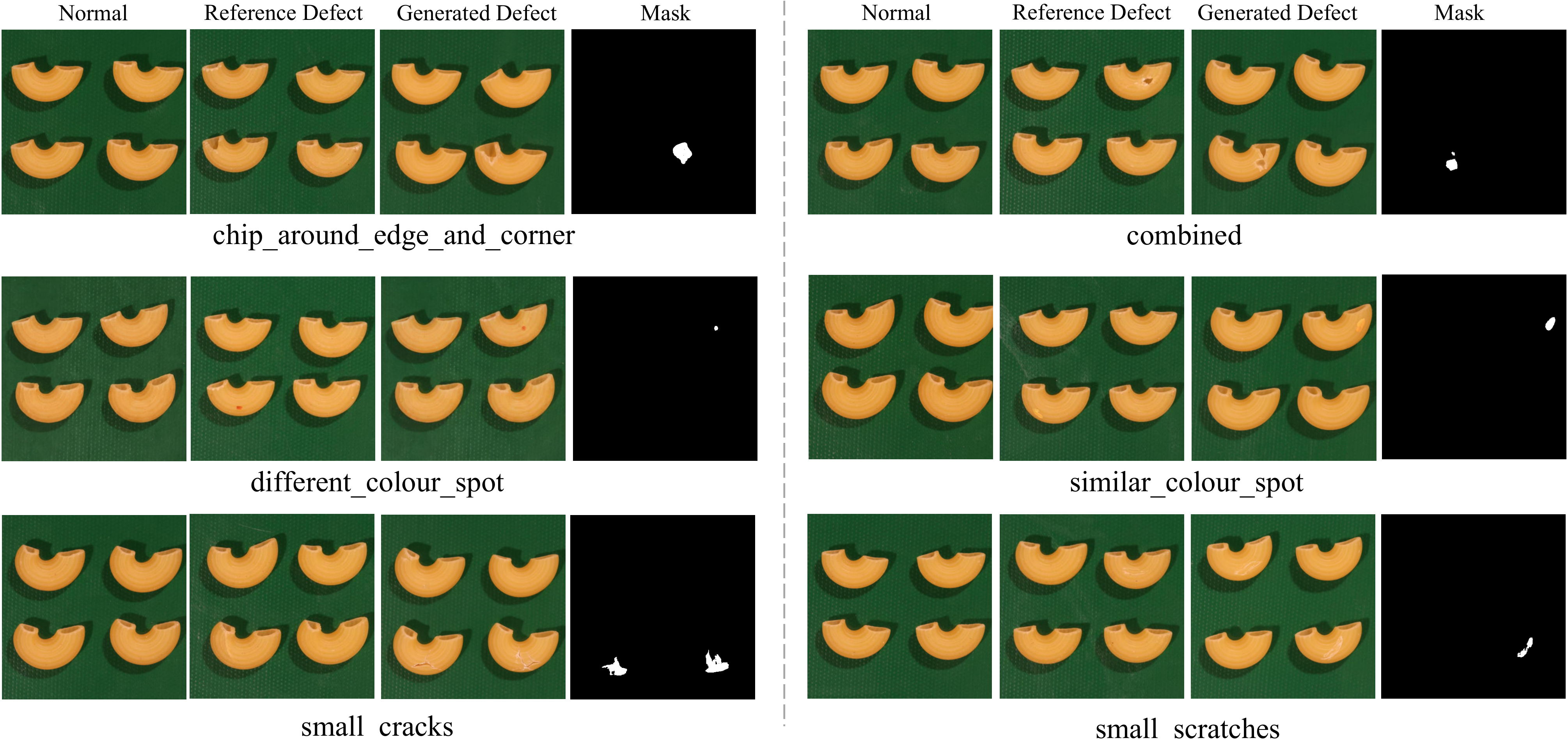}
  {macaroni1}{VisA}{fig:supp:qual_visa_macaroni1}
\suppQualFigure{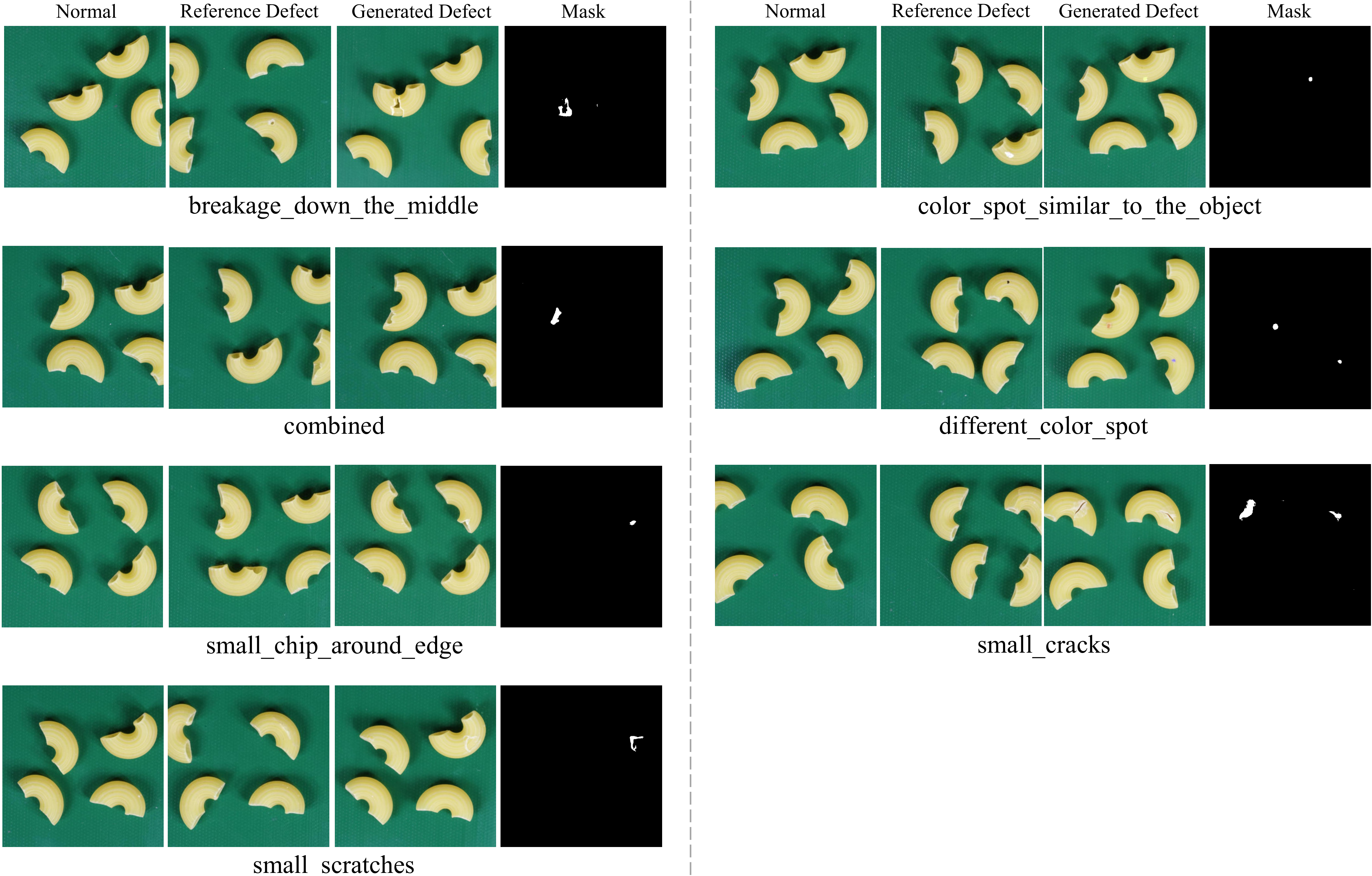}
  {macaroni2}{VisA}{fig:supp:qual_visa_macaroni2}
\suppQualFigure{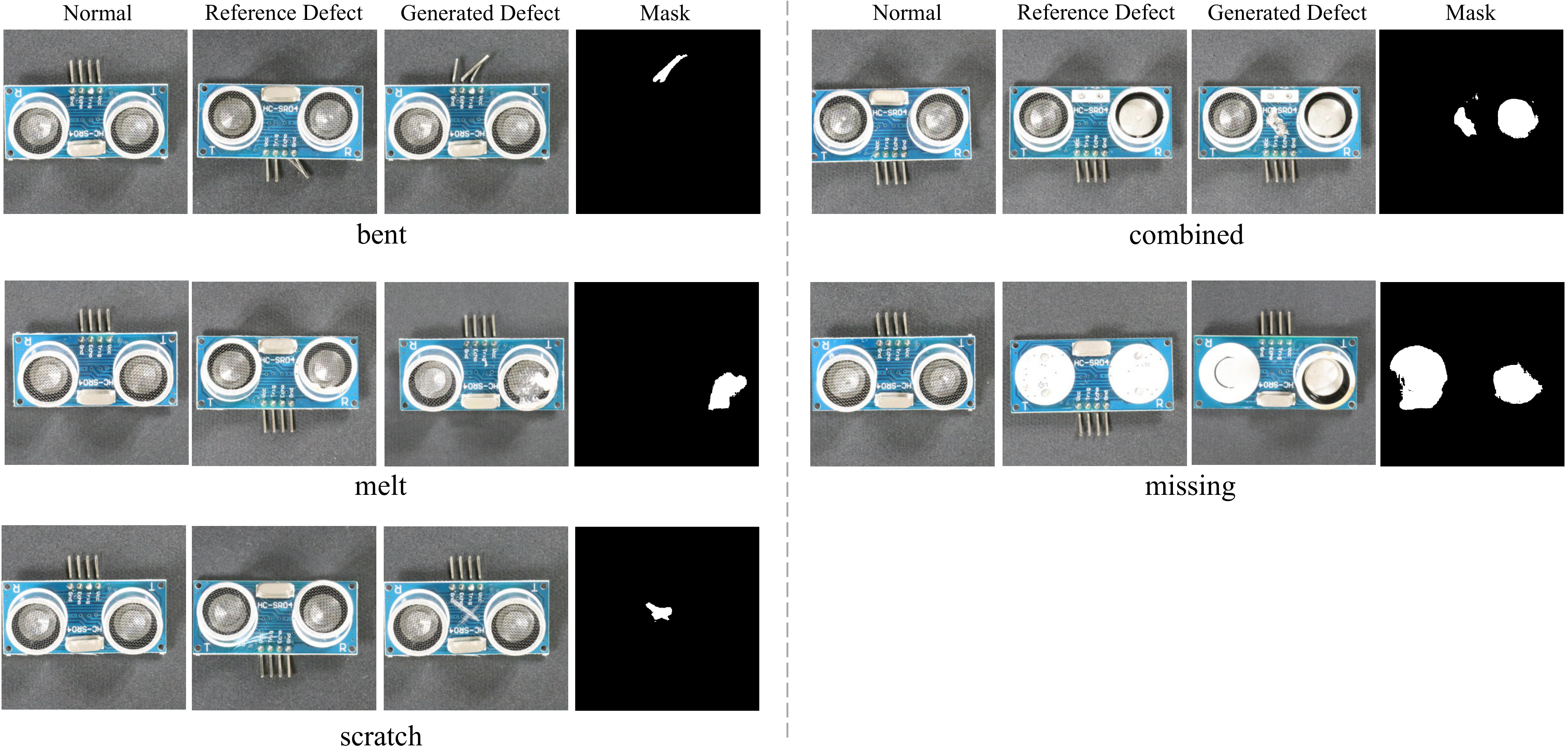}
  {pcb1}{VisA}{fig:supp:qual_visa_pcb1}
\suppQualFigure{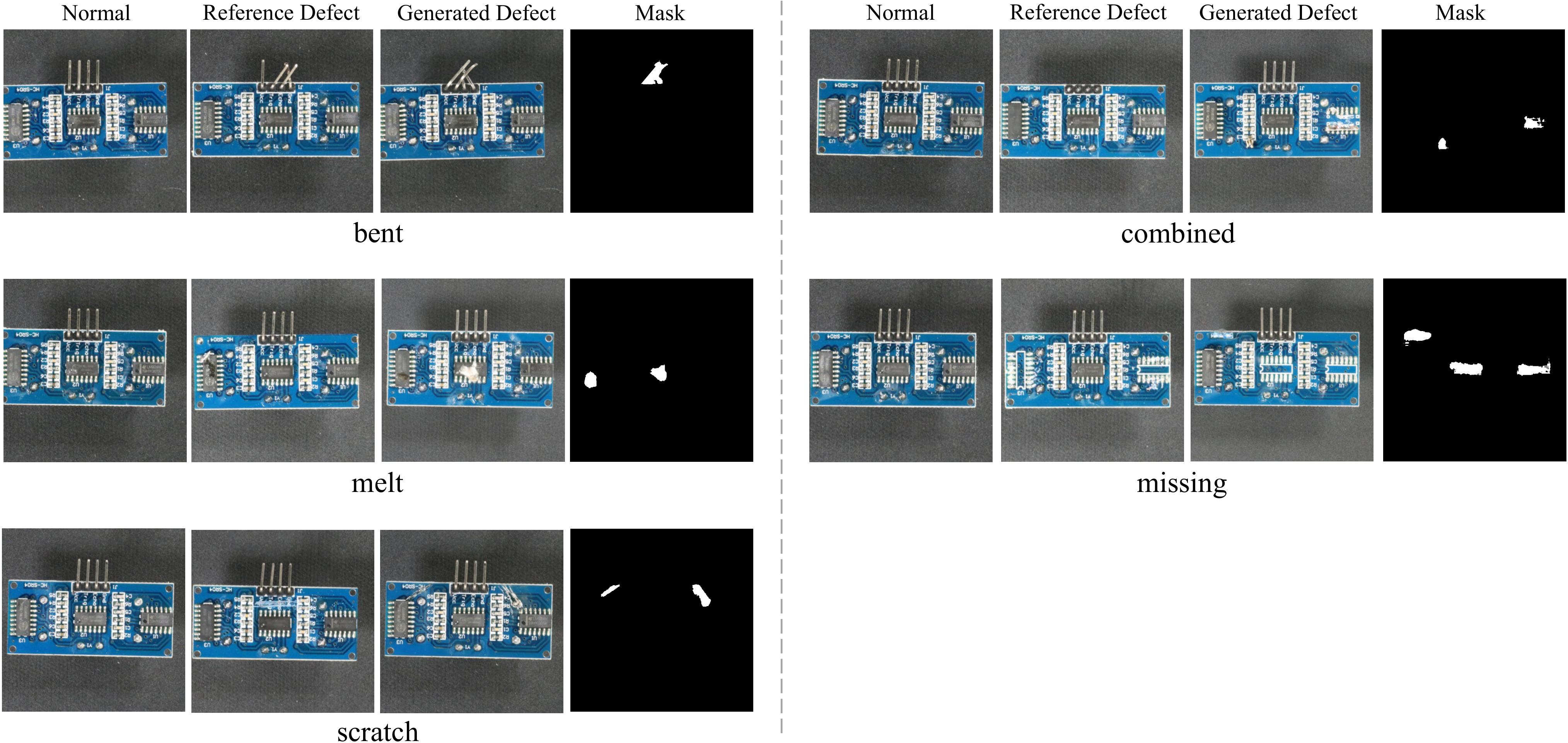}
  {pcb2}{VisA}{fig:supp:qual_visa_pcb2}
\suppQualFigure{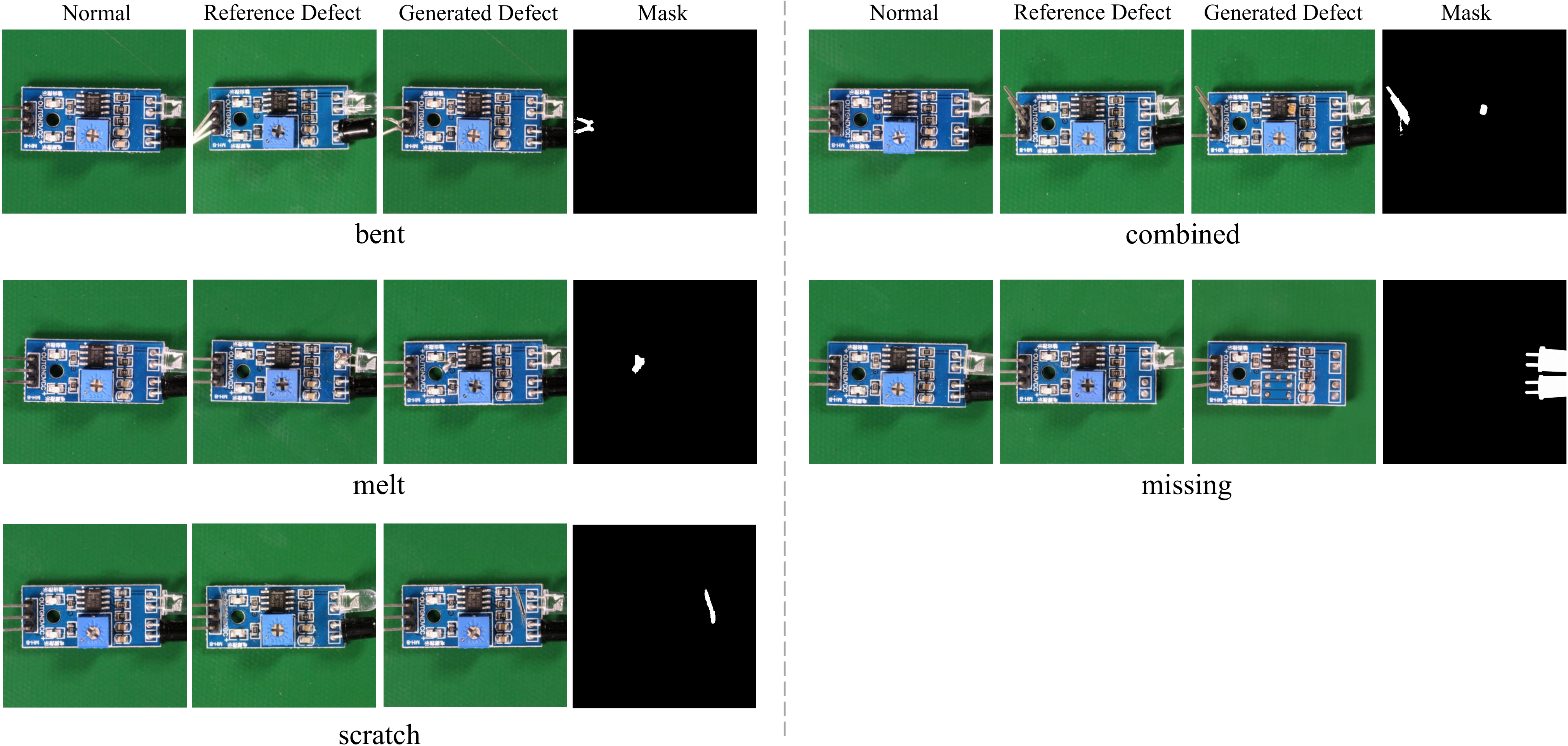}
  {pcb3}{VisA}{fig:supp:qual_visa_pcb3}
\suppQualFigure{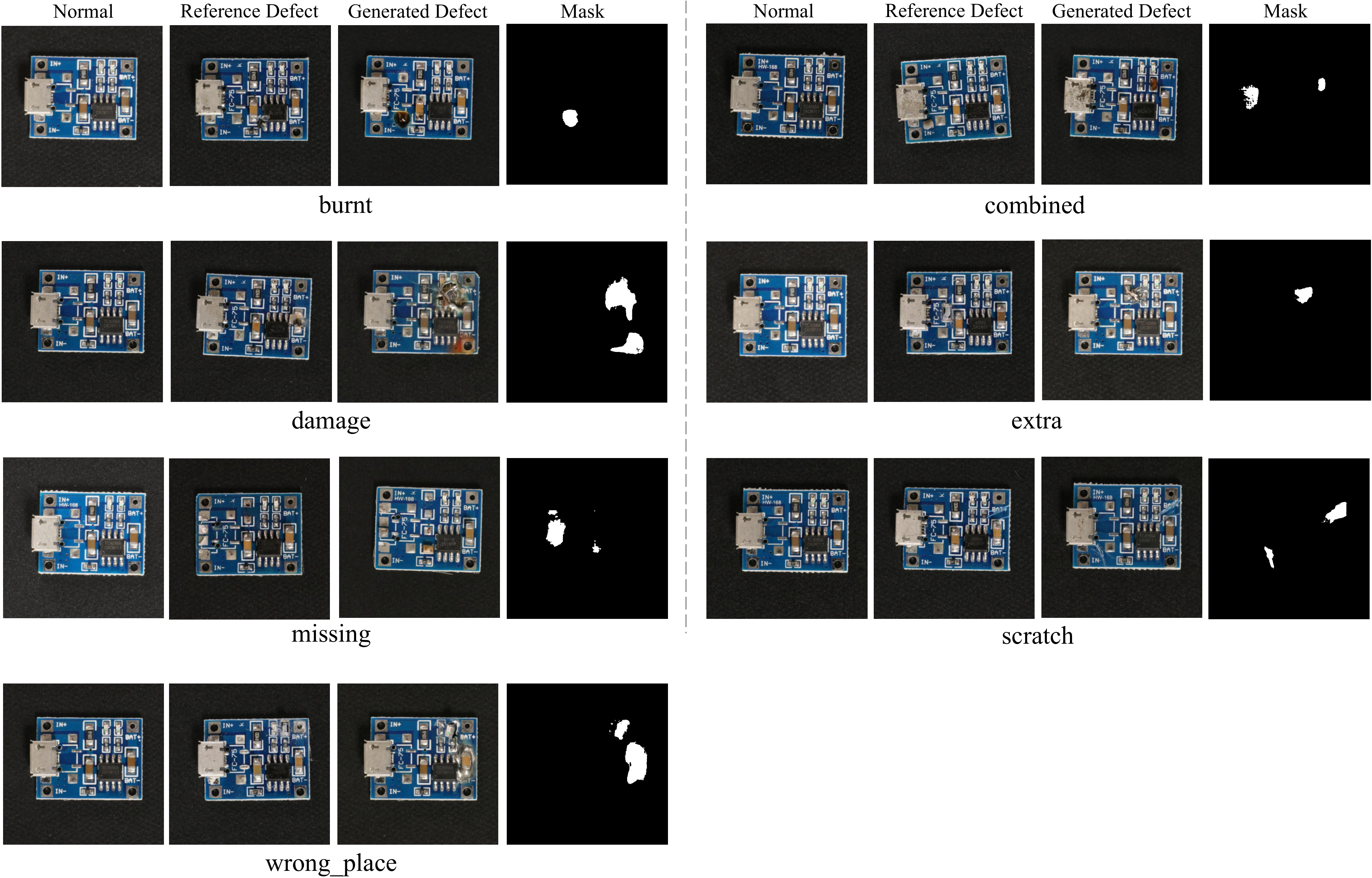}
  {pcb4}{VisA}{fig:supp:qual_visa_pcb4}
\suppQualFigure{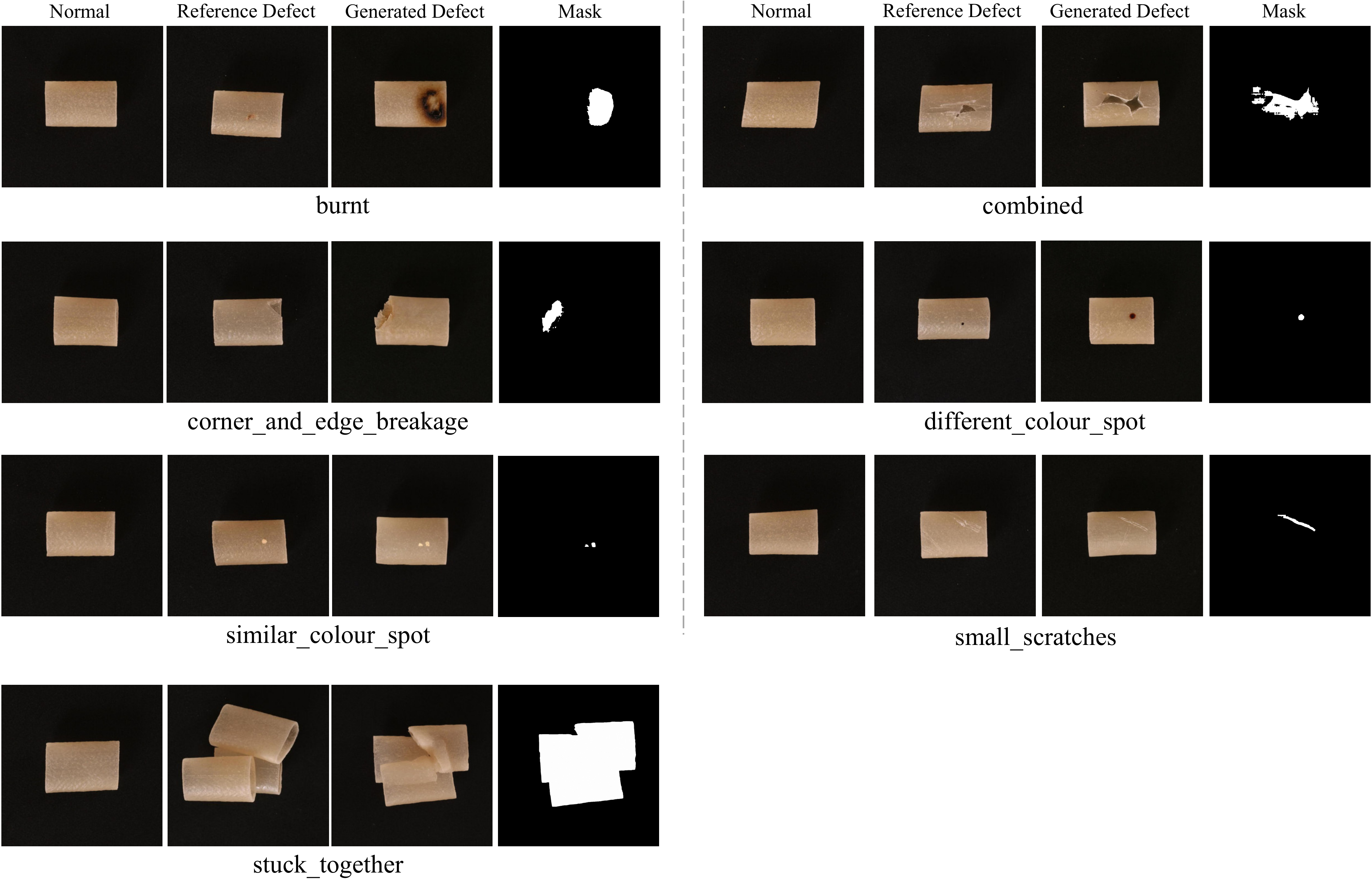}
  {pipe fryum}{VisA}{fig:supp:qual_visa_pipe_fryum}

\end{document}